%% file: main.tex
\documentclass[10pt,twocolumn,letterpaper]{article}

\usepackage[pagenumbers]{cvpr} 

\input{preamble}

\definecolor{cvprblue}{rgb}{0.21,0.49,0.74}
\usepackage[pagebackref,breaklinks,colorlinks,allcolors=cvprblue]{hyperref}

\def\confName{CVPR}
\def\confYear{2027}
\usepackage{booktabs} 
\usepackage{tabularx}
\usepackage{multirow}
\usepackage{enumitem}
\usepackage{wrapfig}

\usepackage{afterpage}
\usepackage{inconsolata}
\usepackage{listings}
\usepackage{float}
\usepackage{algorithm}
\usepackage[noend]{algpseudocode}
\title{What Does an LLM Know about a Corgi? Discovering Interpretable Visual Properties through Self-Guided Counterexample Reasoning}

\author{
Jihyeon Je$^{1,2}$ \quad
William Wells Speiser$^{3}$ \quad
Hsueh-Ti Derek Liu$^{2}$ \quad
Jiajun Wu$^{1}$ \\
Leonidas Guibas$^{1}$ \quad
R. Kenny Jones$^{1}$ \quad
Maneesh Agrawala$^{1,2}$ \\[4pt]
$^{1}$Stanford University \quad
$^{2}$Roblox \quad
$^{3}$Independent Researcher\\[4pt]
}
\makeatletter
\apptocmd{\@maketitle}{\input{figures/teaser}}{}{}
\makeatother

\begin{document}
\maketitle
\input{sec/0_abstract}

\input{sec/1_intro}
\input{sec/2_related}
\input{sec/3_background}
\input{sec/4_method_v3}
\input{sec/5_results}

\input{sec/6_applications}
\input{sec/7_discussion}
\input{sec/9_acknowledgements}
{
    \small
    \bibliographystyle{ieeenat_fullname}
    \bibliography{main}
}

\input{sec/suppl}


\end{document}

%% file: preamble.tex
\usepackage[utf8]{inputenc}
\usepackage{stfloats}

\newcommand\jj[1]{}
\newcommand\kenny[1]{}
\newcommand\maneesh[1]{}
\newcommand\william[1]{}
\newcommand\derek[1]{}
\newcommand\leo[1]{}

\makeatletter
\newcommand{\suppsection}[1]{%
    \section{#1}%
    \addcontentsline{stoc}{section}{\protect\numberline{\thesection}#1}%
}

\newcommand{\suppsubsection}[1]{%
    \subsection{#1}%
    \addcontentsline{stoc}{subsection}{\protect\numberline{\thesubsection}#1}%
}
\makeatother

\definecolor{codebg}{RGB}{243,242,235}
\usepackage{listings}

\usepackage{xcolor}

\lstdefinestyle{prompt}{
    backgroundcolor=\color{gray!15},
basicstyle=\ttfamily\scriptsize\linespread{1}\selectfont,
    numbers=none,
    numberstyle=\tiny\color{gray},
    numbersep=8pt,
    frame=none,
    breaklines=true,
    breakatwhitespace=true,
    columns=fullflexible,
    keepspaces=true,
    showstringspaces=false,
    xleftmargin=0pt,
    framexleftmargin=0pt,
    aboveskip=6pt,
    belowskip=6pt,
    moredelim=[s][\bfseries]{**}{**},
    literate=
        {∃}{{$\exists$}}1
        {¬}{{$\neg$}}1
        {∧}{{$\land$}}1
        {∨}{{$\lor$}}1
        {ι}{{$\iota$}}1
        {—}{{---}}3
        {–}{{--}}2
        {’}{{'}}1
}

%% file: figures/teaser.tex
\vspace{-1em}
\includegraphics[width=\textwidth]{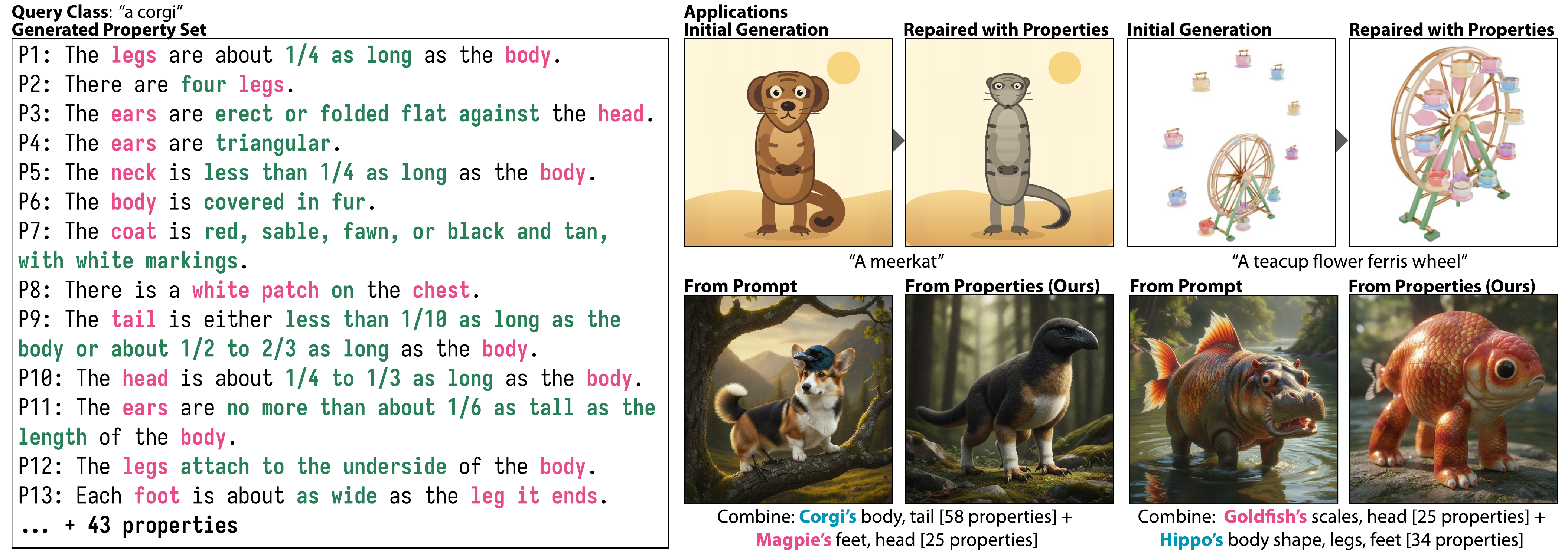}
\captionof{figure}{
Given an input description (e.g., ``a corgi'')
we use an LLM to discover a set of class-defining properties (e.g., ``P4: the ears are triangular''). 
These interpretable properties allow us to identify failures in visual generations, and repair them (right side, top).
Further, we can create hybrid concepts that better mix attributes compared to generating from a prompt alone (right side, bottom).
}
%
\label{fig:teaser}
\vspace{1em}

%% file: sec/0_abstract.tex
\begin{abstract}
The classical view defines a concept by a set of properties that together determine class membership. 
For instance, to distinguish a corgi from other types of dogs, a person might check that “its legs are short” or “its body is elongated”. 
We investigate whether LLMs can discover class-defining property sets from a text description. 
A property set can fail to define a class by either being too permissive or too restrictive. 
Thus, our approach iteratively asks an LLM to propose counterexamples that expose missing or overly restrictive properties.
A non-member that satisfies the set indicates a new property should be added, while a valid member that violates a property indicates that the property should be relaxed. 
We direct the LLM to express each property in a predicate logic DSL, so we can simplify the set and identify logical issues (e.g. contradictions). 
On visual concepts from four domains we show that our algorithm produces human-interpretable properties that determine class membership more accurately than zero-shot classification alternatives.
Checking interpretable properties provides an explanation behind each membership decision. 
We find that this supports applications including verification and repair of generated visual content and hybrid-concept generation.
\end{abstract}

%% file: sec/1_intro.tex
\vspace{-2em}
\section{Introduction}
\label{sec:intro}



The {\em classical view} from psychology posits that people represent concepts through a set of class-defining properties \cite{smith-categories-1981}. 
A set is \emph{class-defining} when its properties are individually {\em necessary} (i.e., every instance of the class satisfies the property) and jointly {\em sufficient} (i.e., an instance satisfying every property must belong to the class).
For example, one can define the concept of ``a square'' 
with the property set: a (i) closed polygon, with (ii) four equal-length sides, and (iii) one right angle. 
For ``a corgi'', properties might include short legs, an elongated body, and triangular ears.
To fully capture the concept of a corgi, the property set would need to distinguish all valid corgis from all other objects.


When the properties in the set are human-interpretable, they can be used to determine what belongs to a concept.
Given a new instance, a person can check whether each property is satisfied, and use this evaluation to decide if the instance is a member of the target class.
However, coming up with such a set is not easy. 

Here, we investigate whether an LLM is capable of defining concepts by authoring sets of human-interpretable properties.
That is, given a text description of a class (e.g., “a corgi”, “a fairy mushroom house”), can an LLM come up with a set of properties that are necessary and sufficient for determining class membership?
Trained on internet-scale data, LLMs can produce plausible descriptions for a wide range of objects, in terms of their appearance, parts, and spatial relationships. 
If an LLM can produce class-defining property sets, this gives insight into what LLMs know about a concept and how they reason about it.
Additionally, if these properties are human-interpretable and can be checked from a visual observation, they provide an explicit 
reason for why an instance is failing a class membership check and such failures can be used to guide repairs.

How can we use an LLM to discover a class-defining property set?
One way 
is to ask an LLM directly for a set of necessary and sufficient properties. 
However, the generated set may fail to satisfy either condition (necessity or sufficiency).
Consider the possible failure modes when defining a corgi.
If the set leaves out a needed property, it won’t be sufficient (e.g. another dog-breed might satisfy all of the properties).
On the other hand, the set might include properties that are not necessary (e.g. not all valid corgis have a tan coat).
To identify such failures, we take inspiration from the philosophical tradition of conceptual analysis
and use counterexamples to challenge the correctness of a proposed concept definition~\cite{plato_republic,gettier}.  


Our method starts from a text description of a class and asks an LLM to propose an initial property set.
We then iteratively refine this set by asking the LLM to propose two types of counterexamples.
{\em Necessity counterexamples} are valid instances of the class that violate one or more of the generated properties.
{\em Sufficiency counterexamples} are invalid instances that satisfy all of the generated properties. 
When the LLM identifies a necessity counterexample, this reveals that some property is overly restrictive, so we task the LLM with relaxing the property so the instance is included.
When the LLM identifies a sufficiency counterexample, this reveals that the set is too loose, so we task the LLM with producing a new property so the instance is excluded.
To encourage the LLM to carefully consider the class decision boundary, we instruct it to propose both near-miss classes (a dachshund) and perturbations of typical members that make them invalid (a corgi with a pair of wings) when creating counterexamples. 


To aid the LLM in constructing well-formed property sets,
we develop a domain-specific language (DSL) for representing visual properties in first order predicate logic.
To create a property, the LLM first proposes a description of the property in natural language, and then converts this description into a logical expression using the DSL.
This structure allows us to 
merge overlapping predicates of the same type, 
relax properties through disjunction, 
and identify entailments and tautologies.


We evaluate the ability of LLMs to author necessary and sufficient 
property sets through counterexample reasoning on classes from four domains: 
ImageNet, 
Objaverse,  
culture-specific objects, and fantastical objects.
Given a set of properties, we can decide the class-membership of a new visual instance by querying a ``checker'' (e.g. a VLM) to evaluate each property. 
We find that our algorithm provides a structured, human-interpretable basis for determining class membership, and also offers a slight performance improvement over alternative zero-shot classification methods.
We show that this representation enables a range of downstream applications, including:
(1) verifying whether a visual generation (images, 2D vector graphics, 3D procedural models) is a member of a concept, and using violated properties to guide repair, 
and (2) creating hybrid concepts by combining properties from different classes, and using these mixed concept sets to control a generative model.

%% file: sec/2_related.tex
\section{Related Works}
\label{sec:related}

\noindent
\textbf{Concept Classification.}
In this work, we adopt the classical view of concepts, which proposes that people represent concepts through sets of class-determining properties \cite{smith-categories-1981}. 
Although alternative schools of thought, such as prototype theory and pluralism, aim to relax the strict requirements of this view, there is broad agreement that people can use properties to reason about concept membership \cite{margolis-concepts-2026}. 
The task of visual concept classification has a long history in machine learning \cite{lecun-recognition-1998, radford-clip-2021, krizhevsky-alexnet-2012}. 
More recently, representation learning methods produce embeddings (e.g. CLIP \cite{radford-clip-2021}) that allow for open vocabulary concept related reasoning \cite{esfandiarpoor-differential-2024, farhadi-describing-2009, lampert-learning-2009, menon-classification-2022, parikh-attributes-2011, pratt-platypus-2023}. 
In contrast, we use an LLM to produce a set of properties that determine concept membership by iteratively considering counterexamples.

Related counterexample-based approaches refine concept descriptions by identifying near-miss examples that expose missing or overly restrictive conditions \cite{angluin-sets-1987, rabold-contrastive-2022, winston-structural-1970, drucker-counterexample-2026}. Counterexamples provide a powerful mechanism for refining abstractions by exposing their limitations \cite{winston-structural-1970}, and have been widely used in domains such as formal verification, concept learning, and counterfactual reasoning \cite{ribeiro-anchors-2018, goyal-counterfactual-2019, watson-necessity-2021, ding-counterfactual-2025}. Building on these ideas, we adapt counterexample-guided learning to open-ended visual concepts, where an LLM proposes both candidate properties and counterexamples to iteratively refine the concept description. Unlike conventional symbolic learning, our approach does not require a fixed vocabulary or a predefined training examples.

\noindent
\textbf{Property Extraction.}
We use LLMs to produce sets of interpretable properties, where class membership can be determined by checking each property. There are a great number of related approaches that aim to extract properties from learned models. Neural approaches optimize for classification instead of property extraction \cite{roth-waffleclip-2023}. Recent work in mechanistic interpretability shows that some deep neural networks learn semantic meaning without direct supervision \cite{bau-dissection-2017}. Sparse auto-encoders concentrate distinct meaning into individual features, which increase the number of semantically meaningful features \cite{lim-sparse-2025}. Concept Bottleneck Models (CBMs) improve upon sparse auto-encoders by enforcing semantic property classification at the last layer before concept classification \cite{koh-concept-2020, yang-concept-2023, oikarinen-label-2023}. However, unlike CBMs which have a fixed property vocabulary, our method is more similar to approaches that leverage LLMs and VLMs. 
Subsequent works improve upon the predictive performance of the open vocabulary methods by grounding properties in visual evidence \cite{gare-images-2026, yan-attributes-2023, zang-discoverable-2025, doersch-paris-2015, singh-discovery-2012, lim-fager-2026, wang-tpips-2026} and iteratively refining properties through feedback from visual models \cite{dunlap-differences-2024, chiquer-llmmutate-2024, sehgal-evolving-2025, farhadi-describing-2009}. However, differing from our approach, these alternatives rely on reference examples, image collections, or training datasets to refine properties. 

\noindent
\textbf{Structured Visual Verification.}
Visual concepts can be represented through structured scene descriptions that capture objects, attributes, and their relationships \cite{johnson-retrieval-2015, cho-davidsonian-2023, krishna-genome-2017}. At a finer granularity, part-level representations capture individual object components and their attributes to characterize object structure \cite{he-partimagenet-2022, ramanathan-paco-2023}. More recently, structured predicates and visual verification frameworks have been explored for specifying and evaluating visual properties \cite{sueyoshi-predicated-2024, panagopoulou-viunit-2025, ma-mover-2025}. \citet{wang-tpips-2026} further demonstrates how specified properties can guide perceptual similarity judgments, allowing visual similarity to be assessed with respect to particular attributes rather than overall appearance. Visual concepts can be described through structured components, attributes, and spatial relationships rather than isolated visual features \cite{he-partimagenet-2022, ramanathan-paco-2023, sueyoshi-predicated-2024, panagopoulou-viunit-2025}. Unlike approaches that verify whether predefined visual properties are satisfied \cite{johnson-retrieval-2015, cho-davidsonian-2023}, our work is closer to approaches that generate the properties of the visual concept with provided examples and counterexamples \cite{panagopoulou-viunit-2025}. 

%% file: sec/3_background.tex
\section{Background}
\label{sec:background}

The {\em classical view} characterizes a concept through a set of properties that are \emph{individually necessary} and \emph{jointly sufficient} \cite{smith-categories-1981}. 
Formally, let $\mathcal{X}$ denote the universe of possible objects, $Q \subseteq \mathcal{X}$ the target class, and $P = \{p_1,\ldots,p_n\}$ a set of properties. Let $Q^* = \{x \in \mathcal{X} \mid \bigwedge_{i=1}^{n} p_i(x)\}$ denote the set of objects satisfying all properties in $P$. We express necessity and sufficiency as:
\vspace{-.25em}
\begin{equation}
\begin{aligned}
    \text{Necessity:} \quad & Q \subseteq Q^*,\\
    \text{Sufficiency:} \quad & Q^* \subseteq Q.
\end{aligned}
\vspace{-.25em}
\end{equation}
Necessity requires that every valid member of the target class satisfies all properties in $P$, preventing the property set from excluding valid instances. 
Sufficiency requires that every object satisfying $P$ belongs to the target class, preventing the property set from admitting invalid instances. 
Together, these conditions are met exactly when the property set precisely characterizes the target class while preserving valid variations, such that $Q^* = Q$. 

%% file: sec/4_method_v3.tex
\input{figures/pipeline}

\section{Method}
\label{sec:method}

Given a natural language description of an object class, our goal is to discover a set of interpretable, visual properties that are both individually necessary and jointly sufficient.
We propose a method that uses an LLM to produce such properties by generating and evaluating counterexamples.
We illustrate our property discovery pipeline in Figure~\ref{fig:pipeline}.
We provide full prompts and details in the supplemental.

We begin by prompting an LLM to produce an initial property set from the input class description.
The LLM then iteratively challenges the correctness of the current set by producing two types of counterexamples (Section~\ref{sec:counterexample_refinement}).
\textit{Sufficiency counterexamples} are objects that satisfy every property but are not members, while \textit{necessity counterexamples} are members that violate at least one property. 
These counterexamples guide the LLM to propose new properties (sufficiency) or relax existing ones (necessity). 
To create a property, the LLM first describes it in natural language, and then translates its meaning into a first order predicate logic expression (Section~\ref{sec:met_property}). 
This structured representation allows us to check and simplify the property set using logical analysis (Section~\ref{sec:met_logic}).
This process repeats for a set number of rounds, or until the LLM is unable to identify new counterexamples.
By iteratively identifying and addressing both types of counterexamples, the LLM aims to refine the set toward being both necessary and sufficient, so that the objects satisfying its properties approximate the target class:
\begin{equation}
Q^* \approx Q.
\end{equation}

\subsection{Counterexample Generation}
\label{sec:counterexample_refinement}

Given the description of the target class and the current property set, we instruct the LLM to propose counterexamples that show that either the set is not sufficient, or that some property is not necessary.

To demonstrate that a property set is not sufficient, a \textit{sufficiency counterexample} can be produced that satisfies every property in $P$ but does not belong to the target class.
This failure mode indicates missing properties.
We prompt the LLM to consider two ways of sourcing such objects:
members of similar but distinct classes, 
and structurally perturbed versions of target-class instances.
The former expose missing distinctions between related classes (e.g., what separates a dachshund from a corgi), while the latter may reveal assumed properties that would otherwise be taken for granted (e.g., a corgi with six legs).

To demonstrate that some property in the set is not necessary, a \textit{necessity counterexample} can be produced that belongs to the target class but violates that property.
This failure mode indicates an overly restrictive property.
We prompt the LLM to consider valid variations within the target class that may violate the current properties.
For example, ``having a tan coat'' is a reasonable property for many corgis, but a black-coated corgi would violate this property despite being a valid class member.

After proposing a counterexample, we ask the LLM to evaluate two conditions: (1) whether the instance satisfies all properties in the current set $P$, and (2) whether it belongs to the target class. 
A sufficiency counterexample is a false positive, satisfying (1) but not (2), whereas a necessity counterexample is a false negative, satisfying (2) but not (1).
Only candidates meeting the respective conditions are used in the following steps to guide property generation and refinement.

\subsection{Property Generation and Updates}
\label{sec:met_property}

When counterexamples find fault in the current set, we use the LLM to update properties in the set.
When the LLM identifies a \textit{sufficiency counterexample}, it proposes a new property that distinguishes the object from the target class.
When the LLM identifies a \textit{necessity counterexample}, it proposes alternative properties that accommodate the valid variation, which we use to relax the violated property (Section~\ref{sec:met_logic}).
To create a new property, the LLM first produces a natural language description and then translates this into a logical expression using operators from a predicate DSL.

\paragraph{Predicate DSL.}

Our goal is to discover properties that are human-interpretable and can be checked through observation.
We take inspiration from the visual arts and perceptual psychology~\cite{arnheim-perception-1974,wong-principles-1993,biederman-component-1987}, 
and consider properties that describe attributes (e.g. color, shape, size) of an entire object, or regions of an object (e.g. parts).
To represent these properties, we design a predicate domain-specific language (DSL), in which each property is expressed as a logical statement over visual attributes.
The DSL consists of four main groups of operations (see supplemental for details):
\begin{enumerate}[label=(\arabic*), leftmargin=1.5em, nosep]

   \item \textbf{Object attributes} allow references to individual components and their visual and geometric attributes, including names (\texttt{name}), shapes (\texttt{shape}), colors (\texttt{clr}), materials (\texttt{mtrl}), measurements (\texttt{msr}), areas (\texttt{area}), and contact points (\texttt{ctc}). Open-vocabulary values allow the DSL to represent diverse visual and geometric characteristics.

    \item \textbf{Spatial and geometric predicates} describe spatial relationships between components, including relative arrangements (\texttt{arr}), orientations (\texttt{orient}), spatial layouts (\texttt{layout}), and distances (\texttt{dist}).

    \item \textbf{Quantifiers and logical operators} identify components and combine predicates into logical expressions. We support the iota ($\iota$), universal ($A$), and existential ($\exists$) quantifiers, along with logical operators ($\mathtt{\neg, \land, \lor}$).

    \item \textbf{Arithmetic and comparison operators} support arithmetic operations ($+$, $-$, $*$, $/$), quantitative comparisons (\texttt{cpr}), component counting (\texttt{count}), and approximate equality (\texttt{approx}). 

\end{enumerate}

\paragraph{Translating Descriptions to Predicate Properties.}
We use an LLM to convert a description of a property into a formalized predicate expression in our DSL.
To do so, we first ask an LLM to split the input description into a set of \textit{atomic} property descriptions, separating compound constraints into simpler statements.
The LLM then translates these atomic descriptions into a structured expression using operations from our DSL.
The DSL allows complex properties to be constructed by composing simpler predicates. 
For example, “the tail is less than one tenth as long as the body” can be expressed as: 
\[\begin{aligned}
&\mathtt{cpr}\big(
    \mathtt{msr(\iota c.\,name(c, ``tail"), ``length")}, \\
&\qquad <,\; 0.1 \cdot \mathtt{msr(\iota c.\,name(c, ``body"), ``length")}
\big)
\end{aligned}
\]
\paragraph{Initial Property Generation}
The procedure for initializing the property set is largely similar to the updating logic.
Instead of prompting the LLM to propose a property that addresses a counterexample, we simply provide the LLM with the description of the target class, and ask it to produce a description of a single necessary property. 
This description is then converted into a DSL predicate expression following the logic described above.

\subsection{Logical Analysis over the Property Set}
\label{sec:met_logic}

Representing properties as typed expressions in our predicate logic DSL lets us reason about the property set systematically.
Through logical analysis, we can relax overly restrictive properties with disjunction, combine related properties through normalization, detect logical inconsistencies, and use implications between properties to avoid redundant checks.
Together, this produces a more compact, logically consistent property set for checking class membership.

We use this representation to relax properties that exclude valid members of the target class.
Given a property $p$ violated by a necessity counterexample,
we ask the LLM to propose alternative properties that accommodate the counterexample, $r_1, \dots, r_k$, and combine with disjunction:
\[
p’ = p \lor r_1 \lor \dots \lor r_k.
\]
In this way, a property requiring a tan coat can be relaxed to allow tan, red, or black coats, preserving the original constraint as one of the accepted alternatives.

Our typed representation further enables us to normalize and simplify such LLM generated properties.
For instance, we use the LLM to canonicalize semantically similar attribute values (e.g., ``black-ish'' and ``black'' are merged together) and convert numerical comparisons into normalized intervals.
To ensure adding a new property to the set does not introduce a tautology, we employ the Z3 SMT solver \cite{moura08z3} and 
reject such property additions when they are identified.

Once refinement is complete, we analyze the full property set.
We use the solver to check whether the complete property set is satisfiable and identify contradictions (e.g. mutually exclusive constraints). 
We additionally check for logical equivalence and implication between properties.
Since an object must satisfy every property to be a member, a property implied by others need not be checked when determining membership.
For example, validating that ``front legs attach to the underside near the front of the body'' implies both ``there is a body'' and ``there are front legs'', making separate checks for these properties redundant.
We provide further details on our predicate representation and logical analysis in the supplemental material.



\input{figures/dataset}

%% file: figures/pipeline.tex
\begin{figure*}[!t]
    \centering
    \includegraphics[width=\linewidth]{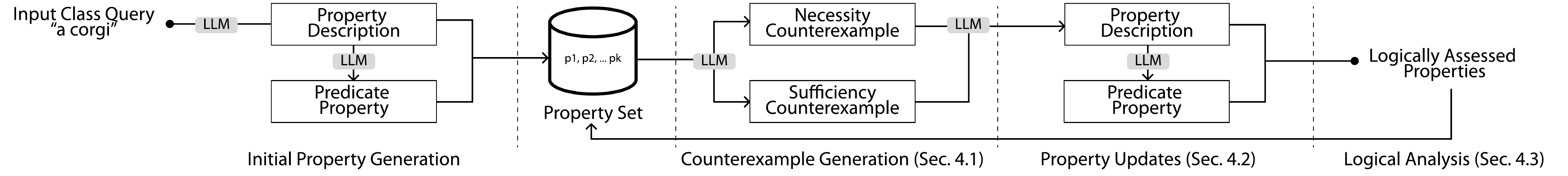}
    \caption{
    Our counterexample-driven property generation pipeline. Given a text input of the target class, our pipeline first generates a set of initial properties, from 
    which we iteratively generate counterexamples (Sec.~\ref{sec:counterexample_refinement}), update the properties based on the discovered counterexamples (Sec.~\ref{sec:met_property}), and 
    analyze the set utilizing formal logical verification tools (Sec.~\ref{sec:met_logic}). This loop repeats until the LLM cannot identify new counterexamples (up to a max iterations limit).}

    \label{fig:pipeline}
    \vspace{-1em}
\end{figure*}


%% file: figures/dataset.tex
\begin{figure*}[!t]
    \centering
    \includegraphics[width=\linewidth]{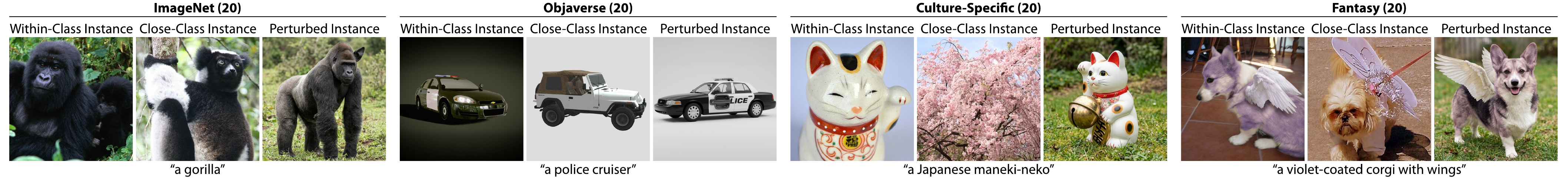}
    \vspace{-1em}
    \caption{Dataset composition. We evaluate our method on a dataset spanning four domains: natural images (ImageNet), 3D Models (Objaverse), culture-specific (Wikimedia Commons), and fantastical objects (generated). For each class, we construct a balanced test set of 40 positive and 40 negative instances, where the negatives consist of visually similar instances from other classes (close-class instances) and structurally perturbed instances (perturbed-instances).
    }
    \label{fig:dataset}
    \vspace{-1em}
\end{figure*}

%% file: sec/5_results.tex
\section{Results}
\label{sec:experiment}

\input{tables/data_eval}


We evaluate the necessity and sufficiency of our generated properties in a discriminative setting, measuring how effectively they distinguish instances that belong to a target class from those that do not. 
First we describe our experimental design (Sec.~\ref{subsec:design}), then compare the classification performance of our approach against zero-shot alternatives  (Sec.~\ref{subsec:performance}). 
Finally, we present an ablation study to analyze the different components of our method (Sec.~\ref{subsec:ablation}).

\subsection{Experimental Design} 
\label{subsec:design}
\noindent
\textbf{Implementation Details. } 
We follow our algorithm outlined in Section~\ref{sec:method} to produce property sets, setting a max iteration limit of 10.
We ask the LLM to identify up to four counterexamples every iteration, where each counterexample is regenerated at most twice if the generated instance is judged by the LLM to be invalid.
We use Opus 5.5 for the entirety of our property refinement process. Given the extracted properties, we determine whether a visual input belongs to the target class, by asking a VLM (GPT-5.6-Sol) to 
judge whether each property is satisfied. 
We say instances are members of the target class if it satisfies all properties.

\input{figures/properties}
\noindent
\textbf{Domains. } We construct four datasets spanning different types of visual objects, each containing 20 classes. To ensure diversity, we organize classes into broad semantic categories (e.g. mammals, insects, vehicles, furniture) and randomly sample classes from each category. 
\kenny{Note whatever we say here should match headings in the table + Figure 3}
Our datasets cover four domains: (1) \textit{Natural Images}, containing common object categories sampled from ImageNet \cite{deng-imagenet-2009}; (2) \textit{3D Models}, containing rendered 3D objects sampled from Objaverse \cite{deitke-objaverse-2023}; (3) \textit{Culture-Specific Objects}, containing culturally and historically specific objects from Wikimedia Commons; and (4) \textit{Fantasy Objects}, containing fictional objects created by augmenting classes from ImageNet and Objaverse with imaginary attributes, such as ``a violet corgi with wings''. Together, these datasets evaluate whether our method can discover class-defining properties across diverse visual domains and classes, including objects that do not exist in the real world (Fig.~\ref{fig:dataset}). We evaluate each class using a balanced set of 80 images, consisting of 40 positive and 40 negative instances. The negative instances comprise 20 visually similar objects from other classes, retrieved using CLIP \cite{radford-clip-2021} similarity, and 20 structurally perturbed instances generated using an image editing model (Gemini 2.5 Flash Image) to introduce geometric or semantic violations, such as an oversized leg or a missing door.

\noindent
\textbf{Baselines. } We compare against four baselines that evaluate class membership using different representations. As a direct VLM baseline, \textit{VLM Judging} prompts GPT-5.6-Sol to determine whether an image belongs to the target class. For embedding-based methods, we consider \textit{Class Name (CLIP)}, which computes CLIP \cite{radford-clip-2021} (ViT-B/16) similarity between the image and the class name, \textit{Classification by Description} \cite{menon-classification-2022}, which uses LLM-generated class descriptions with CLIP similarity, and \textit{LaZSL} \cite{chen-interpretable-2025}, which performs attribute-based classification. 

\input{tables/ablation}

\subsection{Performance on Classification}
\label{subsec:performance}
After iterations of counterexample-guided property generation, we obtain a set of properties that characterize the target class (Fig.~\ref{fig:property_sample}). We assess the necessity and sufficiency of our discovered properties by evaluating their ability to distinguish instances that belong to a target class from those that do not. 
We report results from this experiment in Table~\ref{tab:property_evaluation}.
Across all four datasets, our discovered properties achieve higher classification accuracy than all baselines.
This demonstrates that LLMs, through counterexample reasoning, can discover property sets that effectively distinguish instances that belong to a target class from those that do not across diverse object categories and visual domains.
While direct VLM judging outperforms the embedding-based baselines, it does not produce explicit class-defining properties, making its predictions less interpretable.

In analyzing the performance of our method, we observe that as the number of iterations increases, and the property set grows, our measure of sufficiency improves, but this comes at the cost of a slightly reduced necessity.
Growing a set with increasingly restrictive properties may over time exclude valid instances. 
This highlights the trade-off between the two objectives during iterative refinement.
We include more detail on this trend, as well as comparison of our method with closed-vocabulary ImageNet classifiers in the supplemental material.

\subsection{Method Ablation}
\label{subsec:ablation}
We conduct an ablation study on the 20 Natural Image classes to evaluate the contributions of different components of our method. 
We report the results in Table~\ref{tab:image_ablation} and discuss each alternative formulation below.

\noindent
\textbf{Removing Predicate Logic.}
We translate natural language properties into logical predicates which lets us utilize formal verification tools for detecting redundancy and simplifying property sets. 
We compare against a variant (``No DSL'') that operates directly on natural language properties without predicate translation. 
With the DSL, we reduce the number of properties we need to check by 25\%, while improving classification accuracy. 

\noindent
\textbf{One-shot Property Initialization.}
We compare our single-property initialization with a variant, ``One-shot Properties'', which directs the LLM to generate a full property set in a single pass (i.e. no counterexample reasoning).
Asking the LLM to solve this task without counterexamples produces worse property sets that drop accuracy.
We further consider a variant that takes this property set, and refines it through our counterexample-guided procedure, ``One-shot Properties + CE refinement''.
This variant converges more quickly, and improves on the single-pass initialization, but ultimately achieves lower classification accuracy.
We hypothesize that starting with a large property set prematurely restricts the space of valid counterexamples, limiting the discovery of additional class-defining properties.

\noindent
\textbf{Reasoning over Images.}
We also explore incorporating visual information into our otherwise text-only discovery pipeline. 
For each proposed counterexample, we generate a corresponding image using Gemini Flash and evaluate two variants: using a VLM to validate counterexamples (``Image gen + VLM judge only'') and  additionally using the VLM to propose new properties (``Image gen + VLM judge \& proposal). 
Both variants achieve lower classification accuracy than our text-only approach. We observe that the VLM tends to focus on details specific to the depicted instances, leading to overly narrow properties that generalize poorly across the class. We provide further implementation details and analysis in the supplementals.



%% file: tables/data_eval.tex
\begin{table}[t]
\centering
\caption{Classification accuracy across four visual domains: natural images (ImageNet), 3D object renders (Objaverse), culture-specific objects (Wikimedia Commons), and fantasy objects (generated), each containing 20 classes. Our discovered properties enable more accurate class membership discrimination than the baselines across all four domains.  
\vspace{-.5em}
}
\small
\setlength{\tabcolsep}{5pt}
\resizebox{\columnwidth}{!}{%
\begin{tabular}{@{}lcccc@{}}
\toprule
Method
& ImageNet
& Objaverse
& Culture
& Fantasy \\
\midrule
Class Name (CLIP)
& 0.69 & 0.71 & 0.69 & 0.73 \\
Classification by Description
\cite{menon-classification-2022}
& 0.68 & 0.69 & 0.68 & 0.72 \\
LaZSL \cite{chen-interpretable-2025}
& 0.66 & 0.71 & 0.68 & 0.70 \\
VLM Judging
& 0.73 & 0.71 & 0.73 & 0.75 \\
\textbf{Ours}
& \textbf{0.78} &\textbf{ 0.72} & \textbf{0.75} & \textbf{0.76} \\
\bottomrule
\end{tabular}%
}
\label{tab:property_evaluation}
\vspace{-1em}
\end{table}

%% file: figures/properties.tex
\begin{figure*}
    \centering
    \includegraphics[width=\linewidth]{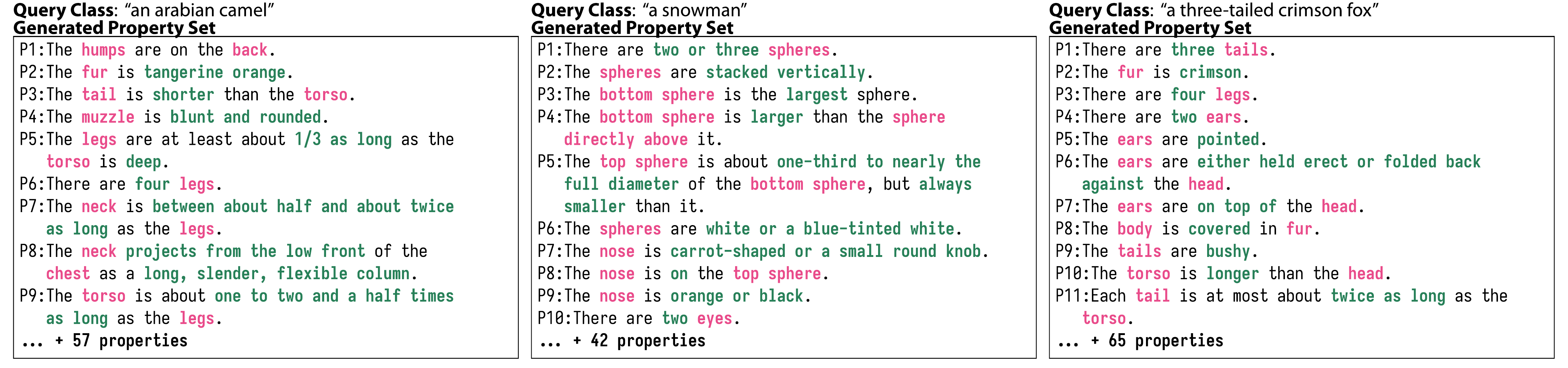}
    \vspace{-2em}
    \caption{Properties extracted using our method. Each property describes a characteristic of the target class that can be translated into our predicate DSL for formal reasoning. Together, the discovered properties aim to be both necessary and sufficient for class membership.}
    \vspace{-1em}
    \label{fig:property_sample}
\end{figure*}

%% file: tables/ablation.tex
\begin{table}[t]
\caption{Method ablation study. We report classification accuracy on 20 ImageNet classes for variants of our method (Section~\ref{subsec:ablation}).}
\vspace{-.5em}
\centering
\small
\setlength{\tabcolsep}{6pt}
\begin{tabularx}{\columnwidth}{@{}>{\raggedright\arraybackslash}Xc@{}}
\toprule
Method & Accuracy \\
\midrule
\textbf{Ours} & \textbf{0.78} \\
No DSL & 0.76 \\
One-shot properties & 0.65\\
One-shot-properties + CE refinement & 0.74 \\
Image gen + VLM judge only & 0.73 \\
Image gen + VLM judge \& proposal & 0.64 \\
\bottomrule
\end{tabularx}
\label{tab:image_ablation}
\vspace{-1em}
\end{table}

%% file: sec/6_applications.tex
\section{Applications}
\label{sec:application}

\input{figures/svg_blender}

We find that our counterexample-guided property generation pipeline produces a set of structured, human-interpretable properties that capture the target class. Such characteristics enable a range of various downstream applications, such as: property-guided generation and repair across multiple visual domains, including images, 2D vector graphics, and 3D procedural models (Sec.~\ref{sec:repair}), and concept mixing, where properties from different classes are combined to guide the generation of hybrid concepts (Sec.~\ref{sec:mixing}). These applications illustrate how class-level properties can serve as explicit, verifiable specifications for assessing generation quality and guiding subsequent edits.


\subsection{Property-guided Generation}
\label{sec:repair}
We explore how extracted properties can guide the repair of generated assets. Given an asset and its target class, we first identify violated properties and pass them as explicit edit instructions to iteratively repair the generation. Rather than regenerating the entire asset, we aim to correct the identified violations while preserving properties that are already satisfied. This enables targeted modifications that improve the asset's consistency with its intended class without unnecessarily altering valid features. We demonstrate this process in images, 2D vector graphics, and Blender, illustrating how property-level feedback can support interpretable verification and editing across different graphics representations. 
For image generation, models often hallucinate details when depicting factual objects, producing images that deviate from their real-world appearance or structure. We demonstrate how our property-guided repair process iteratively refines these generations to better align with the defining characteristics of the target object (Fig.~\ref{fig:image}). 
We also demonstrate property-guided refinement on SVG and Blender assets (Fig.~\ref{fig:blender}), comparing our approach against a VLM-based repair baseline. For the baseline, we prompt a VLM to determine whether the generated asset belongs to the target class and, if not, to identify violated properties as edit feedback. Our property-guided repairs produce assets that better align with the target class and exhibit greater structural coherence. 
\input{tables/ABtesting}
Further, we conduct a human preference study with 10 participants across 40 pairs of repaired assets.
Participants see two repaired generations for a class, and are asked to pick which is ``a better example of a [[class]]''  (or indicate they are equally good).  
We report results in Table~\ref{tab:ab_refinement}, finding that participants prefer our property-guided repairs more often (63\% chosen) compared with the VLM baseline (22\% chosen).

\input{figures/image_editing}
\input{figures/mixing}
\subsection{Concept mixing with properties}
\label{sec:mixing}

Image generation models struggle to combine properties across different classes with just a prompt (e.g., “a corgi with a magpie’s head and legs”). The model may overlay the parts (2 heads and 6 legs) instead of merging them (1 head and 4 legs). An image generation request consisting only of the corresponding properties produces more coherent and property-adhering images. For example, “a corgi with a magpie’s head and legs” would have the properties of a corgi, except with the head and legs properties of a magpie. Generating images with the properties directly yields more coherent and controllable results than with the prompt (Fig.~\ref{fig:mixing}). For the prompt-only baseline, we generate all images using Nano Banana with the following prompt: \textit{``Generate a hybrid animal. It should have the [parts from class 1] of [class 1] and the [parts from class 2] of [class 2].''} 





%% file: figures/svg_blender.tex
\begin{figure*}[htbp]
    \centering
    \includegraphics[width=\textwidth]{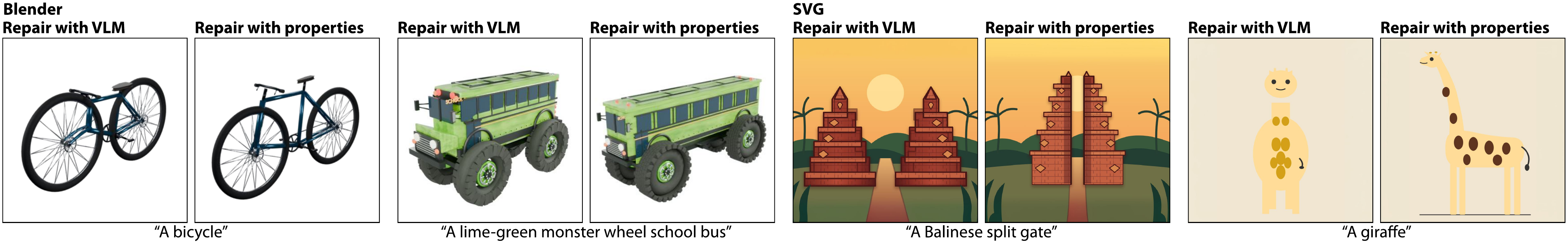}
    \caption{Comparison of generation repair using VLM feedback and our discovered properties for Blender (left) and SVG (right). We iteratively repair the initial generation by passing violated properties as edit instructions. Starting with the same generation, our property-guided approach produces more accurate and visually coherent repairs that better capture the defining characteristics of the target class.}
    \label{fig:blender}
    \vspace{-1em}
\end{figure*}

%% file: tables/ABtesting.tex
\begin{table}[t]
    \caption{Human preference for property-guided versus VLM-based refinement on SVG and Blender assets.}
    \vspace{-.75em}
    \label{tab:ab_refinement}
    \centering
    \footnotesize
    \setlength{\tabcolsep}{10pt}
    \begin{tabular}{@{}ccc@{\hspace{24pt}}ccc@{}}
    \toprule
        \multicolumn{3}{c}{\textbf{SVG}} &
        \multicolumn{3}{c}{\textbf{Blender}} \\
        \cmidrule(lr){1-3} \cmidrule(lr){4-6}
        Ours & VLM & No Pref. & Ours & VLM & No Pref. \\
        \midrule
        \textbf{59\%} & 26\% & 15\% &
        \textbf{67\%} & 17\% & 16\% \\
        \bottomrule
    \end{tabular}
    \vspace{-1em}
\label{tab:ab_refinement}
\end{table}

%% file: figures/image_editing.tex
\begin{figure*}[htbp]
    \centering
    \includegraphics[width=\textwidth]{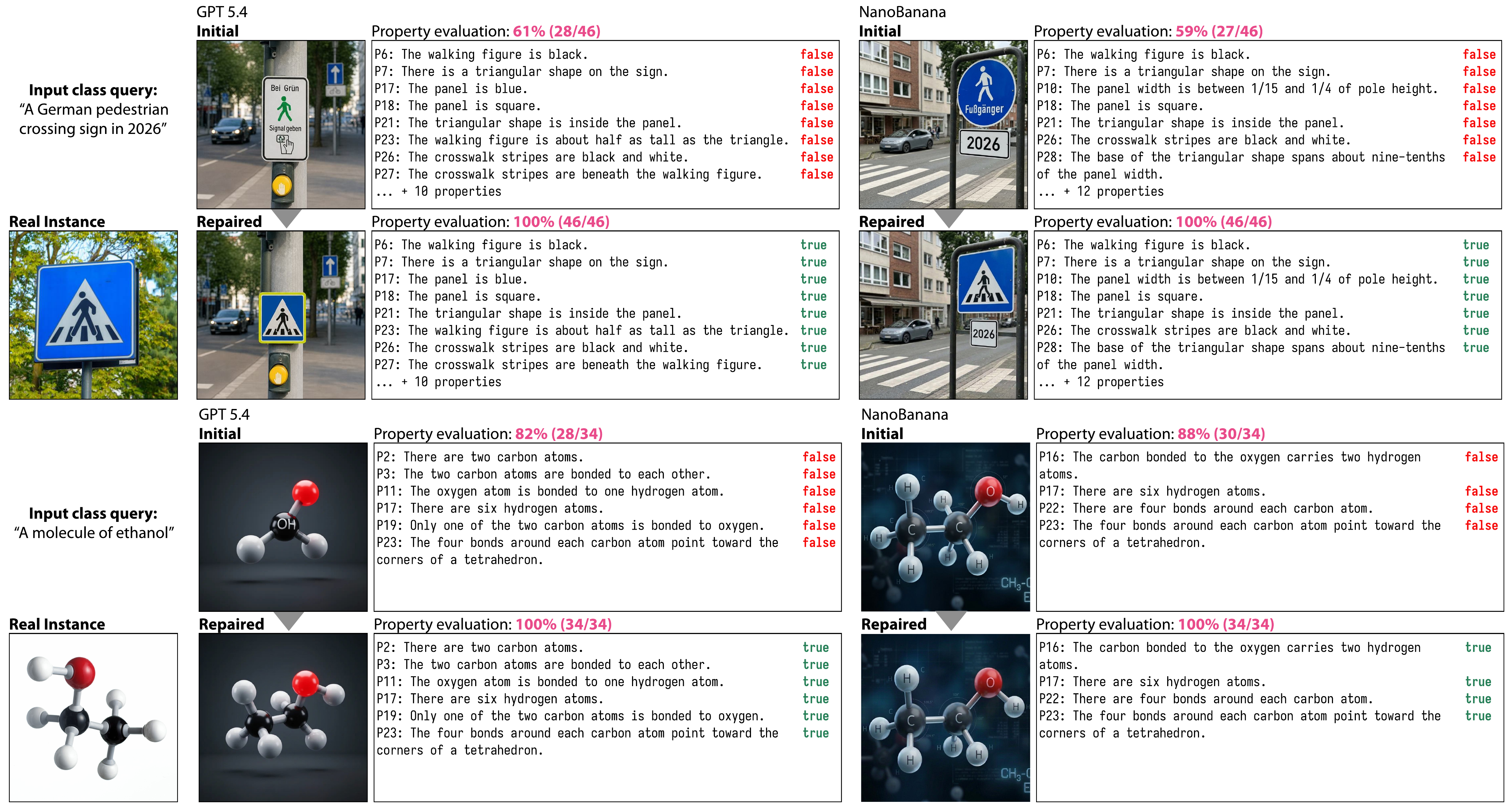}
    \vspace{-10pt}
    \caption{Image repair with properties. We extract a set of properties given a text query class and use the properties to provide refinement feedback. Taking an output of an image generation model (GPT 5.4 and Nano Banana), we iteratively repair the generation with feedback from violated properties. The repaired image matches better with the real instance, for both image models. The real instance is shown for reader reference only and is not provided to the models.
    }
    \vspace{-5pt}
    \label{fig:image}
\end{figure*}

%% file: figures/mixing.tex
\begin{figure}[!b]
    \centering
    \includegraphics[width=\linewidth]{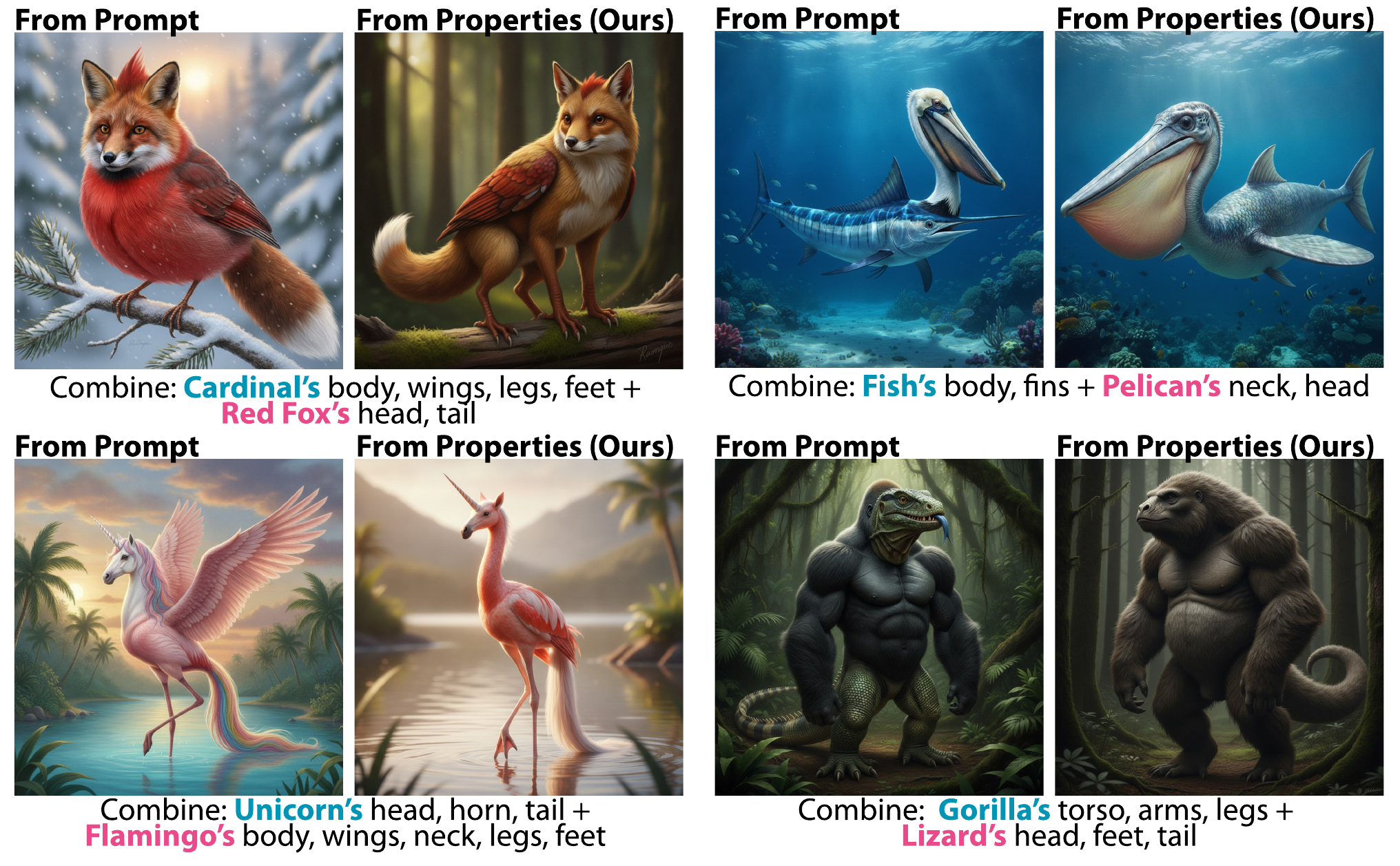}
    \caption{Cross-class mixing for generation. Generation with properties result in a more coherent generation than prompt-only.}
    \label{fig:mixing}
\end{figure}

%% file: sec/7_discussion.tex
\section{Conclusion}
\label{sec:discussion}

In this work, we explore how LLMs can use counterexamples to discover sets of human-interpretable, class-defining visual properties. 
Our key idea is to iteratively refine a set of properties by having an LLM propose counterexamples that reveal violations of sufficiency and necessity, allowing the LLM to discover overlooked characteristics and relax overly restrictive constraints. 
We further translate the discovered properties into a predicate DSL to enable formal reasoning and simplification.
Our properties effectively discriminate between in-class and out-of-class instances, and we also demonstrate their utility in downstream applications, including property-guided generation, repair, and concept mixing.
Future work could explore incorporating other input modalities, examining how LLM-discovered properties align with human conceptual understanding. 
More broadly, our framework provides a way to make explicit and utilize the visual knowledge encoded in LLMs, opening new possibilities for visual reasoning tasks.

%% file: sec/9_acknowledgements.tex
\section*{Acknowledgments}
This work was started during an internship at Roblox and was partially supported by the Stanford HAI Hoffman-Yee Research Grant and the Brown Institute for Media Innovation at Stanford University. We also thank Maurice Chu and David Harmon at Roblox for their valuable discussions and collaboration that helped make this project possible.

%% file: sec/suppl.tex
\clearpage

\pagenumbering{arabic}
\setcounter{page}{1}
\hypersetup{pageanchor=false}

\maketitlesupplementary

\setcounter{section}{0}
\setcounter{subsection}{0}

\renewcommand{\thesection}{\Alph{section}}
\renewcommand{\thesubsection}{\thesection.\arabic{subsection}}

\renewcommand{\theHsection}{supp.\arabic{section}}
\renewcommand{\theHsubsection}{\theHsection.\arabic{subsection}}
\renewcommand{\theHsubsubsection}{\theHsubsection.\arabic{subsubsection}}


\begingroup
\makeatletter

\let\clearpage\relax
\let\cleardoublepage\relax

\noindent
\begin{minipage}{\columnwidth}
    \footnotesize
    \linespread{1}\selectfont
    \setlength{\parskip}{0pt}
    \setlength{\parindent}{0pt}
    \setcounter{tocdepth}{2}

    \renewcommand*\l@section{%
        \@dottedtocline{1}{0em}{1.5em}}
    \renewcommand*\l@subsection{%
        \@dottedtocline{2}{1.5em}{2.3em}}

    \@starttoc{stoc}
\end{minipage}

\makeatother
\endgroup

\input{supplements/method_detail}
\input{supplements/human_eval}
\input{supplements/property_analysis}
\input{supplements/failure}
\input{supplements/application_add}
\input{supplements/properties_and_ce_add}
\input{supplements/eval_details}

\input{supplements/abl_details}
\input{supplements/llm_prompts}
\input{supplements/predicate_dsl}
\input{supplements/dataset_add}


%% file: supplements/method_detail.tex
\suppsection{Method detail}

\suppsubsection{Method overview}
As introduced in Sec.~\ref{sec:method} of the main paper, our framework discovers a set of properties (P) that characterize a target object class (Q) through necessary and sufficient conditions. Algorithm~\ref{alg:refinement} summarizes the complete procedure, which consists of four main stages: \textbf{(1) initial property generation, (2) counterexample discovery, (3) property refinement, and (4) formal logical verification}. Starting from an initial set of properties proposed by an LLM, we iteratively search for counterexamples that reveal shortcomings in the current characterization of the class. These counterexamples guide the addition of new properties and the relaxation of existing ones, while formal logical verification ensures that the resulting property set remains logically consistent and removes redundancies. Below, we elaborate on each stage and its corresponding operations in Algorithm~\ref{alg:refinement}. We show full LLM prompts in Sec. ~\ref{sec:llm_prompts}

\paragraph{Initial Property Generation}
We begin by prompting an LLM with the natural-language description of the target class (Q) to generate an initial set of characteristic properties (\textsc{ProposeInitial} in Algorithm~\ref{alg:refinement}). These properties describe observable attributes of the class, including component existence, shape, color, size, proportions, and spatial relationships. 

\paragraph{Property Translation}
As described in the predicate logic section (Sec.~\ref{sec:met_property}) of the main paper, each natural language property is first decomposed into atomic properties (\textsc{AtomicSplit}), each describing a single attribute or relationship. This decomposition facilitates subsequent logical analysis by allowing properties of the same type to be compared, combined, or simplified independently. We then translate each atomic property into a formal predicate using our DSL(\textsc{TranslateDSL}), enabling logical reasoning and verification. Throughout the iterative refinement process, we maintain both the natural-language and predicate representations of each property, updating them together after every property proposal or relaxation. This ensures that the properties remain interpretable in natural language while supporting formal logical analysis. 

\paragraph{Counterexample Discovery}
Following the counterexample-guided refinement procedure described in Sec.~\ref{sec:counterexample_refinement}, each iteration begins with sufficiency counterexample generation (\textsc{GenerateCE} for sufficiency). We retain only candidates that satisfy all properties but do not belong to the target class. The LLM then proposes a set of new properties \(P_t\) to distinguish these counterexamples (\textsc{Propose}). Before incorporating \(P_t\) into the maintained set (P), we perform necessity counterexample search (\textsc{GenerateCE} for necessity), conditioned on both \(P\) and \(P_t\). This identifies valid class instances that violate at least one proposed property. Each candidate is validated by checking its class membership and whether it violates \(P_t\).
\input{figures/counterexample_explain}

\paragraph{Property Update}
As described in Sec.~\ref{sec:met_property}, sufficiency counterexamples motivate the addition of discriminative properties, while necessity counterexamples motivate the relaxation of overly restrictive properties. The newly proposed properties are decomposed and translated using \textsc{AtomicSplit} and \textsc{TranslateDSL}. For each valid necessity counterexample, we identify the violated properties in \(P_t\) and introduce alternative conditions through logical disjunction (\textsc{LogicalRelax}). We then simplify the resulting expressions using SymPy and verify their logical relationships using the Z3 SMT solver. Once necessity refinement is complete, the updated \(P_t\) is incorporated into the maintained property set \(P\).

\paragraph{Logical Analysis}
After the iterative refinement process terminates, we perform logical analysis on the complete property set using symbolic simplification and SMT reasoning (\textsc{LogicalVerify} in Algorithm~\ref{alg:refinement}). We simplify Boolean expressions, merge equivalent constraints, and remove tautological properties that impose no restrictions. We further check logical implications between properties to identify and remove all redundant properties, and detect contradictions that render the property set unsatisfiable.

\paragraph{Termination}
The refinement process terminates when no valid sufficiency counterexamples are found or the maximum number of iterations \(T\) is reached. The absence of discovered counterexamples does not guarantee necessity and sufficiency over the entire object space, but provides a practical stopping criterion for iterative property discovery.
\input{figures/algo}

\suppsubsection{Cost and token analysis}

We analyze the API cost and computational requirements of our counterexample-guided property discovery pipeline across 20 classes in ImageNet. Table~\ref{tab:api_cost} summarizes the API usage for the LLM backends. Across all 20 runs, the total API cost averaged \$1.97 per class. Each Opus run required an average of 171 model calls and 232K tokens (166K input and 65K output). The pipeline produced an average of 50 properties per class over 7.1 refinement iterations.

\begin{table}[htbp!]
\centering
\small
\setlength{\tabcolsep}{4pt}
\resizebox{\columnwidth}{!}{%
\begin{tabular}{@{}lcccc@{}}
\toprule
Backend & Accuracy & Total Cost & Mean/Med. Cost & Mean/Med. Iter. \\
\midrule
GPT-5.6-sol & 0.75 & \$33.2 & \$1.66 / \$1.68 & 7.65 / 10 \\
Opus-5.5 & 0.78 & \$39.5 & \$1.97 / \$2.10 & 7.1 / 8 \\
\bottomrule
\end{tabular}%
}
\caption{API cost and refinement statistics for property discovery across 20 classes (ImageNet). Costs are reported in USD.}
\label{tab:api_cost}
\end{table}

API cost increases approximately linearly with the number of refinement iterations, averaging \$0.28 per iteration. Across all classes, 56 of 80 runs (70\%) converged before reaching the maximum iteration limit, while the remaining 24 runs (30\%) reached the 10-iteration cap.

%% file: figures/counterexample_explain.tex
\begin{figure}[t!]
    \centering
    \includegraphics[width=\linewidth]{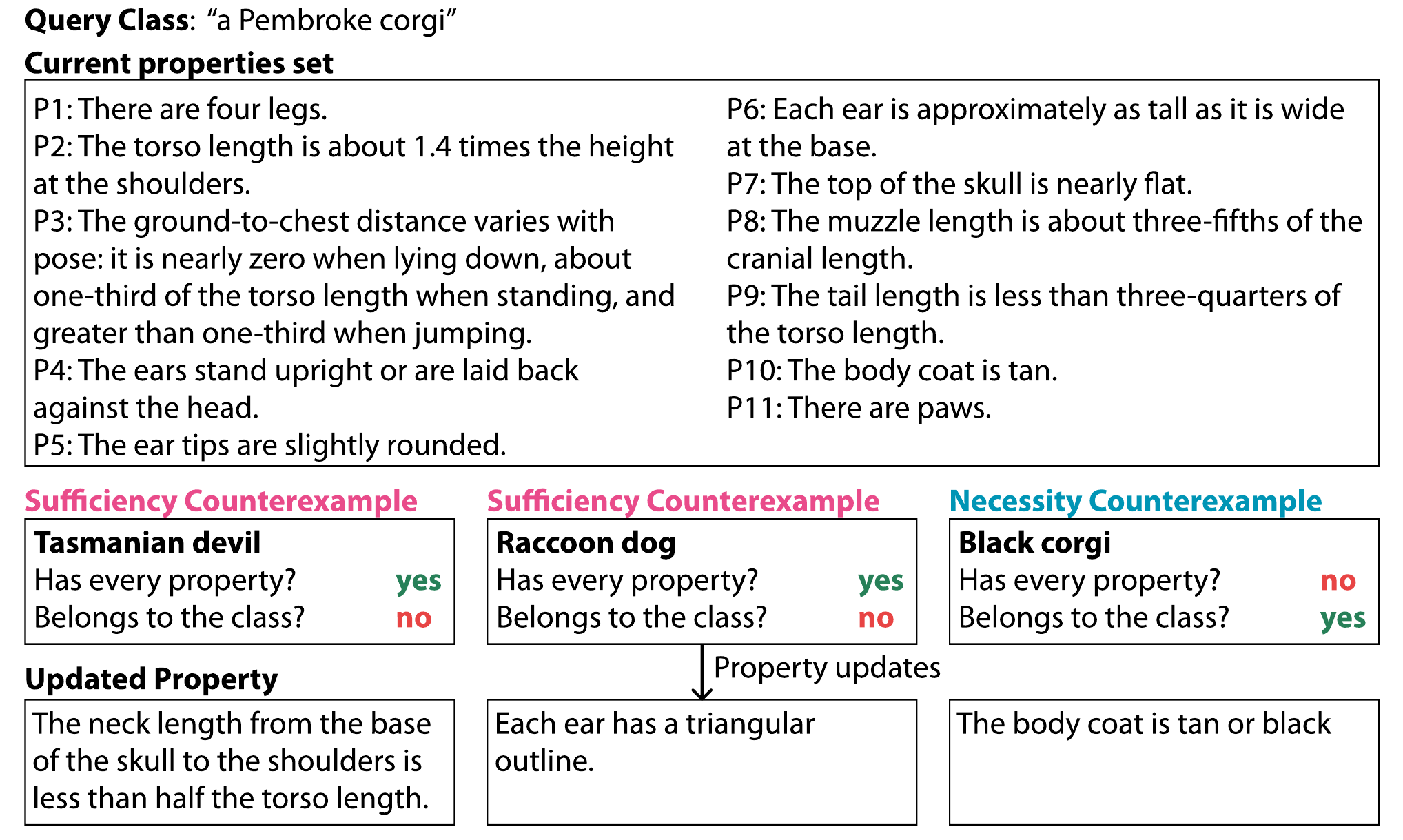}
    \caption{Counterexample search and property updates}
    \label{fig:counterexample}
\end{figure}

%% file: figures/algo.tex
\begin{algorithm}[t]
\caption{Counterexample-Guided Property Refinement}
\label{alg:refinement}
\small
\begin{algorithmic}[1]
\State \textbf{Input:} Target class $Q$, LLM $M$, max iterations $T$
\State \textbf{Output:} Refined property set $P$

\Statex \textit{\color{ForestGreen} // Initial property generation}
\State $P \gets M.\textsc{ProposeInitial}(Q)$
\State $P \gets \textsc{AtomicSplit}(P)$
\State $P \gets \textsc{TranslateDSL}(P)$

\For{$t = 1, \ldots, T$}
    \Statex \textit{\color{ForestGreen} // Sufficiency counterexamples}
    \State $C_s \gets M.\textsc{GenerateCE}(Q,P,\text{sufficiency})$
    \State $C_s \gets \{x \in C_s \mid P(x) \land x \notin Q\}$

    \If{$C_s = \emptyset$}
        \State \textbf{break}
    \EndIf

    \Statex \textit{\color{ForestGreen} // Candidate property generation}
    \State $P_t \gets M.\textsc{Propose}(Q,P,C_s)$
    \State $P_t \gets \textsc{AtomicSplit}(P_t)$
    \State $P_t \gets \textsc{TranslateDSL}(P_t)$

    \Statex \textit{\color{ForestGreen} // Necessity counterexamples}
    \State $C_n \gets M.\textsc{GenerateCE}(Q,P,P_t,\text{necessity})$
    \State $C_n \gets \{x \in C_n \mid \neg P_t(x) \land x \in Q\}$

    \Statex \textit{\color{ForestGreen} // Logical property relaxation}
    \State $P_t \gets \textsc{LogicalRelax}(P_t,C_n)$

    \Statex \textit{\color{ForestGreen} // Update property set}
    \State $P \gets P \cup P_t$
\EndFor

\Statex \textit{\color{ForestGreen} // Full-set logical analysis}
\State $P \gets \textsc{LogicalVerify}(P)$

\State \Return $P$
\end{algorithmic}
\end{algorithm}

%% file: supplements/human_eval.tex
\suppsection{Human evaluation of properties}
\input{supplements/supp_figures/humaneval}
To investigate whether the properties extracted by our framework align with human understanding, we conducted a human study across 10 target classes under two settings. In the \textit{direct extraction} setting, 10 participants were asked to describe up to 10 properties defining each class. In the \textit{counterexample-guided} setting, participants were additionally provided with the same seed property and a counterexample identified in the first iteration of our pipeline, and asked to propose additional properties that distinguish the target class from the counterexample.

In the direct extraction setting, 71\% of human-generated properties had equivalent properties in our extracted sets. Among the remaining 29\%, many were unsuitable for visual verification, including tautologies (e.g., ``various sizes'' for maneki-neko), subjective descriptions (e.g., ``cute countenance'' for corgi), and non-visual attributes (e.g., ``eats insects'' for spider). In the counterexample-guided setting, alignment increased to 80\%, with 76\% of human-generated properties matching the seed or properties proposed in the first iteration of our pipeline, and an additional 4\% matching properties discovered in later iterations.

Overall, our framework captures a substantial portion of human-identified properties, and providing a counterexample further increases alignment, suggesting that counterexample-guided reasoning is effective for property discovery in both humans and LLMs. We include additional human responses in the supplemental zip. 




 

%% file: supplements/supp_figures/humaneval.tex
\begin{figure*}[htbp!]
    \centering
    \includegraphics[width=\linewidth]{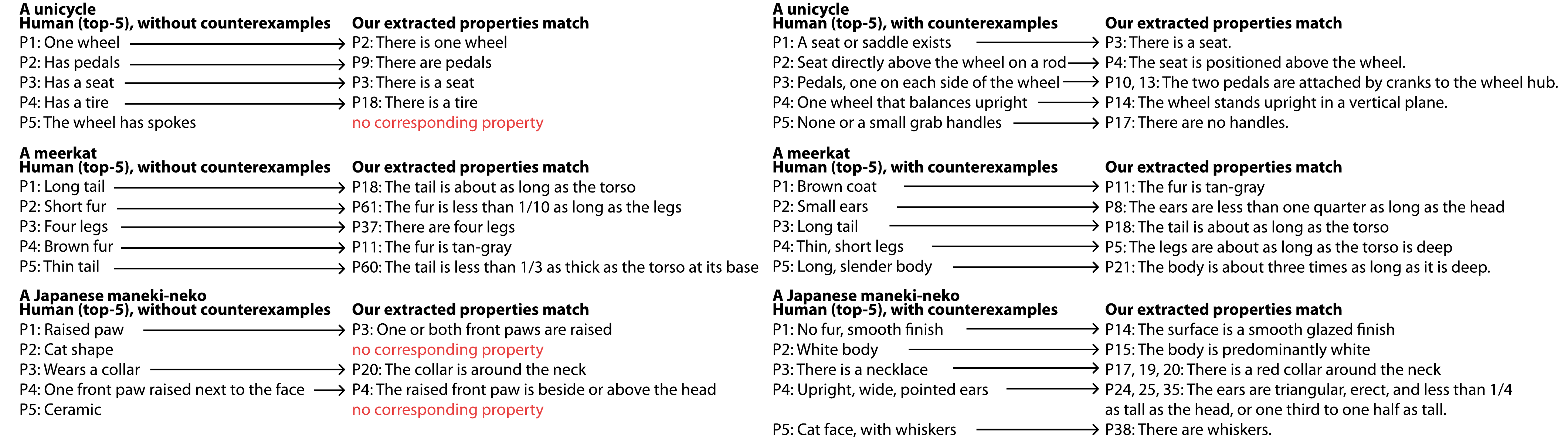}
    \vspace{-1em}
    \caption{Human preference evaluation (top-5). Our discovered properties generally align with human-identified characteristics, and incorporating seed properties and counterexamples further improves this alignment.}
    \label{fig:pref}
\end{figure*}

%% file: supplements/property_analysis.tex
\suppsection{Analysis on extracted properties}
\label{sec:analysis_prop}
\suppsubsection{Property type analysis}
Across the 80 classes spanning four domains, we further analyze the distribution of extracted property types. We categorize the properties into nine categories: measurement, existence, spatial relations, shape and geometry, color and texture, count, pose and orientation, attachment, and others. Measurement and existence properties account for the largest proportions, followed by spatial relations and shape and geometry. In contrast, attachment properties constitute the smallest proportion of the extracted properties.
\input{supplements/supp_figures/property_type}
\input{figures/suff_nec}
\input{supplements/supp_figures/iterations}
\suppsubsection{Property trends over iterations}
Compared to the zero-shot approach, our iterative refinement process discovers a more comprehensive set of class-defining properties, capturing distinctions that are easily overlooked in a single pass. In analyzing the performance of our method, we observe that as the number of iterations increases, and the property set grows, our measure of sufficiency improves, but this comes at the cost of a slightly reduced necessity. Growing a set with increasingly restrictive properties may over time exclude valid instances. This highlights the trade-off between the two objectives during iterative refinement.
Below, we report precision (sufficiency) and recall (necessity) throughout the iterative refinement process in Fig.~\ref{fig:necc_suff}.

Additionally, we analyze the distribution of refinement iterations across the 80 classes, as shown in Fig.~\ref{fig:iterations}. The number of iterations varies across classes, with 30\% reaching the maximum budget of 10 iterations, while the remaining 70\% terminate earlier when no further valid counterexamples are identified. This suggests that the difficulty of discovering class-defining properties varies across object classes, with some requiring more rounds of counterexample-guided refinement than others.

%% file: supplements/supp_figures/property_type.tex
\begin{figure}[H]
    \centering
    \includegraphics[width=\linewidth]{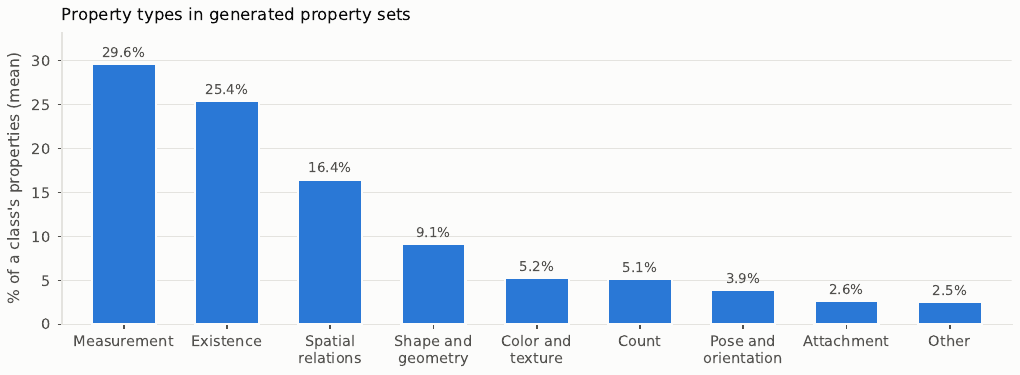}
    \vspace{-1em}
    \caption{Distribution of property types. Out of all generated properties across 80 classes, measurement and existence properties account for the largest propertions, followed by spatial relations.}
    \label{fig:prop_type}
\end{figure}

%% file: figures/suff_nec.tex
\begin{figure*}[htbp!]
    \centering
    \includegraphics[width=\linewidth]{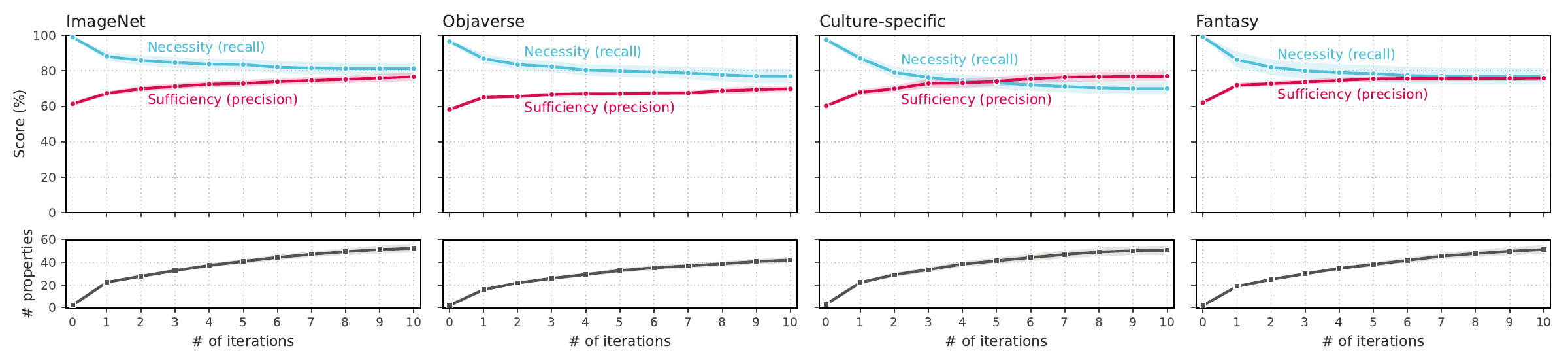}
    \caption{Sufficiency and necessity measures across iterations. We report precision as a metric of sufficiency, and recall for necessity. We additionally show the number of properties increasing over the iterations as the set gets expanded. As more properties are added, the set becomes more sufficient while balancing necessity. 
    }
    \label{fig:necc_suff}
\end{figure*}

%% file: supplements/supp_figures/iterations.tex
\begin{figure}[htbp!]
    \centering
    \includegraphics[width=\linewidth]{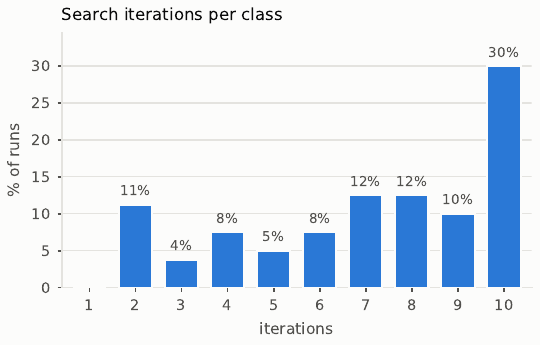}
    \vspace{-1em}
    \caption{Distribution of run iterations across classes. For all extracted properties across 80 classes, 30\% of runs ran until max iteration (10), and some (11\%) ending after the second iteration as no additional counterexamples were found.}
    \label{fig:iterations}
\end{figure}

%% file: supplements/failure.tex
\suppsection{Analysis on failure modes and VLM-as-a-judge}
To better understand the limitations of our framework, we manually analyze 50 misclassified instances across the four evaluation domains. We categorize failures into three sources: incorrect or insufficient properties, VLM verification errors, and data or image issues. The majority of failures (74\%) arise from the discovered property sets, while VLM verification errors account for 20\% and data issues for the remaining 6\%. This suggests that the primary bottleneck is the quality and coverage of the discovered properties rather than the VLM's ability to verify them.

\begin{table}[htbp!]
\centering
\small
\setlength{\tabcolsep}{6pt}
\begin{tabular}{@{}lccc@{}}
\toprule
& Faulty Property & VLM & Image \\
\midrule
Failure Attribute & 74\% & 20\% & 6\% \\
\bottomrule
\end{tabular}
\caption{Failure sources across 50 misclassified instances. The majority of errors arise from incorrect properties, while VLM judging failures account for 20\% and perturbed images that fail to exhibit the intended edits account for 6\%.}
\label{tab:failure_analysis}
\end{table}

\input{supplements/supp_figures/failure}
Property-related failures fall into two categories. First, overly restrictive properties reject valid class members, often due to narrow geometric bounds or assumptions about typical object configurations. Second, insufficient properties fail to reject invalid instances, particularly when modifications involve small component proportions or perturbations. VLM errors, in contrast, primarily involve misidentifying fine-grained visual details, especially for less familiar objects in the Culture domain. Image-related failures arise when the generation model fails to faithfully apply subtle modifications, resulting in images that do not match the intended perturbations. These findings highlight two directions for improvement: discovering more comprehensive structural constraints while avoiding overly restrictive properties, and improving the reliability of fine-grained visual verification. We demonstrate some failure cases in Fig.~\ref{fig:failure} and share all 50 instances along with their annotations in the supplemental zip.

%% file: supplements/supp_figures/failure.tex
\begin{figure}[htbp!]
    \centering
    \includegraphics[width=\linewidth]{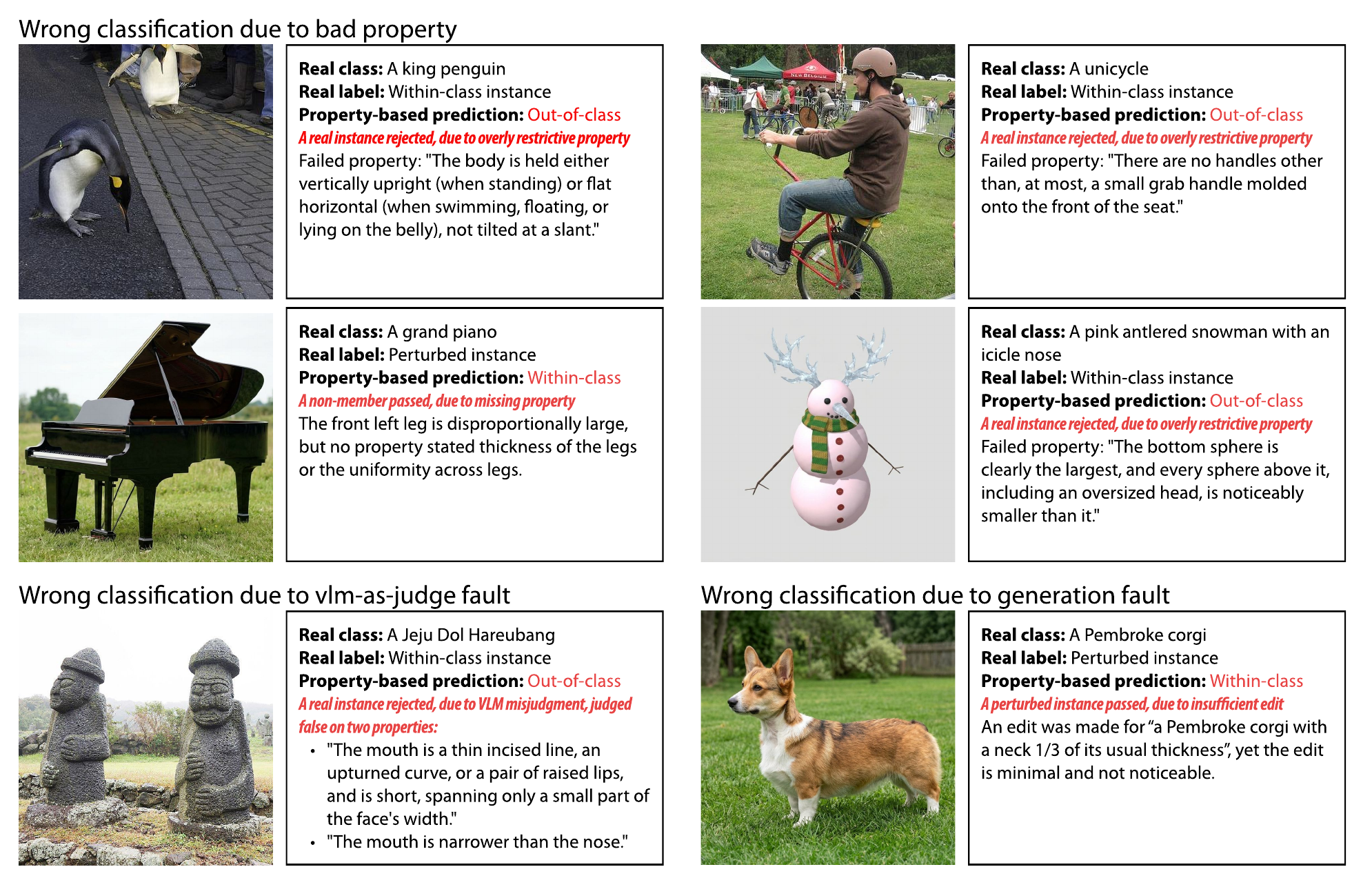}
    \vspace{-1em}
    \caption{Different failure modes. Overly specific properties or missing components can lead to incorrect classifications. VLM judges may struggle with subtle details or unfamiliar concepts, while image generation may fail to execute perturbation instructions, producing images in which the perturbations are not visible.}
    \label{fig:failure}
\end{figure}

%% file: supplements/application_add.tex
\suppsection{Additional application examples}
\label{sec:add_examples_supp}
\input{supplements/supp_figures/editing_add}
\input{supplements/supp_figures/gen_add}

\suppsubsection{Repair with properties}
The discovered properties can provide actionable feedback for refining generated assets. In Fig.~\ref{fig:editing_add} and Fig.~\ref{fig:gen_add}, we present additional examples of iteratively repairing initial generations using property-based feedback. Through successive refinement, the generated assets become more closely aligned with the input
prompts and exhibit greater geometric coherence. All repair was done up to 5 iterations, or until no properties are violated. We use two image generation models (GPT 5.4 and Nano Banana) and GPT 5.6-sol for Blender and SVG generations. As a baseline, we also perform iterative repair using direct VLM feedback without providing the discovered properties. We observe that the VLM rarely identifies structural inaccuracies in the initial generations, resulting in minimal changes across iterations. In contrast, our properties provide explicit criteria for identifying specific violations and guiding targeted corrections. 
For the VLM experiment, we prompt the VLM to identify violated properties by:
\begin{lstlisting}[style=prompt]
Does the object in the image belong to the class "{cls}"? If not, return a set of properties it violates.

Return JSON only: {"belongs": true | false, "violated_properties": ["<property>", ...]} (an empty list if it belongs).
\end{lstlisting}
And pass in the identified properties for successive edit: 
\begin{lstlisting}[style=prompt]
The instance does not belong to the class "{cls}", due to the below violated properties. Edit the code so it adheres to the properties.

Violated properties:
1. <property>
2. ...
Code:
```{python|svg}
<code>
\end{lstlisting}

\suppsubsection{Ranking and evaluation}
The discovered properties provide explicit, verifiable criteria for evaluating and ranking outputs generated by different models. By measuring how well each generation satisfies the class-defining properties, we can obtain property-based scores and derive preferences between generations (Fig.~\ref{fig:ranking}). In future work, these scores could serve as verification rewards for further training generative models using reinforcement learning methods such as Group Relative Policy Optimization (GRPO), encouraging generations that better satisfy the desired structural and visual properties.

\input{supplements/supp_figures/ranking}
\input{figures/hybrid_generation}

\suppsubsection{Concept mixing with properties}


We show applications in image generation with concept mixing using the extracted properties. For example,  ``a hybrid animal with the body, four legs, feet, and tail of a lizard and the head, short neck, and flippers of a king penguin.'' requires that we mix the properties of a lizard with those of a king penguin. Given the extracted properties of both classes, we prompt Claude Opus 5.5 to select the relevant properties corresponding to each part:

\begin{lstlisting}[style=prompt]
Select the property indices that should be satisfied by the requested object.
Property indices are global across all banks.

Respect explicit animal-to-part assignments. Do not select another animal's description of an assigned part merely because that description is compatible with the requested animal. You may infer the source of parts that the prompt leaves unspecified.

Return only a JSON object with this structure:
{"indices": [1, 2]}
\end{lstlisting}

We share an example of the selected properties:

\begin{lstlisting}[style=prompt]
lizard property bank:
1: There is a body.
2: The body is at least slightly longer than it is wide, from about one and a quarter to about ten times as long as it is wide.
3: The body is elongated, or short, wide, and flattened into a nearly round, pancake-like shape.
5: The body is held near the surface it is resting or climbing on, raised at most a small fraction of its own length above it.
6: The back lacks rows of raised bony plates.
7: There is a head.
10: The head and the tail are at opposite ends of the body.
19: There is a neck.
22: There are legs.
23: There are four legs.
24: There are front legs.
25: There are hind legs.
26: The front legs attach near the front end of the body.
27: The hind legs attach near the rear end of the body.
28: The hind legs attach to the body close to the base of the tail.
29: The rear half of the body has a pair of legs attached to it, whether or not they are bearing its weight at the moment.
30: The front legs and the hind legs are separated by a gap along the body of at least about a fifth of the body length.
31: The legs project from the sides of the body with bent elbows and knees, either splaying outward or angled partly beneath it.
32: Each leg is shorter than the body.
33: Each leg is at least about a fifteenth as long as the body.
34: There are feet.
35: There are toes.
36: There are toes on each foot.
37: The toes are clawed.
38: The toes are slender, bear broad flattened adhesive pads, or are gathered into two opposing grasping bundles on each foot.
39: The toes are either fully separate or fused into two opposing grasping bundles on each foot.
40: There is no webbing between the toes.
41: There is a tail.
42: The tail attaches to the rear end of the body.
43: The tail extends backward from the rear end of the body, away from the head, at least at its base, though beyond that it may curve, coil, or wrap around back alongside or beneath the body.
44: The tail ranges from about a third as long as the body to several times its length, and thickens toward its base, where it merges smoothly into the body.
45: There is skin.
46: There are scales.
47: The skin is covered in scales.
48: Each individual scale is less than about a sixth of the body width.

king penguin property bank:
49: There is a head.
50: There are patches.
51: The patches are orange.
52: The patches are on the sides of the head.
53: There are legs.
54: There is a body.
56: There are flippers.
57: Each flipper is less than half as long as the body.
62: There is a beak.
63: The beak is about one to two times as long as the head is wide.
64: There is a stripe.
65: The stripe is pale orange.
66: The stripe is on the lower part of the beak.
69: There are feet.
71: The head has no crest.
72: The head is black.
73: There is a tail.
75: There is a neck.
76: The neck is less than one fifth as long as the body.
77: There are two flippers.
78: The flippers are on the sides of the body.
79: The head sits directly against the front or top end of the body, with no long neck separating them.
86: There is a face.
87: The beak projects forward from the front of the face.
88: The beak points the same way the face does, straight out from the front of the head, whatever the head's orientation relative to the body (forward, skyward, down toward the feet, or back over the shoulder).
89: The top of the head has no projecting part.
\end{lstlisting}

We generate images for the hybrid concept by prompting Nano Banana: \\
\noindent
\textbf{For prompt-only:}
\begin{lstlisting}[style=prompt]
Generate a hybrid animal. It should have the body, four legs, feet, and tail of a lizard and the head, short neck, and flippers of a king penguin.
\end{lstlisting}
\noindent
\textbf{For property-based:}
\begin{lstlisting}[style=prompt]
Generate a realistic image of an object with the following properties:

{properties}
\end{lstlisting}

We observe that property-based generation produces more cohesive compositional concepts than prompt-only generation, which tends to simply assemble components from the constituents without coherently integrating them.

%% file: supplements/supp_figures/editing_add.tex
\begin{figure*}[htbp!]
    \centering
    \includegraphics[width=\linewidth]{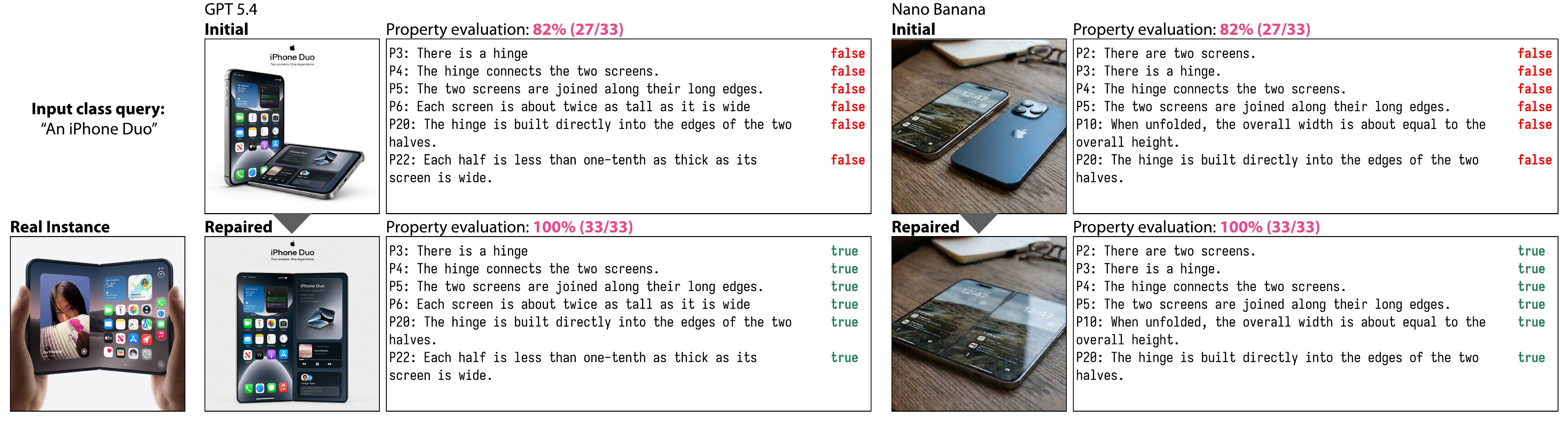}
    \vspace{-1em}
    \caption{Additional image editing results. Given an initial generation, we verify it against our extracted properties and iteratively refine it using feedback on violated properties.}
    \label{fig:editing_add}

\end{figure*}

%% file: supplements/supp_figures/gen_add.tex
\begin{figure*}[htbp!]
    \centering
    \includegraphics[width=\linewidth]{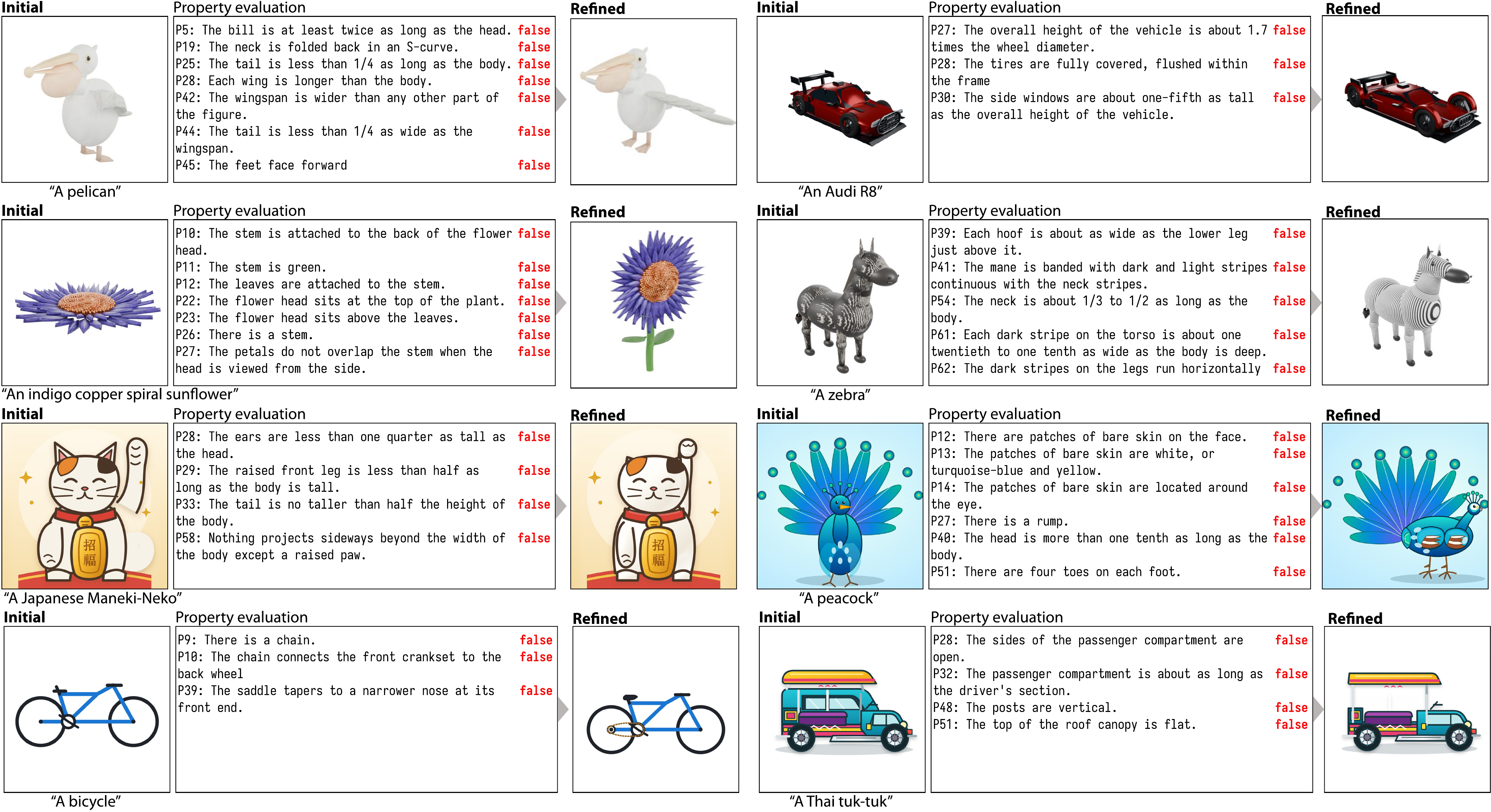}
    \vspace{-20pt}
    \caption{Additional repair results with Blender and SVG. We verify initial generations against our extracted properties and iteratively repair them using feedback on violated properties.}
    \label{fig:gen_add}
    \vspace{-5pt}
\end{figure*}

%% file: supplements/supp_figures/ranking.tex
\begin{figure*}[htbp!]
    \centering
    \includegraphics[width=\linewidth]{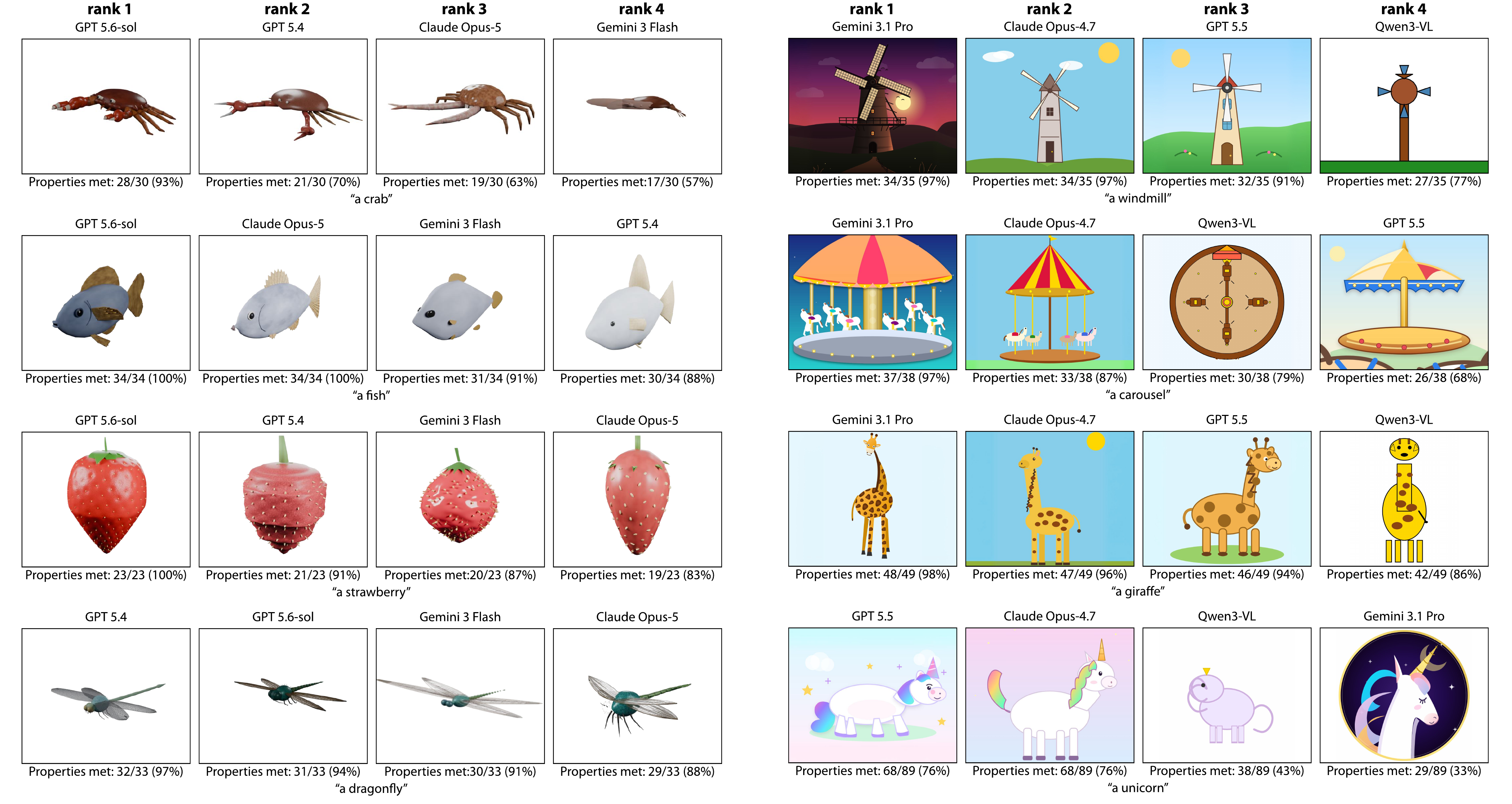}
    \vspace{-1em}
    \caption{We rank generated assets based on the proportion of discovered properties they satisfy. Note that some generations achieve identical property satisfaction rates (e.g., those ranked first and second).}
    \label{fig:ranking}
\end{figure*}

%% file: figures/hybrid_generation.tex
\begin{figure*}[!t]
    \centering
    \includegraphics[width=\textwidth]{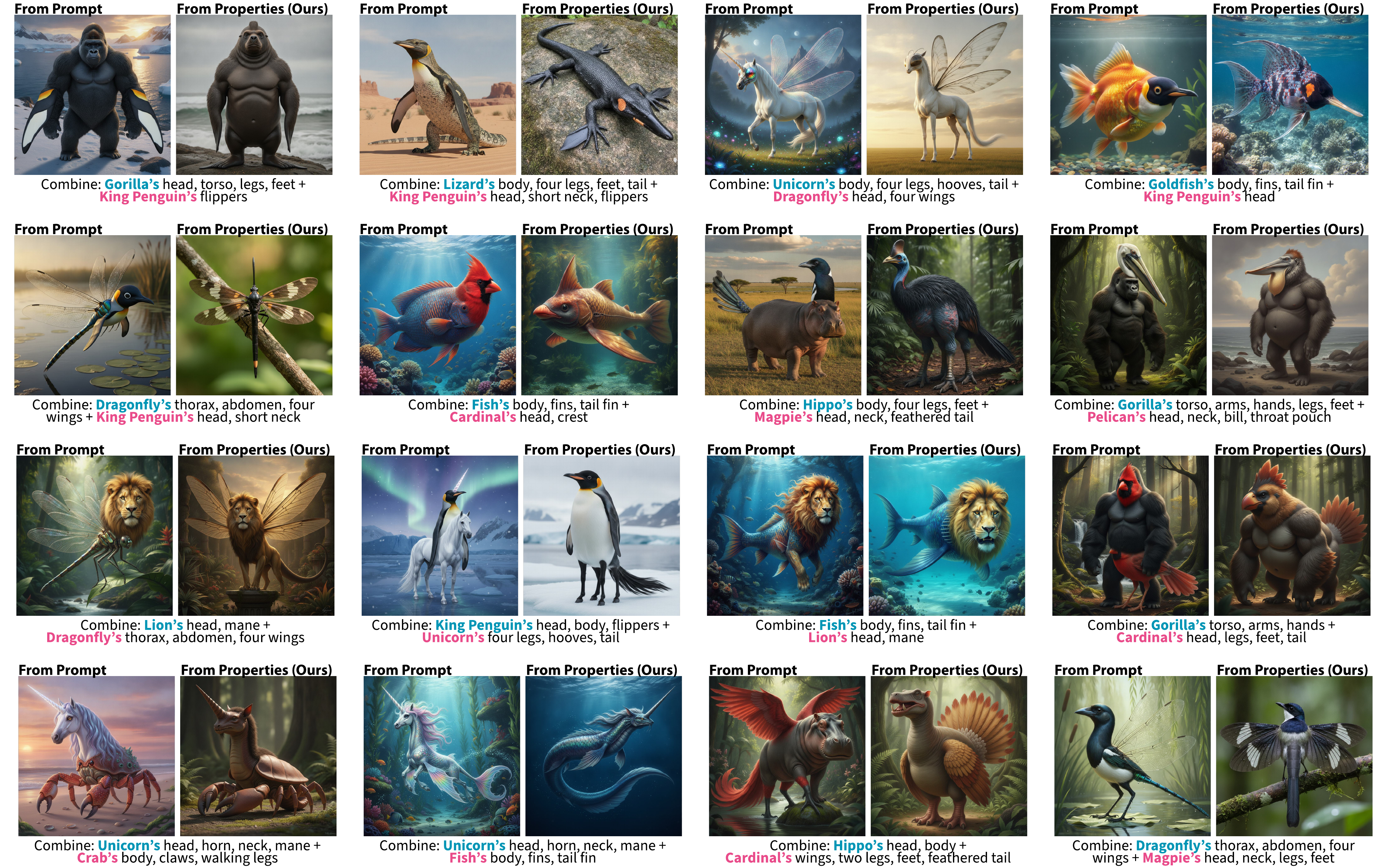}
    \vspace{-20pt}
    \caption{Concept mixing with properties. We compare generation results with prompt-only and with properties, where the properties-based generation results in a more cohesive generation.}
    \vspace{-5pt}
    \label{fig:image}
\end{figure*}

%% file: supplements/properties_and_ce_add.tex
\suppsection{Examples of extracted properties and demonstration of the full process}
\label{sec:prop_examples}
\suppsubsection{Complete set of properties}
\noindent\textbf{Query Class: ``A Pembroke Corgi''}
\begin{lstlisting}[style=prompt]
P1: The legs are about one quarter as long as the body.
P2: There are four legs.
P3: The ears are either erect or folded flat back against the head.
P4: The ears are triangular.
P5: The neck is less than one quarter as long as the body.
P6: The body is covered in fur.
P7: The coat is either black, tan, and white, or has white markings and is red-tan, pale light fawn-tan, or sable with a red-brown base and black-tipped hairs.
P8: There is a white patch on the chest.
P9: The tail is less than one tenth as long as the body, or one third to one half as long.
P10: The muzzle is about half as long as the skull.
P11: The ears are attached to the top of the head.
P12: The head is about one quarter to one third as long as the body.
P13: The head is narrower than the body.
P14: The ears are one quarter to one third as tall as the body is long, erect and one eighth to one sixth as tall, or laid back against the head and one tenth to one fifth as tall.
P15: The legs attach to the underside of the body.
P16: Either the feet rest on the ground with the body above it; the belly rests on the ground with the body not above it and the hind legs stretched out behind the body; the feet are above the body with the back resting on the ground; or there are four feet and none is attached to the ground.
P17: The tail, when present, attaches to the rear end of the body.
P18: The forehead has no appendage between the ears.
P19: The legs are furred and white, tan, or red with white markings on the feet.
P20: The muzzle is blunt, or pointed and either narrow or tapering and pointing toward the nose.
P21: The body is 0.5 to 0.75 times as long as it is tall at the shoulder with the torso upright above the haunch; curled into a rounded oval 1 to 1.5 times as long as it is tall with the head resting on the haunch; 1.4 to 1.5 times as long as it is tall at the shoulder; or about twice as long as it is tall at the shoulder.
P22: The neck attaches to the front end of the body.
P23: The head is beside the tail with the body curled, at the opposite end of the body from the tail, or at the opposite end of the body from the rump with no visible tail on the rump.
P24: Each foot is less than one fifth as long as the body.
P25: Each foot is about as wide as the leg it ends.
P26: The feet are oval.
P27: Two of the legs attach to the underside near the front end of the body.
P28: Two of the legs attach to the underside near the rear end of the body.
P29: The front legs and rear legs are one tenth to one quarter of the body's length apart, more than half of it apart, or both beneath the body and less than one tenth of its length apart.
P30: The muzzle either points forward, away from the rear end, or points backward toward the rear end while over the shoulder, resting on the haunch, or against the rump or hind leg.
P31: The ear openings face outward to the sides or toward the front end, or face toward the rear end with the ears lying flat against the head.
P32: There are two ears.
P33: There are two eyes.
P34: The eyes are on the head.
P35: The eyes are on the front of the face, above the base of the muzzle.
P36: The body has no eyes.
P37: The two ears are separated by a gap across the top of the head.
P38: Each eye is less than one quarter as wide as the head.
P39: The two eyes together cover less than half of the face.
P40: The tail, when present, is less than one third as thick as the body.
P41: The tail, when present, tapers toward its tip.
P42: The two eyes are side by side at the same height on the face.
P43: The two eyes are on opposite sides of the face's vertical centerline.
P44: The mouth is at the front end of the muzzle, below the nose.
P45: The chest has no opening.
P46: Each leg is about one quarter as thick as the body is wide.
P47: Each leg is about half as thick as it is long.
P48: The body is less than half as wide as it is long.
P49: The body is no wider than it is tall at the shoulder, or 1.5 to 2 times as long as it is tall at the shoulder.
P50: The two front legs are separated from each other by less than half the length of the body.
P51: The neck is narrower than the body.
P52: The neck is wider than it is deep from front to back, by no more than about 1.5 times.
P53: The teeth do not extend below the chin.
P54: There are no tusks.
\end{lstlisting}

\noindent\textbf{Query Class: ``A camel''}
\begin{lstlisting}[style=prompt]
P1: There are one or two humps.
P2: The hump is on the back.
P3: There are no horns.
P4: The legs are about as long as the torso is deep from back to belly or longer.
P5: Either the hump is above the back and rises above it by at least a quarter of the torso's depth, or there are two soft humps that droop and flop over to one side and sit above the back but rise no more than one tenth of the torso's depth above it.
P6: Either the hump is in the middle of the back and not above the shoulder, or there are two humps, one toward the front of the back over the shoulders and one toward the rear.
P7: The neck is about as long as the head or longer.
P8: The neck either curves down from the shoulder and then up to the head and is attached to both; curves down all the way to the head with no upward turn, with the head level with the ground; slopes down all the way to the head, with the muzzle pointing down and the head near the ground; or is nearly upright, attached to the shoulder, and does not curve down all the way to the head.
P9: The feet are broad.
P10: The feet are pads.
P11: The feet are two-toed.
P12: The ears are small relative to the head.
P13: The ears are rounded.
P14: The coat covers the torso and is short, or shaggy and thick.
P15: The upper lip is split.
P16: There is no loose dewlap hanging from the throat.
P17: The neck is shorter than the torso.
P18: The legs attach to the underside of the torso.
P19: Either the legs are attached to the torso and the feet and run vertically downward or diagonally, or the legs are folded beneath the torso with the feet tucked under it, or the front legs are bent and rest on the knees while the hind legs run vertically downward and are attached to the feet.
P20: The belly either rests on the ground or is above it by at least the depth of the torso.
P21: The head is either a little above the hump and higher off the ground than it; at about the same height above the ground as the hump; level with the ground and below the hump; well under the hump, level with the feet and below the knees, with the neck stretched down and forward; or far above the hump at 1.33 to 1.5 times its height off the ground, with the neck stretched upward.
P22: There are four legs.
P23: The legs are arranged as one front pair and one rear pair.
P24: The front pair of legs is beneath the shoulders.
P25: The rear legs are beneath the hips, are extended behind the hips, or lie flat at the side of the torso, pointing sideways and stretched out from the hips.
P26: Either no leg is attached to the underside of the torso between the front and rear legs, or the legs are folded beneath the underside of the torso.
P27: The muzzle extends beyond the front of the head by less than about half the head's length.
P28: The nostrils are slits.
P29: The nostrils are located at the front end of the muzzle near the upper lip.
P30: The tail is less than about half as long as the torso.
P31: The tail is attached to the rump and either hangs from it, is raised and held out behind it, or rests on the ground beside the hind legs.
P32: The tail does not touch the ground when the camel stands.
P33: The tail is narrower at its base than one leg is thick at the thigh.
P34: The torso is less than about three times as long as one leg.
P35: The torso is less than about twice as long as the height at the shoulder.
P36: The torso is less than about six times as long as the head.
P37: The hump rises above the back by less than about the depth of the torso.
P38: The hump rises above the back by less than the length of one leg.
P39: Each leg is shorter than about one and a half times the length of the torso.
P40: The height at the shoulder is less than about twice the length of the torso.
P41: Each leg is less than about twice as long as the neck.
P42: Each leg at the thigh is at least about a tenth as thick as the leg is long.
\end{lstlisting}

\noindent\textbf{Query Class: ``A snowman''}
\begin{lstlisting}[style=prompt]
P1: There are two or three spheres.
P2: The spheres are stacked vertically.
P3: The bottom sphere is the largest sphere.
P4: Either the top sphere is 1 to 1.5 times as wide as the middle sphere, or the middle sphere's diameter is smaller than the bottom sphere's and the top sphere's is smaller than the middle sphere's.
P5: The top sphere's diameter is 0.264 to 0.8375 times or 0.9 to 1 times that of the bottom sphere.
P6: The nose is round or carrot-shaped.
P7: The nose is on the top sphere.
P8: The nose is orange or black.
P9: There are two eyes.
P10: The eyes are either dark, or white with a black pupil inside that is less than half the eye's diameter.
P11: The eyes are dots, closed curved arcs, or ovals that are either vertical or white with a black pupil inside.
P12: The eyes are on the top sphere.
P13: There is no stick passing vertically through the spheres.
P14: The surfaces of the spheres have no holes.
P15: The surfaces of the spheres are matte, softly glossy, or sparkly, but not mirror-polished.
P16: The bottom sphere rests on the snowy base or the ground, or has its lower half inside the snowdrift.
P17: There are no feet or legs beneath the bottom sphere.
P18: There are no ears on the top sphere.
P19: There are no wings.
P20: The spheres are smooth and neither fibrous nor fluffy, lumpy and rough, or granular and powdery and not smooth.
P21: Either the top sphere is 1.25 to 2 times as wide as the middle sphere, or the middle sphere's diameter is smaller than the bottom sphere's and the top sphere's is smaller than the middle sphere's.
P22: The nose either points horizontally forward, is a round knob that does not point in any direction, or is carrot-shaped and points horizontally off to the side or downward at an angle.
P23: The eyes are on the front side of the top sphere.
P24: The nose is on the front side of the top sphere.
P25: The nose is shorter than the diameter of the top sphere.
P26: The spheres are the largest parts of the figure.
P27: The figure's overall horizontal extent is less than about twice its height.
P28: No sticks protrude upward from the top of the top sphere.
P29: The spheres are white, and either there are no markings on their backs, or a colored knit scarf between the top and middle spheres crosses their backs, or two scarf tails hang down over the back of the middle sphere.
P30: Either there are no dark spots on the top sphere, or a black top hat sits on top of it and the eyes and mouth are dark.
P31: There are at most two arms protruding from the spheres.
P32: No arms protrude from the front or back side of the spheres.
P33: The eyes are above the nose.
P34: The eyes are in the upper half of the top sphere.
P35: The nose is at about mid-height of the top sphere.
P36: Each eye's diameter is either less than one fifth of the top sphere's, or 0.25 to 0.33 times it with the eye round or oval.
P37: The eyes cover either less than one tenth of the top sphere's area or one quarter to one half of it.
P38: There are at most about six buttons on the front of the spheres below the top sphere.
P39: Most of the front surface of the spheres below the top sphere is white.
P40: Any buttons on the spheres below the top sphere are arranged in a single vertical column down the front center.
P41: Either the middle sphere's diameter is at most the bottom sphere's and the top sphere's diameter is at most the middle sphere's or the top sphere is 1.5 to 2 times as wide as the middle sphere, or the top sphere's diameter is 1.25 to 2 times the middle sphere's.
P42: The top sphere is the smallest sphere.
P43: The top sphere's diameter is at most 0.8 times or 0.9 to 1 times that of the bottom sphere.
P44: Either the upper junction is narrower than half the top sphere's diameter and the lower junction narrower than half the middle sphere's; or both junctions are circular, the upper one 0.8 to 0.9 times the top sphere's diameter and the lower one 0.8 to 0.9 times the middle sphere's, with the top sphere overlapping the middle sphere and the middle sphere overlapping the bottom one; or the waist is smoothly blended and 0.67 to 1 times as wide as the top sphere's diameter; or both junctions are flat, the upper one 0.67 to 1 times the top sphere's diameter and the lower one 0.67 to 1 times the middle sphere's.
P45: Either the spheres are distinct balls, or the top sphere is on top of the bottom sphere, which is a merged blob or egg-shaped.
P46: Either there are no seams and the spheres form one continuous, smoothly blended surface; or the scarf covers the upper junction and there is no seam on it; or there are seams on both the upper and lower junctions; or a long garment covers the lower junction and there is no seam on it.
\end{lstlisting}

\noindent\textbf{Query Class: ``A three-tailed crimson fox''}
\begin{lstlisting}[style=prompt]
P1: There are three tails.
P2: The fur is crimson.
P3: There are four legs.
P4: There are two ears.
P5: The ears are pointed.
P6: The ears are laid back, erect, or flattened back against the head.
P7: The ears are on top of the head.
P8: The body is covered in fur.
P9: The tails are bushy.
P10: The torso is longer than the head.
P11: Each tail is either shorter than the torso or 1.25 to 2 times as long as it.
P12: The snout is 0.2 to 0.33, 0.8 to 1.25, or 1.5 to 2 times as long as the rest of the head.
P13: The tails attach at the rear end of the torso.
P14: The tail tips are white, crimson, black, or orange-gold and flame-like.
P15: The neck is shorter than the head.
P16: The torso is no more than about three times as long as the legs.
P17: The front and hind legs are less than twice the leg length apart, or the front legs extend forward and the hind legs back and they are at most four times the leg length apart.
P18: The snout tapers toward the nose.
P19: The ear tips have no tufts, or their tufts are less than half as tall as the ears.
P20: The snout is at least half as long as the rest of the head, or 0.2 to 0.33 times as long with a rounded tip, or 0.1 to 0.25 times as long with a round head.
P21: Each ear is shorter than the head.
P22: The head is attached at the front end of the torso.
P23: The neck is attached to the torso, either at its front end, pointing upward or forward or bending back and around with the head resting on the tails, or at the top of the chest, pointing straight up.
P24: The front legs are about as long as the hind legs.
P25: The tails are attached to the rump and extend backward, curl over the back while fanning upward, wrap around the torso, or curl forward around the front legs.
P26: Each tail is at least about half as long as the torso.
P27: The torso is longer than it is wide, or round and squat and at least 0.8 times as long as it is wide.
P28: The head is wedge-shaped and narrows from the ears toward the nose, or is blunt and broad with a short muzzle that is wide from the ears to the nose, or is round with a tiny button snout at its front.
P29: The snout is less than half as wide as the head at the cheeks.
P30: The neck fur is 0.8 to 1.25 times as long as the shoulder fur, or forms a puffed-out collar 1.5 to 2 times as long, or a fluffy ruff 2 to 3 times as long.
P31: Each leg is at most about two-thirds as long as the torso.
P32: The torso is at least about twice as thick as a leg.
P33: The torso is one third to one half as wide as the head or at least two thirds as wide.
P34: Each ear is at least about half as long as the head.
P35: The shoulders are about as wide as the hips.
P36: The legs attach to the underside of the torso.
P37: The legs are either attached to the torso and point sideways or downward or lie horizontal with the hind legs stretched back and the front legs forward, or are folded against the torso without pointing downward.
P38: The legs are positioned beneath the torso rather than out to the sides of the flanks.
P39: The belly is at least half the leg length above the ground or rests on it, or the legs are folded beneath the torso and the belly is not between one quarter and one half the leg length above the ground.
P40: The throat and chest fur is white, pale gold, crimson, bright orange, or cream.
P41: The front legs attach near the front end of the torso, below the shoulders.
P42: The hind legs attach near the rear end of the torso, below the hips.
P43: There are two eyes.
P44: The eyes are on the head.
P45: The eyes are on the face, above the snout and below the ears.
P46: The two ears are positioned side by side, one on the left and one on the right of the head.
P47: The ears are spaced apart across the width of the head.
P48: The ears are mirrored about the head, or, if not, one ear is turned backward while the other points forward, one is cocked higher than the other, or one is bent over at the tip while the other is upright.
P49: The torso is longer than it is tall, or rounded and at least 0.8 times as long as it is tall, or upright above the hind legs and 1.5 to 2 times as tall as it is long.
P50: The head is at least about a quarter as long as the torso.
P51: The torso is curved into a ring, lies horizontally along the ground, is diagonal to the ground, or is upright, angled up from the hind legs, and not along the ground.
P52: The torso is no more than about as tall as the legs are long plus the torso's own length.
P53: The nose tip is pink, dark red, or black.
P54: Each tail is at least half as thick as the torso, or tapers to a thin flame-wisp tip and is at least 0.1 times as thick but not between one quarter and one half as thick, or is ribbon-like and slender and 0.1 to 0.2 times as thick.
P55: The muzzle either has no puffy, rounded whisker pads on it or has puffy, rounded whisker pads on it.
P56: The backs of the ears are solid crimson, darker than the surrounding crimson fur, or bright flame-gold and lighter than that fur.
\end{lstlisting}

\suppsubsection{Counterexample generation and property update process}
\noindent\textbf{Query Class: ``A gorilla''}

\begin{lstlisting}[style=prompt]
## Iteration 0 (seed)

Proposed: "The arms are longer than the legs."

    - P1: There are arms.
    - P2: There are legs.
    - P3: The arms are longer than the legs.

## Iteration 1

Set before this iteration: **3 properties**.

**Sufficiency counterexamples** — things that have every current property but are not members:

- SC1 gibbon — A small, slender, lightweight ape with a shaggy coat and extremely long arms that swings through the treetops, looking nothing like a massive gorilla.
- SC2 three-toed sloth — A slow, shaggy, grayish-brown tree mammal with a small round face, which hangs upside down from branches by long hooked-claw front limbs that are much longer than its hind limbs.
- SC3 six-armed gorilla — A gorilla-like body with three pairs of long arms running down its torso and two short legs, so its arms are still longer than its legs but it looks like a many-limbed creature rather than a gorilla.
- SC4 head-legged gorilla — A gorilla-like creature whose two short legs grow from the top of its head while its long arms stay at the shoulders, so the arms are still longer than the legs but its outline is nothing like a gorilla's.

**Generated properties** — each statement, what it rules out, its atomic properties and their necessity check:

- S1: "There are two arms."  
  rules out: SC3 six-armed gorilla
    - P4: There are two arms.
- S2: "The legs attach at the bottom of the torso."  
  rules out: SC4 head-legged gorilla
    - P5: There is a torso.
    - P6: The legs attach at the bottom of the torso.
- S3: "The hands have five fingers."  
  rules out: SC2 three-toed sloth
    - P7: There are hands.
    - P8: There are fingers.
    - P9: The hands have five fingers.
- S4: "The fur is black."  
  rules out: SC2 three-toed sloth
    - P10: There is fur.
    - P11: The fur is black. — **updated**
      - **Necessary counterexamples**:
        - NC1: a silverback gorilla with silver-gray fur across its back and hips
        - NC2: a western lowland gorilla with brownish-gray fur and a reddish-brown crown
      - Updated to: *The fur is black, or brownish-gray with a reddish-brown crown on the head.*
- S5: "The face is bare of fur."  
  rules out: SC2 three-toed sloth
    - P12: There is a face.
    - P13: The face is bare of fur.
- S6: "The torso is wider than the head."  
  rules out: SC1 gibbon
    - P14: There is a head.
    - P15: The torso is wider than the head.
- S7: "The arms are about one-third as thick as the torso is wide."  
  rules out: SC1 gibbon
    - P16: The arms are about one-third as thick as the torso is wide.
- S8: "The brow ridge protrudes above the eyes."  
  rules out: SC1 gibbon, SC2 three-toed sloth
    - P17: There is a brow ridge.
    - P18: There are eyes.
    - P19: The brow ridge protrudes above the eyes.
- S9: "The top of the head has a raised crest."  
  rules out: SC1 gibbon, SC2 three-toed sloth
    - P20: There is a crest. — **tautology** (left out)
      - **Necessary counterexamples**:
        - NC1: an adult female gorilla with a rounded head and no prominent crest
      - Not in the final set.
    - P21: The crest is on the top of the head. — **tautology** (left out)
      - **Necessary counterexamples**:
        - NC1: an adult female gorilla with no prominent crest on the top of the head
      - Not in the final set.
    - P22: The crest is raised. — **updated**
      - **Necessary counterexamples**:
        - NC1: an adult female gorilla with a low, rounded head and no raised crest
      - Updated to: *The crest is raised, or there is no crest and the head is low and rounded.*
- S10: "The nostrils are flared."  
  rules out: SC1 gibbon, SC2 three-toed sloth
    - P23: There are nostrils.
    - P24: The nostrils are flared.
- S11: "The neck is shorter than the head is tall."  
  rules out: SC1 gibbon
    - P25: There is a neck.
    - P26: The neck is shorter than the head is tall.

## Iteration 2

Set before this iteration: **24 properties**.

**Sufficiency counterexamples** — things that have every current property but are not members:

- SC1 six-legged gorilla — A dark-furred, bare-faced ape body with two long five-fingered arms, but six short legs in a row along the bottom of its wide torso, giving it an insect-like, many-legged stance.
- SC2 long-headed gorilla — A gorilla body with normal long arms and short legs, but a head stretched into a narrow, horse-like shape twice the height of a normal gorilla's, still with the brow ridge over the eyes, flared nostrils and a short neck.

**Generated properties** — each statement, what it rules out, its atomic properties and their necessity check:

- S1: "There are two legs."  
  rules out: SC1 six-legged gorilla
    - P27: There are two legs.
- S2: "The head is about one-fifth as tall as the body."  
  rules out: SC2 long-headed gorilla
    - P28: There is a body.
    - P29: The head is about one-fifth as tall as the body. — **updated**
      - **Necessary counterexamples**:
        - NC1: a gorilla sitting upright, with the head about one-third as tall as the seated body
        - NC2: a gorilla knuckle-walking on all fours, with the head about one-third to one-half as tall as the body's height at the shoulder
        - NC3: an adult male silverback gorilla with a tall sagittal crest, with the head noticeably more than one-fifth as tall as the body
      - Updated to: *The head is about one fifth as tall as the torso, about one third as tall when the torso is seated, one quarter to one third as tall with the crest on top of it, or one third to one half as tall as the torso is at the shoulder.*
- S3: "The head is about as wide as it is tall."  
  rules out: SC2 long-headed gorilla
    - P30: The head is about as wide as it is tall. — **updated**
      - **Necessary counterexamples**:
        - NC1: an adult male silverback gorilla with a tall, domed head from its sagittal crest
        - NC2: an adult male mountain gorilla with a high, peaked crown
      - Updated to: *The head is 0.8 to 1.25 times as wide as it is tall, or 1.25 to 1.5 times as tall as it is wide with either a high, peaked crown or a domed crest on top.*
- S4: "The legs are about one-third as thick as the torso is wide."  
  rules out: SC1 six-legged gorilla
    - P31: The legs are about one-third as thick as the torso is wide.
- S5: "The muzzle protrudes less than half the head's height beyond the eyes."  
  rules out: SC2 long-headed gorilla
    - P32: There is a muzzle.
    - P33: The muzzle protrudes less than half the head's height beyond the eyes.

## Iteration 3

Set before this iteration: **31 properties**.

**Sufficiency counterexamples** — things that have every current property but are not members:

- SC1 one-eyed cyclops gorilla — A gorilla-shaped ape with a single large eye centered under its brow ridge in an otherwise bare, flat-nosed face.
- SC2 giant-eared gorilla — A gorilla-proportioned dark-furred ape whose ears are enormous flapping sheets, each as large as its torso, like an elephant's ears.

**Generated properties** — each statement, what it rules out, its atomic properties and their necessity check:

- S1: "There are two eyes."  
  rules out: SC1 one-eyed cyclops gorilla
    - P34: There are two eyes.
- S2: "The eyes are side by side below the brow ridge."  
  rules out: SC1 one-eyed cyclops gorilla
    - P35: The eyes are side by side below the brow ridge.
- S3: "There are ears."  
  rules out: none
    - P36: There are ears.
- S4: "The ears are smaller than the eyes are apart."  
  rules out: SC2 giant-eared gorilla
    - P37: The ears are smaller than the eyes are apart.
- S5: "Each ear is less than one-tenth as tall as the torso."  
  rules out: SC2 giant-eared gorilla
    - P38: Each ear is less than one-tenth as tall as the torso.
- S6: "The ears lie close against the sides of the head."  
  rules out: SC2 giant-eared gorilla
    - P39: The ears lie close against the sides of the head.

## Iteration 4

Set before this iteration: **37 properties**.

**Sufficiency counterexamples** — things that have every current property but are not members:

- SC1 head-armed gorilla — A dark-furred, bare-faced gorilla whose two long arms sprout straight up from the crown of its head instead of from the shoulders, so it looks like a furry tree with branches.
- SC2 ski-footed gorilla — A normally proportioned dark-furred gorilla standing on two enormous flat feet, each stretching out longer than its entire body like a pair of skis.

**Generated properties** — each statement, what it rules out, its atomic properties and their necessity check:

- S1: "The arms attach at the shoulders on the upper sides of the torso."  
  rules out: SC1 head-armed gorilla
    - P40: There are shoulders.
    - P41: The arms attach at the shoulders on the upper sides of the torso.
- S2: "There are shoulders."  
  rules out: SC1 head-armed gorilla
    - (nothing new: the set already states it)
- S3: "The head sits on the neck above the shoulders."  
  rules out: SC1 head-armed gorilla
    - P42: The head sits on the neck.
    - P43: The head is above the shoulders. — **updated**
      - **Necessary counterexamples**:
        - NC1: a gorilla lying on its back or side resting
        - NC2: a gorilla knuckle-walking on all fours
        - NC3: a gorilla with its head lowered to drink or forage on the ground
      - Updated to: *The head is above the shoulders, in front of them at or below their level, in front of the forelimbs and below the shoulders while lowered toward the ground, or in line with the torso and level with the shoulders beside them.*
- S4: "The top of the head has no limbs attached."  
  rules out: SC1 head-armed gorilla
    - P44: The top of the head has no limbs attached.
- S5: "There are feet."  
  rules out: none
    - P45: There are feet.
- S6: "Each foot is less than one-quarter as long as the body is tall when standing."  
  rules out: SC2 ski-footed gorilla
    - P46: Each foot is less than one-quarter as long as the body is tall when standing.
- S7: "Each foot is shorter than the hand is long."  
  rules out: SC2 ski-footed gorilla
    - P47: Each foot is shorter than the hand is long. — **updated**
      - **Necessary counterexamples**:
        - NC1: an adult male silverback gorilla whose foot is longer than its hand
        - NC2: an adult female western lowland gorilla whose foot is longer than its hand
        - NC3: a mountain gorilla whose foot is longer than its hand
      - Updated to: *Each foot is either shorter than the hand or 1.1 to 1.3 times as long as it.*
- S8: "The feet have five toes each."  
  rules out: SC2 ski-footed gorilla
    - P48: There are toes.
    - P49: The feet have five toes each.
- S9: "Each foot has a big toe set apart from the other toes."  
  rules out: SC2 ski-footed gorilla
    - P50: Each foot has a big toe.
    - P51: The big toe is set apart from the other toes.

## Iteration 5

Set before this iteration: **49 properties**.

**Sufficiency counterexamples** — things that have every current property but are not members:

- SC1 gorilla with extremely elongated arms — A dark-furred, bare-faced gorilla whose two arms, still about one-third as thick as its torso is wide, stretch about three times its standing height so that long lengths of arm trail along the ground around it like a spider's limbs.
- SC2 floor-length shaggy-furred gorilla — A gorilla whose dark fur grows into a long, mop-like shag that hangs past its knees to the ground and hides the outline of its limbs and torso, leaving only the bare face and hands showing, so it looks like a shapeless dark heap of hair.

**Generated properties** — each statement, what it rules out, its atomic properties and their necessity check:

- S1: "Each arm is less than one and a half times as long as the body is tall when standing."  
  rules out: SC1 gorilla with extremely elongated arms
    - P52: Each arm is less than one and a half times as long as the body is tall when standing.
- S2: "When standing upright, the hands hang no lower than the knees."  
  rules out: SC1 gorilla with extremely elongated arms
    - P53: There are knees.
    - P54: When standing upright, the hands hang no lower than the knees. — **updated**
      - **Necessary counterexamples**:
        - NC1: an adult male silverback western lowland gorilla standing upright with its hands hanging below its knees
        - NC2: an adult female gorilla standing upright with its hands hanging below its knees
        - NC3: a mountain gorilla standing upright with its hands hanging below its knees
      - Updated to: *If the torso stands upright and some hand hangs below the knees, then the hands hang below the knees.*
- S3: "The fur is shorter than one-quarter of the leg's length."  
  rules out: SC2 floor-length shaggy-furred gorilla
    - P55: The fur is shorter than one-quarter of the leg's length.
- S4: "The outlines of the limbs and torso are visible through the fur."  
  rules out: SC2 floor-length shaggy-furred gorilla
    - P56: The outlines of the limbs and torso are visible through the fur. — **updated**
      - **Necessary counterexamples**:
        - NC1: a mountain gorilla with long, thick, shaggy fur that hides the outlines of its limbs and torso
      - Updated to: *The outlines of the torso and limbs are visible through the fur, or they are hidden beneath fur that is long, shaggy, and thick.*
- S5: "The feet are uncovered by fur."  
  rules out: SC2 floor-length shaggy-furred gorilla
    - P57: The feet are uncovered by fur.

## Iteration 6

Set before this iteration: **55 properties**.

**Sufficiency counterexamples** — things that have every current property but are not members:

- SC1 belly-mouthed gorilla — A gorilla whose mouth has moved off the muzzle to the middle of its furred belly, so its face has only a brow ridge, eyes, flared nostrils and a closed, lipless muzzle.

**Generated properties** — each statement, what it rules out, its atomic properties and their necessity check:

- S1: "There is a mouth."  
  rules out: none
    - P58: There is a mouth.
- S2: "The mouth is on the muzzle below the nostrils."  
  rules out: SC1 belly-mouthed gorilla
    - P59: The mouth is on the muzzle below the nostrils.
- S3: "There are lips."  
  rules out: SC1 belly-mouthed gorilla
    - P60: There are lips.
- S4: "The belly is uninterrupted by any opening."  
  rules out: SC1 belly-mouthed gorilla
    - P61: There is a belly.
    - P62: The belly is uninterrupted by any opening.

## Iteration 7

Set before this iteration: **60 properties**.

**Sufficiency counterexamples** — things that have every current property but are not members:

- SC1 wafer-thin gorilla — An otherwise ordinary dark-furred, silverbacked gorilla whose torso is front-to-back as thin as a plank, so that from the side the body looks like a flat furry board with limbs and a head attached.
- SC2 slab-wide gorilla — A dark-furred gorilla whose torso is stretched sideways into a broad horizontal slab about five times as wide as its head, with the small head and short neck centered on top, massively thick arms (still about one-third the torso's width) hanging from the far upper corners down past the knees, and two equally thick legs at the bottom, so it looks like a furry bench with limbs rather than an ape.

**Generated properties** — each statement, what it rules out, its atomic properties and their necessity check:

- S1: "The torso is at least half as deep front-to-back as it is wide."  
  rules out: SC1 wafer-thin gorilla
    - P63: The torso is at least half as deep front-to-back as it is wide.
- S2: "The chest bulges in a rounded curve when seen from the side."  
  rules out: SC1 wafer-thin gorilla
    - P64: There is a chest.
    - P65: The chest bulges in a rounded curve when seen from the side.
- S3: "The torso is about two to three times as wide as the head."  
  rules out: SC2 slab-wide gorilla
    - P66: The torso is about two to three times as wide as the head.
- S4: "The torso is at least as tall as it is wide."  
  rules out: SC2 slab-wide gorilla
    - P67: The torso is at least as tall as it is wide.

## Iteration 8

Set before this iteration: **65 properties**.

**Sufficiency counterexamples** — things that have every current property but are not members:

- SC1 saucer-eyed gorilla — A gorilla-bodied ape whose two side-by-side eyes are so huge, like a tarsier's, that each one covers almost half of its bare face beneath the brow ridge.

**Generated properties** — each statement, what it rules out, its atomic properties and their necessity check:

- S1: "Each eye is less than one-tenth as wide as the face."  
  rules out: SC1 saucer-eyed gorilla
    - P68: Each eye is less than one-tenth as wide as the face. — **updated**
      - **Necessary counterexamples**:
        - NC1: an adult female gorilla with each eye about one-eighth as wide as the face
      - Updated to: *Each eye is at most 0.15625 times as wide as the face.*
- S2: "The distance between the eyes is at least as great as the width of one eye."  
  rules out: SC1 saucer-eyed gorilla
    - P69: The distance between the eyes is at least as great as the width of one eye.
- S3: "Each eye is less than one-quarter as tall as the face."  
  rules out: SC1 saucer-eyed gorilla
    - P70: Each eye is less than one-quarter as tall as the face.
- S4: "The eyes are narrower than the nose."  
  rules out: SC1 saucer-eyed gorilla
    - P71: There is a nose.
    - P72: The eyes are narrower than the nose.

## Iteration 9

Set before this iteration: **70 properties**.

**Sufficiency counterexamples** — things that have every current property but are not members:

- SC1 long-nosed gorilla — A gorilla whose nose is greatly enlarged into a long, fleshy, trunk-like proboscis that hangs down past its chin, with the flared nostrils at the tip and the mouth still below them on the short muzzle.

**Generated properties** — each statement, what it rules out, its atomic properties and their necessity check:

- S1: "The nose does not extend below the upper lip."  
  rules out: SC1 long-nosed gorilla
    - P73: There is an upper lip.
    - P74: The nose does not extend below the upper lip.
- S2: "The nose protrudes from the face less than the muzzle does."  
  rules out: SC1 long-nosed gorilla
    - P75: The nose protrudes from the face less than the muzzle does.
- S3: "The nose is less than one-quarter as long as the head is tall."  
  rules out: SC1 long-nosed gorilla
    - P76: The nose is less than one-quarter as long as the head is tall.
- S4: "The nose is broader than it is long."  
  rules out: SC1 long-nosed gorilla
    - P77: The nose is broader than it is long.
- S5: "The nostrils sit directly above the mouth."  
  rules out: SC1 long-nosed gorilla
    - P78: The nostrils sit directly above the mouth.
- S6: "The chin is unobstructed by any overhanging part."  
  rules out: SC1 long-nosed gorilla
    - P79: There is a chin.
    - P80: The chin is unobstructed by any overhanging part.

## Iteration 10

Set before this iteration: **78 properties**.

**Sufficiency counterexamples** — things that have every current property but are not members:

- SC1 quill-coated gorilla — A gorilla-shaped ape whose dark fur grows as short, stiff, bristling spines standing straight out from the body like a porcupine's coat, still shorter than a quarter of the leg's length and with a bare face and feet.
- SC2 gape-mouthed gorilla — A gorilla-shaped ape whose lipped mouth, still on the muzzle just below the nostrils, is so enormously wide that it stretches as a huge slit around the head nearly from ear to ear.

**Generated properties** — each statement, what it rules out, its atomic properties and their necessity check:

- S1: "The fur lies flat against the body."  
  rules out: SC1 quill-coated gorilla
    - P81: The fur lies flat against the body. — **updated**
      - **Necessary counterexamples**:
        - NC1: a mountain gorilla with long, thick, shaggy fur that stands out from the body
        - NC2: an eastern lowland (Grauer's) gorilla with a long, shaggy coat
        - NC3: a gorilla with its hair bristling and standing up during a chest-beating display
      - Updated to: *The fur lies flat against the torso, stands up away from it, or stands out outward from it and is shaggy and either thick or long.*
- S2: "The fur is made of soft, flexible hairs."  
  rules out: SC1 quill-coated gorilla
    - P82: There are hairs.
    - P83: The fur is made of soft, flexible hairs.
- S3: "The mouth is narrower than the head is wide."  
  rules out: SC2 gape-mouthed gorilla
    - P84: The mouth is narrower than the head is wide.
- S4: "The corners of the mouth lie on the front of the muzzle, well forward of the ears."  
  rules out: SC2 gape-mouthed gorilla
    - P85: The corners of the mouth lie on the front of the muzzle, well forward of the ears.

## Stop

Stopped at the cap (10 rounds); the last iteration still found counterexamples, so sufficiency is not established.

\end{lstlisting}

\noindent\textbf{Query Class: ``A three-tailed crimson fox''}
\begin{lstlisting}[style=prompt]
## Iteration 0 (seed)

Proposed: "There are three tails."

    - P1: There are tails.
    - P2: There are three tails.

## Iteration 1

Set before this iteration: **2 properties**.

**Sufficiency counterexamples** — things that have every current property but are not members:

- SC1 three-tailed lizard — A small brown lizard whose damaged tail grew back as three separate tails branching from the base.
- SC2 diamond kite with three tails — A paper diamond kite flying in the sky with three long ribbon tails streaming beneath it.
- SC3 plume-bundle fox — A crimson fox whose body and head have shrunk to a thumb-sized nub, so it looks like three huge red feather plumes tied together at one end.
- SC4 anteater-snouted fox — A crimson three-tailed fox whose snout is stretched into a long, thin, tube-like nose, so it looks like a red anteater with three bushy tails.

**Generated properties** — each statement, what it rules out, its atomic properties and their necessity check:

- S1: "The fur is crimson."  
  rules out: SC1 three-tailed lizard, SC2 diamond kite with three tails
    - P3: There is fur.
    - P4: The fur is crimson.
- S2: "There are four legs."  
  rules out: SC2 diamond kite with three tails, SC3 plume-bundle fox
    - P5: There are legs.
    - P6: There are four legs.
- S3: "There are two pointed, erect ears on top of the head."  
  rules out: SC1 three-tailed lizard, SC2 diamond kite with three tails, SC3 plume-bundle fox
    - P7: There are ears.
    - P8: There is a head.
    - P9: There are two ears.
    - P10: The ears are pointed.
    - P11: The ears are erect. — **updated**
      - **Necessary counterexamples**:
        - NC1: a three-tailed crimson fox with its ears flattened back against its head
        - NC2: a three-tailed crimson fox curled up asleep with its ears relaxed and laid back
      - Updated to: *The ears are laid back, erect, or flattened back against the head.*
    - P12: The ears are on top of the head.
- S4: "The body is covered in fur."  
  rules out: SC1 three-tailed lizard, SC2 diamond kite with three tails
    - P13: There is a body.
    - P14: The body is covered in fur.
- S5: "The tails are bushy."  
  rules out: SC1 three-tailed lizard, SC2 diamond kite with three tails
    - P15: The tails are bushy.
- S6: "The torso is longer than the head."  
  rules out: SC3 plume-bundle fox, SC2 diamond kite with three tails
    - P16: There is a torso.
    - P17: The torso is longer than the head.
- S7: "Each tail is shorter than the torso."  
  rules out: SC3 plume-bundle fox, SC2 diamond kite with three tails
    - P18: Each tail is shorter than the torso. — **updated**
      - **Necessary counterexamples**:
        - NC1: a three-tailed crimson fox with long, flowing kitsune-style tails, each longer than its torso
        - NC2: a three-tailed crimson fox in stylized anime or game art with oversized plume tails that each exceed its torso length
      - Updated to: *Each tail is either shorter than the torso or 1.25 to 2 times as long as it.*
- S8: "The snout is tapered and about as long as the rest of the head."  
  rules out: SC4 anteater-snouted fox, SC2 diamond kite with three tails, SC3 plume-bundle fox
    - P19: There is a snout.
    - P20: The snout is tapered. — **updated**
      - **Necessary counterexamples**:
        - NC1: a chibi or kawaii-style three-tailed crimson fox with a short, rounded, button-like muzzle
      - Updated to: *The snout is tapered, or button-like and rounded.*
    - P21: The snout is about as long as the rest of the head. — **updated**
      - **Necessary counterexamples**:
        - NC1: a three-tailed crimson fox drawn in a cute cartoon or chibi style with a short, stubby snout much shorter than the rest of the head
        - NC2: a three-tailed crimson fox in a sleek, elegant stylized design with an exaggerated, elongated snout longer than the rest of the head
      - Updated to: *The snout is 0.2 to 0.33, 0.8 to 1.25, or 1.5 to 2 times as long as the rest of the head.*
- S9: "The tails attach at the rear end of the torso."  
  rules out: SC2 diamond kite with three tails, SC3 plume-bundle fox
    - P22: The tails attach at the rear end of the torso.
- S10: "The tips of the tails are white."  
  rules out: SC1 three-tailed lizard, SC2 diamond kite with three tails
    - P23: The tips of the tails are white. — **updated**
      - **Necessary counterexamples**:
        - NC1: a three-tailed crimson fox with solid crimson tails and no differently colored tips
        - NC2: a three-tailed crimson fox with flame-like orange or golden tail tips
        - NC3: a three-tailed crimson fox with black-tipped tails
      - Updated to: *The tail tips are white, crimson, black, or orange-gold and flame-like.*

## Iteration 2

Set before this iteration: **23 properties**.

**Sufficiency counterexamples** — things that have every current property but are not members:

- SC1 three-tailed crimson squirrel — A fantastical squirrel with crimson fur, tufted pointed ears, a short blunt snout, four legs, and three bushy crimson tails curling up from its rump.
- SC2 three-tailed crimson long-haired cat — A fantastical fluffy cat with crimson fur, erect pointed ears, a short rounded muzzle, four legs, and three plumed bushy tails rising from the base of its back.
- SC3 giraffe-necked three-tailed crimson fox — A crimson-furred, three-tailed fox whose neck is stretched to about three times the length of its torso, holding its small pointed-eared head high above its body like a giraffe.
- SC4 serpent-bodied three-tailed crimson fox — A crimson-furred creature with a normal fox head, pointed erect ears and three bushy tails, but its furry torso is stretched to snake-like length and lies in long coils on the ground, with its four short legs spaced far apart along it, so it looks more like a furry red serpent or dragon than a fox.

**Generated properties** — each statement, what it rules out, its atomic properties and their necessity check:

- S1: "The neck is shorter than the head."  
  rules out: SC3 giraffe-necked three-tailed crimson fox
    - P24: There is a neck.
    - P25: The neck is shorter than the head.
- S2: "The torso is no more than about three times as long as the legs."  
  rules out: SC4 serpent-bodied three-tailed crimson fox
    - P26: The torso is no more than about three times as long as the legs.
- S3: "The front legs and hind legs are spaced apart by less than about twice the leg length."  
  rules out: SC4 serpent-bodied three-tailed crimson fox
    - P27: There are front legs.
    - P28: There are hind legs.
    - P29: The front legs and hind legs are spaced apart by less than about twice the leg length. — **updated**
      - **Necessary counterexamples**:
        - NC1: a three-tailed crimson fox in a full-stretch leap or gallop, front legs reaching forward and hind legs extended back
        - NC2: a three-tailed crimson fox lying stretched out, forelegs extended ahead and hind legs stretched behind
      - Updated to: *The front and hind legs are less than twice the leg length apart, or the front legs extend forward and the hind legs back and they are at most four times the leg length apart.*
- S4: "The snout tapers toward the nose."  
  rules out: SC1 three-tailed crimson squirrel, SC2 three-tailed crimson long-haired cat
    - P30: There is a nose.
    - P31: The snout tapers toward the nose.
- S5: "The ear tips lack tufts."  
  rules out: SC1 three-tailed crimson squirrel
    - P32: The ear tips lack tufts. — **updated**
      - **Necessary counterexamples**:
        - NC1: a three-tailed crimson fox with small fur tufts on its ear tips, as in stylized kitsune or fantasy-creature art
      - Updated to: *The ear tips have no tufts, or their tufts are less than half as tall as the ears.*

## Iteration 3

Set before this iteration: **32 properties**.

**Sufficiency counterexamples** — things that have every current property but are not members:

- SC1 three-tailed crimson cat — A fantastical crimson-furred cat with a short, rounded feline face, two pointed upright ears, four legs, and three bushy tails sprouting from its rump.
- SC2 three-tailed crimson squirrel — A fantastical small crimson squirrel with two pointed, untufted ears, a short tapered snout, four legs, and three bushy tails curling up from its rear.
- SC3 giant-eared crimson fox — A crimson-furred, three-tailed fox whose two pointed, erect ears on top of its head are each far longer than its whole body, towering over it like huge sails.
- SC4 belly-headed crimson fox — A crimson-furred, four-legged creature with three bushy tails at its rear, whose short neck and pointed-eared, tapered-snouted head hang downward from the middle of its belly between its legs, leaving the front of the torso a blank rounded end.

**Generated properties** — each statement, what it rules out, its atomic properties and their necessity check:

- S1: "The snout is at least about half as long as the rest of the head."  
  rules out: SC1 three-tailed crimson cat, SC2 three-tailed crimson squirrel
    - P33: The snout is at least about half as long as the rest of the head. — **updated**
      - **Necessary counterexamples**:
        - NC1: a chibi-style three-tailed crimson fox with a tiny, stubby snout much shorter than half its round head
        - NC2: a cartoon-style three-tailed crimson fox with a short, rounded button muzzle
      - Updated to: *The snout is at least half as long as the rest of the head, or 0.2 to 0.33 times as long with a rounded tip, or 0.1 to 0.25 times as long with a round head.*
- S2: "Each ear is shorter than the head."  
  rules out: SC3 giant-eared crimson fox
    - P34: Each ear is shorter than the head.
- S3: "The head is attached at the front end of the torso."  
  rules out: SC4 belly-headed crimson fox
    - P35: The head is attached at the front end of the torso.
- S4: "The neck extends forward from the front of the torso."  
  rules out: SC4 belly-headed crimson fox
    - P36: The neck extends forward from the front of the torso. — **updated**
      - **Necessary counterexamples**:
        - NC1: a three-tailed crimson fox sitting upright on its haunches, its neck rising straight up from the chest
        - NC2: a three-tailed crimson fox curled up asleep, its neck bent back and around so its head rests on its tails
        - NC3: a three-tailed crimson fox howling with its neck stretched up toward the sky
      - Updated to: *The neck is attached to the torso, either at its front end, pointing upward or forward or bending back and around with the head resting on the tails, or at the top of the chest, pointing straight up.*
- S5: "The front legs are about as long as the hind legs."  
  rules out: SC2 three-tailed crimson squirrel
    - P37: The front legs are about as long as the hind legs.
- S6: "The tails extend backward from the rump rather than curling up over the back."  
  rules out: SC2 three-tailed crimson squirrel
    - P38: The tails extend backward from the rump rather than curling up over the back. — **updated**
      - **Necessary counterexamples**:
        - NC1: a three-tailed crimson fox with its tails fanned upward and curling over its back
        - NC2: a three-tailed crimson fox lying curled up with its tails wrapped around its body
        - NC3: a three-tailed crimson fox sitting upright with its tails curled around its front paws
      - Updated to: *The tails are attached to the rump and extend backward, curl over the back while fanning upward, wrap around the torso, or curl forward around the front legs.*

## Iteration 4

Set before this iteration: **38 properties**.

**Sufficiency counterexamples** — things that have every current property but are not members:

- SC1 three-tailed crimson cat — A fantastical long-haired cat with a rounded feline face, a short button muzzle, upright pointed ears, crimson fur, and three bushy crimson tails curling behind it.
- SC2 three-tailed crimson wolf — A large, heavy-built fantastical wolf with a broad head, thick neck ruff, long sturdy legs, crimson fur, and three bushy tails trailing from its rump.
- SC3 pom-pom-tailed crimson fox — A crimson-furred fox with a pointed-eared head, tapered snout and four ordinary legs, whose three tails are shrunk to tiny, rabbit-like fluffy puffballs clustered at the rear of the torso.
- SC4 pancake-bodied crimson fox — A crimson-furred fox whose torso is flattened into a broad, round disc far wider than it is long, so that with its fox head at the front, four legs beneath and three bushy tails at the rear it looks more like a living fur rug or furry turtle than a fox.

**Generated properties** — each statement, what it rules out, its atomic properties and their necessity check:

- S1: "Each tail is at least about half as long as the torso."  
  rules out: SC3 pom-pom-tailed crimson fox
    - P39: Each tail is at least about half as long as the torso.
- S2: "The torso is longer than it is wide."  
  rules out: SC4 pancake-bodied crimson fox
    - P40: The torso is longer than it is wide. — **updated**
      - **Necessary counterexamples**:
        - NC1: a three-tailed crimson fox drawn in chibi/kawaii style with a round, squat torso as wide as it is long
      - Updated to: *The torso is longer than it is wide, or round and squat and at least 0.8 times as long as it is wide.*
- S3: "The head is wedge-shaped, narrowing from the ears toward the nose."  
  rules out: SC1 three-tailed crimson cat
    - P41: The head is wedge-shaped, narrowing from the ears toward the nose. — **updated**
      - **Necessary counterexamples**:
        - NC1: a chibi-style three-tailed crimson fox with a large round head and a tiny button snout
        - NC2: a cartoon mascot-style three-tailed crimson fox with a broad, blunt, short-muzzled head
      - Updated to: *The head is wedge-shaped and narrows from the ears toward the nose, or is blunt and broad with a short muzzle that is wide from the ears to the nose, or is round with a tiny button snout at its front.*
- S4: "The snout is less than half as wide as the head at the cheeks."  
  rules out: SC2 three-tailed crimson wolf, SC1 three-tailed crimson cat
    - P42: The snout is less than half as wide as the head at the cheeks.
- S5: "The fur on the neck is about as long as the fur on the shoulders."  
  rules out: SC2 three-tailed crimson wolf
    - P43: There are shoulders.
    - P44: The fur on the neck is about as long as the fur on the shoulders. — **updated**
      - **Necessary counterexamples**:
        - NC1: a three-tailed crimson fox with a fluffy ruff of long fur around the neck, much longer than the fur on its shoulders
        - NC2: a three-tailed crimson fox in a thick winter coat with a puffed-out collar of neck fur
      - Updated to: *The neck fur is 0.8 to 1.25 times as long as the shoulder fur, or forms a puffed-out collar 1.5 to 2 times as long, or a fluffy ruff 2 to 3 times as long.*
- S6: "At its widest point, each tail is at least about half as thick as the torso."  
  rules out: SC2 three-tailed crimson wolf, SC3 pom-pom-tailed crimson fox
    - P45: At its widest point, each tail is at least about half as thick as the torso. — **updated**
      - **Necessary counterexamples**:
        - NC1: a three-tailed crimson fox with slender, wispy flame-like tails
        - NC2: a three-tailed crimson fox drawn realistically in a sleek summer coat, with narrow tails
      - Updated to: *Each tail is 0.1 to 0.33 times as thick as the torso or at least half as thick.*

## Iteration 5

Set before this iteration: **45 properties**.

**Sufficiency counterexamples** — things that have every current property but are not members:

- SC1 three-tailed crimson wolf — A large, heavy-shouldered, long-legged wolf with crimson fur, erect pointed ears, a long wedge-shaped muzzle and three bushy crimson tails, whose size and powerful build read clearly as a wolf rather than a fox.
- SC2 stilt-legged crimson fox — A crimson-furred fox with pointed upright ears, a tapered snout and three bushy tails at its rump, standing on four equal, furred legs each about four times as long as its torso, so its small body sits high on giraffe-like stilts.
- SC3 rod-bodied crimson fox — A crimson three-tailed fox with a normal wedge-shaped head, pointed ears and normal legs, but its fur-covered torso is pinched to a thin rod barely thicker than a leg, so the head, legs and three bushy tails seem to hang off a stick.

**Generated properties** — each statement, what it rules out, its atomic properties and their necessity check:

- S1: "Each leg is at most about as long as the torso."  
  rules out: SC2 stilt-legged crimson fox
    - P46: Each leg is at most about as long as the torso.
- S2: "Each leg is at most about two-thirds as long as the torso."  
  rules out: SC2 stilt-legged crimson fox, SC1 three-tailed crimson wolf
    - P47: Each leg is at most about two-thirds as long as the torso.
- S3: "The torso is at least about twice as thick as a leg."  
  rules out: SC3 rod-bodied crimson fox
    - P48: The torso is at least about twice as thick as a leg.
- S4: "The torso is at least about two-thirds as wide as the head."  
  rules out: SC3 rod-bodied crimson fox
    - P49: The torso is at least about two-thirds as wide as the head. — **updated**
      - **Necessary counterexamples**:
        - NC1: a chibi-style three-tailed crimson fox with an oversized head and a small, narrow body
      - Updated to: *The torso is one third to one half as wide as the head or at least two thirds as wide.*
- S5: "Each ear is at least about half as long as the head."  
  rules out: SC1 three-tailed crimson wolf
    - P50: Each ear is at least about half as long as the head.
- S6: "The shoulders are about as wide as the hips."  
  rules out: SC1 three-tailed crimson wolf
    - P51: There are hips.
    - P52: The shoulders are about as wide as the hips.

## Iteration 6

Set before this iteration: **52 properties**.

**Sufficiency counterexamples** — things that have every current property but are not members:

- SC1 three-tailed crimson Maine Coon cat — A fantastical long-haired cat dyed crimson all over, with tall pointed ears bearing only small lynx-like tufts, a modest tapered muzzle, and three plumed bushy tails curling up from its rump.
- SC2 three-tailed crimson German Shepherd dog — A crimson-furred German Shepherd with large erect pointed ears, a long tapered muzzle and a broad-chested dog's build, carrying three bushy crimson tails from its rump.
- SC3 upside-down-legged crimson fox — A crimson-furred fox with three bushy tails, a pointed-eared wedge head and a tapered snout, but its four normally proportioned legs sprout from the top of its back and point up at the sky instead of standing beneath its belly.
- SC4 sprawl-legged crimson fox — A crimson-furred fox with three bushy tails, pointed upright ears and a tapered snout, whose four equal-length legs jut straight out sideways from the flanks and then bend down at the elbows and knees, holding the belly close to the ground in a low lizard-like crouch.

**Generated properties** — each statement, what it rules out, its atomic properties and their necessity check:

- S1: "The legs attach to the underside of the torso."  
  rules out: SC3 upside-down-legged crimson fox
    - P53: The legs attach to the underside of the torso.
- S2: "The legs extend downward from the torso."  
  rules out: SC3 upside-down-legged crimson fox, SC4 sprawl-legged crimson fox
    - P54: The legs extend downward from the torso. — **updated**
      - **Necessary counterexamples**:
        - NC1: a three-tailed crimson fox curled up asleep with its legs tucked against its body
        - NC2: a three-tailed crimson fox lying on its side with its legs stretched out sideways
        - NC3: a three-tailed crimson fox mid-leap with its forelegs stretched forward and hind legs stretched back
      - Updated to: *The legs are either attached to the torso and point sideways or downward or lie horizontal with the hind legs stretched back and the front legs forward, or are folded against the torso without pointing downward.*
- S3: "The legs are positioned beneath the torso rather than out to the sides of the flanks."  
  rules out: SC4 sprawl-legged crimson fox
    - P55: The legs are positioned beneath the torso rather than out to the sides of the flanks.
- S4: "The belly is held above the ground by a distance of at least about half the leg length."  
  rules out: SC4 sprawl-legged crimson fox, SC3 upside-down-legged crimson fox
    - P56: There is a belly.
    - P57: The belly is held above the ground by a distance of at least about half the leg length. — **updated**
      - **Necessary counterexamples**:
        - NC1: a three-tailed crimson fox lying down with its belly resting on the ground
        - NC2: a three-tailed crimson fox curled up asleep with its tails wrapped around it
        - NC3: a three-tailed crimson fox crouched low in a stalking or pre-pounce pose
      - Updated to: *The belly is at least half the leg length above the ground or rests on it, or the legs are folded beneath the torso and the belly is not between one quarter and one half the leg length above the ground.*
- S5: "The throat and chest fur is white."  
  rules out: SC1 three-tailed crimson Maine Coon cat, SC2 three-tailed crimson German Shepherd dog
    - P58: There is a throat.
    - P59: There is a chest.
    - P60: The throat and chest fur is white. — **updated**
      - **Necessary counterexamples**:
        - NC1: a three-tailed crimson fox with crimson throat and chest fur matching the rest of its body
        - NC2: a three-tailed crimson fox with cream or pale gold throat and chest fur
        - NC3: a three-tailed crimson fox with bright orange, flame-colored throat and chest fur
      - Updated to: *The throat and chest fur is white, pale gold, crimson, bright orange, or cream.*

## Iteration 7

Set before this iteration: **60 properties**.

**Sufficiency counterexamples** — things that have every current property but are not members:

- SC1 single-cluster-legged crimson fox — A bushy three-tailed crimson fox whose four normal-length legs all sprout together from one point at the very center of its belly, so it stands like a fur-covered tabletop balanced on a single clustered pedestal.
- SC2 flank-eyed crimson fox — A three-tailed crimson fox with a normal wedge-shaped, pointed-eared head that has no eyes on its face, because its two eyes sit instead in the middle of its furry flanks.

**Generated properties** — each statement, what it rules out, its atomic properties and their necessity check:

- S1: "The front legs attach near the front end of the torso, below the shoulders."  
  rules out: SC1 single-cluster-legged crimson fox
    - P61: The front legs attach near the front end of the torso, below the shoulders.
- S2: "The hind legs attach near the rear end of the torso, below the hips."  
  rules out: SC1 single-cluster-legged crimson fox
    - P62: The hind legs attach near the rear end of the torso, below the hips.
- S3: "There are eyes."  
  rules out: none
    - P63: There are eyes.
- S4: "There are two eyes."  
  rules out: none
    - P64: There are two eyes.
- S5: "The eyes are on the head."  
  rules out: SC2 flank-eyed crimson fox
    - P65: The eyes are on the head.
- S6: "The eyes are on the face, above the snout and below the ears."  
  rules out: SC2 flank-eyed crimson fox
    - P66: The eyes are on the face, above the snout and below the ears.

## Iteration 8

Set before this iteration: **66 properties**.

**Sufficiency counterexamples** — things that have every current property but are not members:

- SC1 tandem-eared crest — A crimson three-tailed fox whose two pointed ears stand one behind the other along the centerline of the head, forming a fin-like crest instead of a pair of fox ears.

**Generated properties** — each statement, what it rules out, its atomic properties and their necessity check:

- S1: "The two ears are positioned side by side, one on the left and one on the right of the head."  
  rules out: SC1 tandem-eared crest
    - P67: The two ears are positioned side by side, one on the left and one on the right of the head.
- S2: "The ears are spaced apart across the width of the head."  
  rules out: SC1 tandem-eared crest
    - P68: The ears are spaced apart across the width of the head.
- S3: "The ears are symmetric about the midline of the head."  
  rules out: SC1 tandem-eared crest
    - P69: The ears are symmetric about the midline of the head. — **updated**
      - **Necessary counterexamples**:
        - NC1: a three-tailed crimson fox with one ear swiveled backward while the other points forward
        - NC2: a three-tailed crimson fox with its head tilted and one ear cocked higher than the other
        - NC3: a stylized three-tailed crimson fox with one ear playfully bent or flopped at the tip
      - Updated to: *The ears are mirrored about the head, or, if not, one ear is turned backward while the other points forward, one is cocked higher than the other, or one is bent over at the tip while the other is upright.*

## Iteration 9

Set before this iteration: **69 properties**.

**Sufficiency counterexamples** — things that have every current property but are not members:

- SC1 tower-bodied fox — A crimson-furred creature with a normal fox head, ears, snout and three bushy tails, but whose torso is three times taller than it is long, so it looks like a tall upright furry slab on four short legs.
- SC2 pinhead fox — A crimson-furred, four-legged fox body with three bushy rear tails, carrying a perfectly fox-shaped head with pointed ears, eyes and a tapered snout, but the head is shrunk to a tiny bead about a tenth the length of the torso on a stub of neck, so it looks like a headless furry lump.

**Generated properties** — each statement, what it rules out, its atomic properties and their necessity check:

- S1: "The torso is longer than it is tall."  
  rules out: SC1 tower-bodied fox
    - P70: The torso is longer than it is tall. — **updated**
      - **Necessary counterexamples**:
        - NC1: a three-tailed crimson fox sitting upright on its haunches
        - NC2: a three-tailed crimson fox drawn in a cute chibi style with a short, rounded torso
      - Updated to: *The torso is longer than it is tall, or rounded and at least 0.8 times as long as it is tall, or upright above the hind legs and 1.5 to 2 times as tall as it is long.*
- S2: "The head is at least about a quarter as long as the torso."  
  rules out: SC2 pinhead fox
    - P71: The head is at least about a quarter as long as the torso.
- S3: "The torso's length runs horizontally, parallel to the ground."  
  rules out: SC1 tower-bodied fox
    - P72: The torso's length runs horizontally, parallel to the ground. — **updated**
      - **Necessary counterexamples**:
        - NC1: a three-tailed crimson fox sitting on its haunches, torso angled upright
        - NC2: a three-tailed crimson fox curled up asleep, torso curved into a ring
        - NC3: a three-tailed crimson fox mid-pounce, torso angled diagonally in the air
      - Updated to: *The torso is curved into a ring, lies horizontally along the ground, is diagonal to the ground, or is upright, angled up from the hind legs, and not along the ground.*
- S4: "The torso is no more than about as tall as the legs are long plus the torso's own length."  
  rules out: SC1 tower-bodied fox
    - P73: The torso is no more than about as tall as the legs are long plus the torso's own length.

## Iteration 10

Set before this iteration: **73 properties**.

**Sufficiency counterexamples** — things that have every current property but are not members:

- SC1 three-tailed crimson cat — A fantastical slender, wedge-headed Oriental-type cat with crimson fur, big upright pointed ears, a short tapered muzzle, cat eyes and whiskers, and three fluffy crimson tails rising from its rump.

**Generated properties** — each statement, what it rules out, its atomic properties and their necessity check:

- S1: "The nose tip is black."  
  rules out: SC1 three-tailed crimson cat
    - P74: The nose tip is black. — **updated**
      - **Necessary counterexamples**:
        - NC1: a three-tailed crimson fox with a pink nose tip, in a cute cartoon or chibi style
        - NC2: a three-tailed crimson fox whose nose tip is dark red, matching its fur, in an anime-style kitsune design
      - Updated to: *The nose tip is pink, dark red, or black.*
- S2: "At its widest point, each tail is at least about half as thick as the torso."  
  rules out: SC1 three-tailed crimson cat
    - P75: At its widest point, each tail is at least about half as thick as the torso. — **updated**
      - **Necessary counterexamples**:
        - NC1: a three-tailed crimson fox with slender, wispy, ribbon-like flowing tails
        - NC2: a three-tailed crimson fox with thin, tapering flame-wisp tails
      - Updated to: *Each tail is at least half as thick as the torso, or tapers to a thin flame-wisp tip and is at least 0.1 times as thick but not between one quarter and one half as thick, or is ribbon-like and slender and 0.1 to 0.2 times as thick.*
- S3: "The muzzle lacks puffy rounded whisker pads."  
  rules out: SC1 three-tailed crimson cat
    - P76: The muzzle lacks puffy rounded whisker pads. — **updated**
      - **Necessary counterexamples**:
        - NC1: a chibi or kawaii-style three-tailed crimson fox with puffy, rounded whisker pads on its muzzle
        - NC2: a cartoon-style three-tailed crimson fox with a rounded, puffy-cheeked muzzle with whisker pads
      - Updated to: *The muzzle either has no puffy, rounded whisker pads on it or has puffy, rounded whisker pads on it.*
- S4: "The backs of the ears are darker than the surrounding crimson fur."  
  rules out: SC1 three-tailed crimson cat
    - P77: The backs of the ears are darker than the surrounding crimson fur. — **updated**
      - **Necessary counterexamples**:
        - NC1: a three-tailed crimson fox whose ear backs are the same solid crimson as the rest of its head
        - NC2: a three-tailed crimson fox with lighter, golden or flame-bright ear backs
      - Updated to: *The backs of the ears are solid crimson, darker than the surrounding crimson fur, or bright flame-gold and lighter than that fur.*

## Stop

Stopped at the cap (10 rounds); the last iteration still found counterexamples, so sufficiency is not established.

\end{lstlisting}

%% file: supplements/eval_details.tex
\suppsection{Evaluation details}
\suppsubsection{Baseline details}
Embedding-based classification baselines typically predict the top-1 class among a set of candidates, which is not directly applicable to our class-specific discrimination task. 
We therefore construct a small development set, composed of 4 within-class and 4 out-of-class instances for each class, and select an oracle decision threshold that maximizes classification accuracy within the development set. This per-class oracle threshold is then used as a classification threshold. 


\suppsubsection{Comparison with closed-vocabulary classification}
In the main paper, we compare our method against zero-shot classification baselines, demonstrating the effectiveness of our discovered properties for distinguishing class members from non-members. To further contextualize these results, we compare against a pretrained ResNet classifier specialized for ImageNet classification, providing an approximate upper bound on classification performance achievable by supervised, closed-vocabulary models on our evaluation set.

As shown in Table~\ref{tab:accuracy}, the pretrained classifier outperforms our method on ImageNet classes, indicating that there remains room to improve the discriminative accuracy of our discovered properties. However, unlike closed-vocabulary classifiers, our method generalizes to open-vocabulary classes across diverse domains, including generated fantasy objects. Moreover, our property-based classification provides interpretable explanations for why an instance is accepted or rejected, enabling downstream applications such as property-guided refinement and retrieval.
\input{tables/classification_eval}

\suppsubsection{Human preference evaluation}
To further evaluate the repair results with our properties (Sec.~\ref{sec:repair}, Sec.~\ref{sec:add_examples_supp}), we conduct a human preference study with 10 participants across 40 pairs of repaired assets (Tab.~\ref{tab:ab_refinement}). Participants were shown two repaired generations for a class, and are asked to pick which is ``a better example of a [[class]]''  (or indicate they are equally good). We show an example of the preference survey below. 
\input{supplements/supp_figures/pref}

%% file: tables/classification_eval.tex
\begin{table}[htbp!]
\centering
\small
\setlength{\tabcolsep}{12pt}
\begin{tabular}{@{}lc@{}}
\toprule
Method & Accuracy \\
\midrule
Pretrained & 0.95 \\
\textbf{Ours} & 0.87 \\
\bottomrule
\end{tabular}
\caption{Classification accuracy on ImageNet.}
\label{tab:accuracy}
\end{table}

%% file: supplements/supp_figures/pref.tex
\begin{figure}[htbp!]
    \centering
    \includegraphics[width=\linewidth]{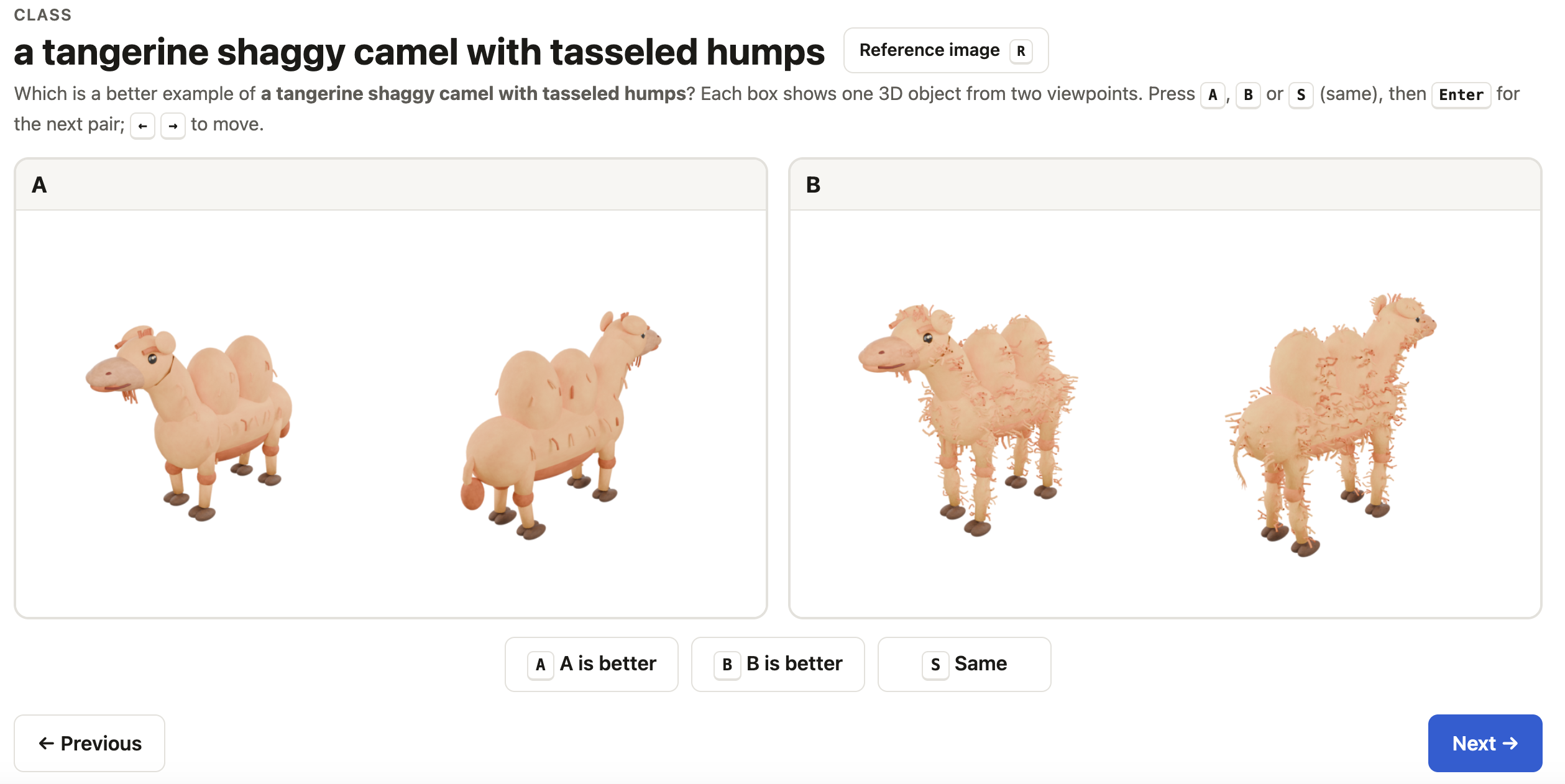}
    \vspace{-1em}
    \caption{Human preference evaluation for editing. The user was prompted to select the better generation given the two instances.}
    \label{fig:pref}
\end{figure}

%% file: supplements/abl_details.tex
\newpage
\suppsection{Ablation details}
Below we provide further ablation details from Sec.~\ref{subsec:ablation} of the main paper.

\noindent
\textbf{``No DSL'': Removing Predicate Logic.}
We translate natural language properties into logical predicates to enable redundancy detection and logical simplification. We compare against a variant (``No DSL'') in which properties are not translated into logical predicates and do not undergo logical simplification. Instead of using predicate logic, we have an LLM directly update the property given necessary counterexamples: 
\begin{lstlisting}[style=prompt]
You are given a class of objects, one of its properties, typical members of the class that do not have it, the class's other properties, and the counterexamples the property was added to rule out. Rewrite the property so that it holds for every typical member, changing as little as possible: keep the same part and attribute, and adjust its values, such as numbers, as needed based on the typical members given, so that it still rules out the values no typical member has. Typical members are those in a common form of the class, as it is usually seen or depicted: not uncommon variants or exceptions, early or unfinished stages, or members with defects or damage. For example, for a knife class, "The handle is black." becomes "The handle is black, brown, or red.", which still rules out a handle of any other color, and "The handle is about half as long as the blade." becomes "The handle is a third to half as long as the blade."
If the original value is not within the range typical members have, you may correct it to that range instead of widening it: for example, "The handle is about twice as long as the blade." becomes "The handle is about half as long as the blade."
The rewritten property must:
1. still not hold for the counterexamples it was added to rule out;
2. not contradict any of the class's other properties.
Return null only when the part itself is present in some typical members and absent in others, so that no statement about it holds for all of them.
Return JSON only: {"property": "<the rewritten property>" | null, "change": "widened" | "corrected", "reason": "<one sentence>"}
\end{lstlisting}

\noindent
\textbf{``One-shot properties''.}
For one-shot generation variant, we directly prompt the LLM to generate as many properties as possible, instead of the minimal seed properties. We test two variants with one-shot properties, one that directly uses the generated properties (\textbf{``One-shot properties''}) and one that goes through the iterative counterexample-based refinement starting from the one-shot properties (\textbf{``One-shot properties + CE refinement''}).

\begin{lstlisting}[style=prompt]
You are given a text request describing a specific class of objects.

Your task is to extract meaningful semantic, geometric, or structural properties that characterize the object class.
The properties should capture a defining characteristic of the class: violating them should meaningfully compromise the object's recognizability, identity, or structural plausibility.
Make the property checkable: if it is about a part's size (its length, width, height, or thickness), state it as a ratio to another part, not with size words such as short, long, large, small, thick, or thin. For example, write "The handle is about half as long as the blade.", not "The handle is short."
Express each as a clear, testable statement about the object.
Describe only the object's physical form: its parts and their shapes, sizes, proportions, positions, attachments, and colors. Leave out anything not visible in that form, such as behavior, temperament, facial expression, purpose, breed group, or origin (for example, "a herding breed" or "a friendly expression").
Give a general description of the class: state what holds for a typical member. Do not list variations or alternatives, such as subtypes, breeds, or the different colors or shapes members can have (for example, "red, sable, or tricolor" or "a docked tail or a long tail").
Describe the object without naming it, its class, or what kind of thing it is: for example, "There are four legs.", not "The dog is four-legged."
Each property is atomic: one full sentence stating one fact. A fact is either that a part exists ("There are legs.") or one attribute of one part: its count, size, shape, color, or position ("There are four legs.", "The ears are erect."). Do not join facts, and leave out degree words such as "very": write "There are legs." and "The ears are erect.", not "The ears are very erect and pointed."

Return JSON only: {"properties": ["<statement>", ...]}.
\end{lstlisting}

\noindent
\textbf{``Image gen'': Reasoning over Images.}
We also explore incorporating visual information into our otherwise text-only discovery pipeline. For each proposed counterexample, we generate a corresponding image using Nano Banana and evaluate two variants: using a VLM to validate counterexamples (\textbf{``Image gen + VLM judge only''}) and  additionally using the VLM to propose new properties (\textbf{``Image gen + VLM judge \& proposal}). We generate all images with the prompt: 
\begin{lstlisting}[style=prompt]
A picture of {kind}: {description}
Show the whole thing, centered, on a plain white background. A realistic photo. No text.
\end{lstlisting}

To check whether each generated counterexample is valid, we prompt a VLM by passing in the generated image along with the below prompt:
\begin{lstlisting}[style=prompt]
You are given a set of properties and a picture of an instance. Answer one question about the instance in the picture, judging from what the picture shows. When a part is hidden by the viewpoint, take the instance to have it unless something visible suggests otherwise. A property that gives a size, length or proportion only approximately ("about", "roughly", "one third as tall", "less than half") allows a generous margin. Judge it on the instance's own parts as they appear, allowing for perspective, camera angle and foreshortening. Answer that the instance lacks it only when the picture clearly shows a different proportion, such as a part plainly twice or half the stated size.
Does the instance have every one of the properties? Go through them one by one, and list the ones it lacks.
Return JSON only: {"has_every_property": "yes" | "no", "lacks": ["<id of each property it lacks>"], "has_every_property_reason": "<one sentence>"}
\end{lstlisting}

For the \textbf{``Image gen + VLM judge \& proposal''} variant, we also ask a VLM to propose the next property given the generated counterexample. We do this by passing in the image along with the below prompt: 
\begin{lstlisting}[style=prompt]
You are given a text request describing a specific class of objects, the properties of the class found so far, and a picture of each of one or more counterexample instances, named in the order of the pictures, that are not members of the class but have every one of those properties. Look at the pictures and identify visual properties: state only what the pictures let you see, and judge each instance by its picture, not by its name.

Your task is to extract every meaningful semantic, geometric, or structural property that characterizes the object class and tells it apart from at least one of the counterexample instances: each must hold for a typical member of the class and fail for at least one of the counterexample instances. Do not state a property that every counterexample instance also has, however true it is of the class.

Each property should capture a defining characteristic of the class: violating it should meaningfully compromise the object's recognizability, identity, or structural plausibility. Do not repeat or restate a property found so far, or one another.

Make each property checkable: if it is about a part's size (its length, width, height, or thickness), state it as a ratio to another part, not with size words such as short, long, large, small, thick, or thin. For example, write "The handle is about half as long as the blade.", not "The handle is short."

Express each as a clear, testable statement about the object.
Describe only the object's physical form: its parts and their shapes, sizes, proportions, positions, attachments, and colors. Leave out anything not visible in that form, such as behavior, temperament, facial expression, purpose, breed group, or origin (for example, "a herding breed" or "a friendly expression").
Give a general description of the class: state what holds for a typical member. Do not list variations or alternatives, such as subtypes, breeds, or the different colors or shapes members can have (for example, "red, sable, or tricolor" or "a docked tail or a long tail").
Describe the object without naming it, its class, or what kind of thing it is: for example, "There are four legs.", not "The dog is four-legged."
Each property is atomic: one full sentence stating one fact. A fact is either that a part exists ("There are legs.") or one attribute of one part: its count, size, shape, color, or position ("There are four legs.", "The ears are erect."). Do not join facts, and leave out degree words such as "very": write "There are legs." and "The ears are erect.", not "The ears are very erect and pointed."
You may describe a part the properties found so far do not mention: that it exists is added for you.

Return JSON only: {"properties": [{"property": "<statement>", "rules_out": ["<name of each counterexample instance that does not have it>"], "reason": "<one sentence>"}]}, with an empty list if no property of the physical form tells them apart. Every property must name at least one counterexample instance in "rules_out": leave out any property that none of them lacks.
\end{lstlisting}

%% file: supplements/llm_prompts.tex
\suppsection{Complete LLM prompts}
\label{sec:llm_prompts}
Below we share full system prompts for each step of the pipeline. We show prompts for initial property generation (Sec.~\ref{sec:init}), atomic splitting of properties (Sec.~\ref{sec:atomic}), sufficiency and necessity counterexample generation (Sec.~\ref{sec:sufficiency}, Sec.~\ref{sec:necessary}), property proposal from generated counterexamples (Sec.~\ref{sec:proposal}), and finally VLM judge prompt to identify violated properties (Sec.~\ref{sec:vlmjudge}). 

\suppsubsection{Seed property generation}
\label{sec:init}
\begin{lstlisting}[style=prompt]
You are given a text request describing a specific class of objects. List the properties of the object's physical form that the request itself states: for "a mug with a blue handle", "There is a handle." and "The handle is blue.". Do not add what members of the class usually have but the request does not say, and do not state that the object as a whole exists, such as "There is a mug.".
Describe the object without naming it or its class: for "a mug with a lid", write "The lid covers the top of the body.", not "The lid is on the mug.".
Each property is one full sentence stating one fact: that a part exists, or one attribute of one part.

Return JSON only: {"properties": ["<statement>", ...]}, with an empty list if the request states nothing beyond the kind of object.
\end{lstlisting}

\suppsubsection{Atomic splitting}
\label{sec:atomic}
\begin{lstlisting}[style=prompt]
You split a statement about a class of objects into atomic properties. Each property is one full sentence stating one attribute, and it belongs to exactly one of the categories below.
Split the statement into its atomic properties. Keep every attribute it states, add none, and keep the wording close to the statement's. You are also given the properties found so far; leave out any property they already state.
A statement about a part also states that the part exists, and a statement that measures a part against another also states that the other part exists: split "The legs are short." into "There are legs." and "The legs are short.", and "The handle is about half as long as the blade." into "There is a handle.", "There is a blade.", and "The handle is about half as long as the blade.". Only parts are stated to exist: a word for a place on a part, such as its back, front, side, top, base, or tip, is not a part of its own. Split "The fur on the back of the legs is white." into "There are legs.", "There is fur.", and "The fur on the back of the legs is white.", with no "There is a back.".
Give each property its category, or None when it fits no definition well. Do not stretch a definition, and do not reword a statement to make it fit a category.

Categories:
- Count: How many instances of a part or subparts the object has.
- Existence: That a part or the whole object is present, or that a part is absent.
- Shape and geometry: The form and shape of a part, such as its outline, cross-section, curvature, or taper, apart from its size and color.
- Attachment: How two or more parts are physically connected or disconnected.
- Support: How the object or a part rests on and is held up by other parts or the ground.
- Measurement: The size of a part along one dimension (height, length, or width), absolute or relative to another part.
- Spatial relations: Where a part is placed relative to another part or to the whole object, including symmetry, layout, and the uniformity of repeated parts.
- Color and texture: The surface color, pattern, or texture of a part.
- Pose and orientation: The posture of the object or a part, and which way a part points, faces, or tilts, relative to the rest of the object or the ground.
- Articulation: Where a part is jointed, and how it can bend or move relative to the parts it connects to.

Return only JSON: {"properties": [{"text": "<one property>", "category": "<category name or None>"}, ...]}.
\end{lstlisting}

\suppsubsection{Sufficiency Counterexample generation}
\label{sec:sufficiency}
\begin{lstlisting}[style=prompt]
You are given a class of objects and a set of properties. Name up to four examples that are not members of the class, and would not be taken for a member by their look, but have EVERY one of the properties. You may also take a typical member of the class and change one thing about how it looks: the size, shape, number, or position of one of its parts, or where that part attaches. Such changed members that have EVERY one of the properties but would not be taken for a member by their look. Name four if you can, fewer if you cannot. Do not name members of the class, or toys, pictures, or models of members.
Describe each instance with a single sentence.

Return JSON only: {"counterexamples": [{"kind": "<short name>", "description": "<what it looks like>"}]}, with an empty list if there is no such instance.
\end{lstlisting}

\suppsubsection{Necessity Counterexample generation}
\label{sec:necessary}
\begin{lstlisting}[style=prompt]
You are given a class of objects and one of its properties. Name up to four instances that are members of the class but directly counter the property: a different count, size, shape, color, or position, or the part absent. For example, for a knife class and the property "The handle is black.", name "a knife with a red handle", not a knife that differs in some other way. Name four if you can, fewer if you cannot.
Name only typical members: each must be a common form of the class, one that many members have, as the class is usually seen or depicted, and ordinary in every way but this property. A common variety, breed, or style of the class is a typical member, and so is a member in another ordinary pose or state, such as an animal sitting or lying, or a door open or shut. Leave out uncommon variants and exceptions, early or unfinished stages, members with defects or damage, and toys, pictures, or models of members.

Return JSON only: {"counterexamples": [{"instance": "<a [class] with [the different value], naming the common variety when it is one>", "why": "<why this form is common among members>"}]}, with an empty list if every typical member has the property.
\end{lstlisting}

\suppsubsection{Property Proposal}
\label{sec:proposal}
\begin{lstlisting}[style=prompt]
You are given a text request describing a specific class of objects, the properties of the class found so far, and one or more counterexample classes, that are not members of the class but have every one of those properties.
Your task is to extract every meaningful semantic, geometric, or structural property that characterizes the object class and tells it apart from at least one of the counterexample instances: each must hold for a typical member of the class and fail for at least one of the counterexample instances. Do not state a property that every counterexample instance also has, however true it is of the class.
Each property should capture a defining characteristic of the class: violating it should meaningfully compromise the object's recognizability, identity, or structural plausibility. Do not repeat or restate a property found so far, or one another.
Make each property checkable: if it is about a part's size (its length, width, height, or thickness), state it as a ratio to another part, not with size words such as short, long, large, small, thick, or thin. For example, write "The handle is about half as long as the blade.", not "The handle is short."
Express each as a clear, testable statement about the object.
Describe only the object's physical form: its parts and their shapes, sizes, proportions, positions, attachments, and colors. Leave out anything not visible in that form, such as behavior, temperament, facial expression, purpose, breed group, or origin (for example, "a herding breed" or "a friendly expression").
Give a general description of the class: state what holds for a typical member. Do not list variations or alternatives, such as subtypes, breeds, or the different colors or shapes members can have (for example, "red, sable, or tricolor" or "a docked tail or a long tail").
Describe the object without naming it, its class, or what kind of thing it is: for example, "There are four legs.", not "The dog is four-legged."
Each property is atomic: one full sentence stating one fact. A fact is either that a part exists ("There are legs.") or one attribute of one part: its count, size, shape, color, or position ("There are four legs.", "The ears are erect."). Do not join facts, and leave out degree words such as "very": write "There are legs." and "The ears are erect.", not "The ears are very erect and pointed."
You may describe a part the properties found so far do not mention: that it exists is added for you.

Return JSON only: {"properties": [{"property": "<statement>", "rules_out": ["<name of each counterexample instance that does not have it>"], "reason": "<one sentence>"}]}, with an empty list if no property of the physical form tells them apart. Every property must name at least one counterexample instance in "rules_out": leave out any property that none of them lacks.
\end{lstlisting}

\suppsubsection{VLM judge}
\label{sec:vlmjudge}
\begin{lstlisting}[style=prompt]
You are given a numbered list of properties and an image of an instance. For each property, answer yes if the instance in the image satisfies it and no if it does not. Evaluate each property based on the visible evidence in the image. If a property cannot be directly observed due to occlusion, viewpoint, or limited image detail, make your best judgment based on the object's overall appearance, structure, and reasonable expectations about the parts that are not visible. 
Return JSON only: {"answers": ["yes" | "no", ...]}, one answer for every property, in the order listed.
\end{lstlisting}

%% file: supplements/predicate_dsl.tex
\suppsection{Predicate logic and DSL}
\suppsubsection{Predicate DSL}
We show the full predicate DSL in Tab.~\ref{tab:dsl}, which spans logical operators, arithmetic and comparison operators, object attributes, and spatial and geometry predicates. To cover a wide range of attributes, the predicates also allow open vocabulary attirbutes that are directly parsed from the property's wording.
\input{tables/dsl}

\suppsubsection{LLM prompt for predicate translation}
\begin{lstlisting}[style=prompt]
### Instructions
- You will be given an object class and a numbered list of its properties. Translate each property into a predicate in the DSL documented below, so that a checker can test the property on an instance of the class made of named parts (components).
- First bind every part that the properties mention to a component variable, then write one predicate per property. Bind each part once and reuse its variable in every property that mentions it.
- Name the component variables `c1`, `c2`, etc. Bind the main body (e.g. the torso, the seat) first as `c1`, then the other parts.
- Use `ι` for a part the object has exactly one of, e.g. `c1 = ιc.name(c, "torso")`, and `A` for a part it has several of, e.g. `c3 = Ac.name(c, "leg")`. Write part names in lowercase and in the singular ("leg", not "legs").
- Bind with the bare variable `c`: write `ιc.`, `Ac.` or `∃c.`, followed by the condition on `c`. The condition is the one predicate right after the dot; put a condition of more than one predicate in parentheses, e.g. `¬∃c.(name(c, "tooth") ∧ arr(c, c5, "below"))`.
- To tell apart parts that share a name, give each its own name, e.g. `c4 = ιc.name(c, "left armrest")`.
- If `ι` or `A` finds no matching component, the part does not exist, and every predicate on its variable is false. So a property about a bound part needs no separate `∃`. When a property only says that a part exists, write it with `∃`, e.g. `prop1 = ∃c.name(c, "leg")` for "A corgi has legs."
- When a property says that a part does not exist, use `¬∃`, e.g. `¬∃c.name(c, "wheel")`. When it is about a part that may be absent ("the tail, when present, ..."), write `¬∃c.name(c, "tail") ∨ (...)`.
- Write each value as its own atomic predicate, not one string that packs several together, so that the logic can see each value. Split a list of values into one predicate per value, e.g. `shape(c11, "tapered") ∧ shape(c11, "pointed")` for "the muzzle is tapered and pointed". Write "X rather than Y" (or "X, not Y") as two predicates, `X ∧ ¬Y`, e.g. `shape(c11, "pointed") ∧ ¬shape(c11, "blunt")` for "the muzzle is pointed rather than blunt". Keep words together only when they name one value, e.g. "heart-shaped", "black and tan" for a coat pattern.
- Write the logical operators as symbols: `∧` for and, `∨` for or, `¬` for not.
- A predicate or measurement applied to a set bound with `A` must hold for every member of the set. For example, `shape(c4, "triangular")` means that every ear is triangular.
- When a property says that no member of a set does something ("the teeth do not extend below the chin"), write it with `¬∃` over the part, e.g. `¬∃c.(name(c, "tooth") ∧ arr(c, c23, "extend below"))`. Do not put `¬` in front of a predicate on the set: `¬arr(c24, c23, "extend below")` means that not every tooth extends below the chin, which holds as soon as one tooth stays above it.
- For predicates that relate two parts, put the part the property is about first and the reference part second. For example, for "the legs are beneath the torso" use `arr(c3, c1, "beneath")`, not `arr(c1, c3, "above")`.
- When a property relates a part to two other parts ("between the ears", "in line with the eyes and the nose"), use the three-part form `arr(a, b, c, r)`.
- Write one relation per `arr`. When a property states two relations, conjoin two `arr` predicates, e.g. `arr(c2, c1, "attached") ∧ arr(c2, c1, "at the front end of")` for "the head is attached at the front end of the torso".
- To relate or compare two members of a set, such as the two front legs, bind each member by its own name, e.g. `c7 = ιc.name(c, "left front leg")`.
- Write a posture (sitting, lying down, curled up, leaping) with `pose`, not `shape`, on the part that holds it; a posture of the whole object goes on its main body part, e.g. `pose(c1, "curled up")` for "the dog is curled up asleep". A direction a part points stays `orient`.
- Write a material (fur, wood, metal, fabric) with `mtrl` on the part made of it, not as a part of its own, e.g. `mtrl(c1, "fur")` for "the body is covered in fur".
- To measure from the place where two parts meet, such as where a leg attaches to the body, use `ctc`, e.g. `dist(ctc(c16, c1, "attachment"), ctc(c17, c1, "attachment"))`.
- Write sizes as comparisons of measurements with `cpr`. Scale a measurement by a number where the property implies a ratio, e.g. `cpr(msr(c3, "height"), "<", 0.5 * msr(c1, "length"))`.
- Write counts as integers, e.g. 2. Write every other number as a decimal, e.g. 0.5, 0.1.
- Within one predicate, order the conjuncts as follows: count comparisons, name, shape, pose, clr, mtrl, orient, size comparisons (msr, area, dist), arr, then layout. This ordering has to be strictly followed.
- Use only the operators in the DSL documentation. For `msr`, use one of the three axes of the object's frame, or, when none fits, a custom axis in the property's words, e.g. `msr(c5, "its own length")` for a neck that rises at an angle, or `msr(c2, "thickness")`. `arr`, `orient`, `layout`, `shape` and `pose` take an open vocabulary: take the value from the property's own words, without the part names, e.g. `shape(c1, "heart-shaped")` for "the body is heart-shaped" and `arr(c3, c1, "beneath")` for "the legs are beneath the torso". The values listed in the documentation are common examples, not a closed list.
- The ground, or another surface the object rests on, is bound like a part, e.g. `c9 = ιc.name(c, "ground")` for "the feet rest on the ground".
- If a property cannot be written with this DSL, output `unsupported` as its predicate.
- Above each component variable, write the comment `# Check for a <part>.`, or `# Check for <parts>.` for a part bound with `A`, e.g. `# Check for a torso.`, `# Check for legs.`.
- Name the predicates `prop1`, `prop2`, etc., in the order of the input. Above each predicate, repeat its property as a comment line starting with `#`.
- Always enclose the output with ```. Do not output any other text.

### Examples
Input:
Class: corgi
Properties:
1. A corgi has two ears.
2. A corgi's ears are triangular.
3. A corgi's ears point upward.
4. A corgi's legs are shorter than its torso.
5. A corgi's legs are attached beneath its torso.
6. A corgi's head is attached in front of its torso.
7. A corgi's tail is attached to its torso.
8. A corgi's upper body is yellow.
9. A corgi's legs are approximately cylindrical.

Output:
```
# Check for a torso.
c1 = ιc.name(c, "torso")
# Check for a head.
c2 = ιc.name(c, "head")
# Check for legs.
c3 = Ac.name(c, "leg")
# Check for ears.
c4 = Ac.name(c, "ear")
# Check for a tail.
c5 = ιc.name(c, "tail")
# Check for an upper body.
c6 = ιc.name(c, "upper body")
# A corgi has two ears.
prop1 = cpr(count(c4), "=", 2)
# A corgi's ears are triangular.
prop2 = shape(c4, "triangular")
# A corgi's ears point upward.
prop3 = orient(c4, "upward")
# A corgi's legs are shorter than its torso.
prop4 = cpr(msr(c3, "height"), "<", 0.5 * msr(c1, "length"))
# A corgi's legs are attached beneath its torso.
prop5 = arr(c3, c1, "attached") ∧ arr(c3, c1, "beneath")
# A corgi's head is attached in front of its torso.
prop6 = arr(c2, c1, "attached") ∧ arr(c2, c1, "in front of")
# A corgi's tail is attached to its torso.
prop7 = arr(c5, c1, "attached")
# A corgi's upper body is yellow.
prop8 = clr(c6, "yellow")
# A corgi's legs are approximately cylindrical.
prop9 = shape(c3, "approximately cylindrical")
```

### Template
```
# Check for < part 1 >
c1 = < Binding for part 1 >
# Check for < part 2 >
c2 = < Binding for part 2 >
...

# < Property 1 >
prop1 = < Predicate for property 1 >
# < Property 2 >
prop2 = < Predicate for property 2 >
...
```

### DSL Documentation
Axes and directions are in the object's own frame: "length" is front to back, "width" is left to right, and "height" is bottom to top. Front is the way the object faces, and left and right are the object's own left and right.

ιvar.expr  (iota)
"""
Selects the one component of the instance that satisfies expr, and binds it to a component variable.
Args:
    var (Variable): The bound variable. Always write `c`.
    expr (bool): A condition on `c`, usually its name.
Returns:
    Component: The component that satisfies expr. If none does, the part does not exist, and every predicate on c1 is false.
Examples:
    the torso: c1 = ιc.name(c, "torso")
    the left armrest: c4 = ιc.name(c, "left armrest")
"""

Avar.expr  (all)
"""
Selects every component of the instance that satisfies expr, and binds the set to a component variable.
Args:
    var (Variable): The bound variable. Always write `c`.
    expr (bool): A condition on `c`, usually its name.
Returns:
    Component set: The components that satisfy expr. If none does, the part does not exist, and every predicate on c3 is false.
Examples:
    the legs: c3 = Ac.name(c, "leg")
NOTE: count(c3) is the number of legs. Any other predicate or measurement on c3 must hold for every leg, so ¬ in front of one means "not every leg". For "no leg", use ¬∃.
"""

∃var.expr  (exists)
"""
Checks whether some component of the instance satisfies expr. Use it for a property that only says a part exists, for a part that must be absent (¬∃), and for a part that may be absent. Other properties about a bound part need no ∃: every predicate on a binding that found nothing is false.
Args:
    var (Variable): The bound variable. Always write `c`.
    expr (bool): A condition on `c`.
Returns:
    bool: True if at least one component satisfies expr.
Examples:
    there are legs: ∃c.name(c, "leg")
    the tail, when present, is attached to the torso: ¬∃c.name(c, "tail") ∨ arr(c5, c1, "attached")
    there are brown patches on the torso: ∃c.(name(c, "patch") ∧ clr(c, "brown") ∧ arr(c, c1, "on"))
    the teeth do not extend below the chin: ¬∃c.(name(c, "tooth") ∧ arr(c, c23, "extend below"))
"""

¬expr  (not)
expr1 ∧ expr2  (and)
expr1 ∨ expr2  (or)
"""
The negation of an expression, and the conjunction or disjunction of two expressions.
Args:
    expr, expr1, expr2 (bool): The expressions to combine.
Returns:
    bool: The negation, conjunction, or disjunction.
Examples:
    there are no wheels: ¬∃c.name(c, "wheel")
    the legs are attached beneath the torso: arr(c3, c1, "attached") ∧ arr(c3, c1, "beneath")
    the tail is white or brown: clr(c5, "white") ∨ clr(c5, "brown")
"""

x + y, x - y, x * y, x / y
"""
Arithmetic on numbers: literals, measurements, counts, and distances.
Args:
    x, y (float): The operands.
Returns:
    float: The result.
Examples:
    half the length of the torso: 0.5 * msr(c1, "length")
"""

cpr(v1, op, v2)
"""
Compares two numbers.
Args:
    v1 (float): The left-hand value.
    op (str): The comparison. One of "<", ">", "=", "<=", ">=".
    v2 (float): The right-hand value.
Returns:
    bool: True if v1 op v2 holds.
Examples:
    two ears: cpr(count(c4), "=", 2)
    the neck is taller than the legs: cpr(msr(c2, "height"), ">", msr(c4, "height"))
"""

count(C)
"""
Counts the components in a set.
Args:
    C (Component set): A set bound with `A`.
Returns:
    int: The number of components in C.
Examples:
    the number of legs: count(c3)
"""

approx(v1, v2)
"""
Checks whether two numbers are approximately equal, for a property that says "about" or "roughly". The checker decides how close is close enough.
Args:
    v1 (float): The first value.
    v2 (float): The second value.
Returns:
    bool: True if v1 and v2 are approximately equal.
Examples:
    the seat is roughly square: approx(msr(c1, "length"), msr(c1, "width"))
    the legs are about one quarter as long as the body: approx(msr(c3, "height"), 0.25 * msr(c1, "length"))
"""

name(c, name_val)
"""
Checks whether a component has a given name.
Args:
    c (Component): The component to check.
    name_val (str): A part name, lowercase and singular, e.g. "torso", "leg", "ear".
Returns:
    bool: True if c is named name_val.
"""

clr(c, color_val)
"""
Checks whether a component has a given color.
Args:
    c (Component or Component set): The component(s) to check.
    color_val (str): A color name, e.g. "yellow", "brown", "white".
Returns:
    bool: True if c has the color color_val.
Examples:
    the torso is yellow: clr(c1, "yellow")
"""

mtrl(c, material_val)
"""
Checks whether a component is made of, or covered in, a given material.
Args:
    c (Component or Component set): The component(s) to check.
    material_val (str): A material, e.g. "fur", "feathers", "scales", "wood", "metal", "fabric", "glass".
Returns:
    bool: True if c is made of or covered in material_val.
Examples:
    the body is covered in fur: mtrl(c1, "fur")
    the seat is wooden: mtrl(c1, "wood")
"""

msr(c, a)
"""
Measures the extent of a component along an axis.
Args:
    c (Component or Component set): The component(s) to measure.
    a (str): One of "length" (front to back), "width" (left to right), "height" (bottom to top) in the object's frame; or, when none fits, a custom axis in the property's words, e.g. "its own length" (along the part's own main axis), "thickness", "diameter".
Returns:
    float: The extent of c along a.
Examples:
    the length of the torso: msr(c1, "length")
    the legs are shorter than half the torso: cpr(msr(c3, "height"), "<", 0.5 * msr(c1, "length"))
    the neck, which rises at an angle, is less than a quarter as long as the body: cpr(msr(c5, "its own length"), "<", 0.25 * msr(c1, "length"))
"""

area(c)
"""
Measures the area of a component: the area it covers in the object's outline, seen face on.
Args:
    c (Component or Component set): The component(s) to measure. For a set, the total area of its members.
Returns:
    float: The area of c.
Examples:
    the eyes together cover less than half of the face: cpr(area(c18), "<", 0.5 * area(c19))
    the white patch covers most of the chest: cpr(area(c9), ">", 0.5 * area(c8))
"""

ctc(a, b, s)
"""
Returns the place where two components touch, as a point, for measuring from it with dist.
Args:
    a (Component or Component set): The part the property is about.
    b (Component): The part it touches.
    s (str): The kind of contact: "attachment" (where a is joined to b), "surface" (where their surfaces touch without being joined), "volume" (where they overlap).
Returns:
    Point: The contact point between a and b. If they do not touch, there is none, and every predicate on it is false.
Examples:
    the point where the tail attaches to the body: ctc(c5, c1, "attachment")
    the front and rear legs attach to the body more than half its length apart: cpr(dist(ctc(c16, c1, "attachment"), ctc(c17, c1, "attachment")), ">", 0.5 * msr(c1, "length"))
"""

arr(a, b, r)
arr(a, b, c, r)
"""
Checks how one part is arranged relative to another: on which side of it, at which region of it, or in what contact with it. The three-part form arr(a, b, c, r) relates a to two parts at once, as in "between b and c". Open vocabulary: take the relation from the property's own words, without the part names. Write one relation per arr; conjoin two arr predicates for two relations.
Args:
    a (Component or Component set): The part the property is about.
    b (Component): The reference part.
    c (Component, optional): A second reference part, for a relation to two parts.
    r (str, open vocabulary): The relation, in the property's words. Common values for two parts ("between", "midway between", "in line with"); side of b (a outside b): "above", "below", "front", "behind", "left", "right", "beside", "level" (at the same height), "near". Region of b (a on or at a part of b): "top", "bottom", "front end", "rear end", "side", "center", "end" (the free end or tip), "base" (where b is attached). Contact with b: "attached", "resting" (on b, supported by it), "inside", "overlapping", "covering", "apart" (with a gap).
Returns:
    bool: True if a is arranged relative to b as r.
Examples:
    the legs are beneath the torso: arr(c3, c1, "beneath")
    the head is attached at the front end of the torso: arr(c2, c1, "attached") ∧ arr(c2, c1, "at the front end of")
    the ears are on top of the head: arr(c4, c2, "on top of")
    the tongue is inside the mouth: arr(c6, c7, "inside")
    the nose is between the eyes: arr(c12, c22, c23, "between")
"""

orient(a, d)
"""
Checks which way a part points or runs: the direction of its tip or free end, or of its main axis. Open vocabulary: take the direction from the property's own words, without the part names.
Args:
    a (Component or Component set): The part the property is about.
    d (str or relative direction, open vocabulary): The direction, in the property's words. Common values: "up", "down", "forward", "back", "sideways", "outward", "horizontal", "vertical"; or relative to a part b: along(b) (parallel to b), across(b) (perpendicular to b), toward(b), away(b).
Returns:
    bool: True if a points or runs in direction d.
Examples:
    the ears point upward: orient(c4, "upward")
    the tail is held out horizontally: orient(c5, "held out horizontally")
    the backrest is perpendicular to the seat: orient(c2, across(c1))
"""

layout(A, p, b)
"""
Checks how the parts in a set are arranged together. Open vocabulary: take the pattern from the property's own words, without the part names.
Args:
    A (Component set): The parts, bound with A.
    p (str, open vocabulary): The pattern, in the property's words. Common values: "row", "ring" (around b), "stacked", "pair" (side by side, at the same height), "mirrored" (about b's axis), "spaced" (evenly, with gaps).
    b (Component, optional): The part the pattern is around, along or about. Leave it out when the pattern needs no reference part.
Returns:
    bool: True if the parts in A are arranged as p.
Examples:
    the spheres are stacked: layout(c2, "stacked")
    the ears are mirror images on either side of the head: layout(c4, "mirror images on either side of", c2)
    the toes are evenly spaced: layout(c8, "evenly spaced")
"""

shape(a, s)
"""
Checks whether a part has a given shape. Open vocabulary: take the shape from the property's own words, without the part names.
Args:
    a (Component or Component set): The part(s) to check.
    s (str, open vocabulary): The shape, in the property's words, e.g. "triangular", "round", "conical", "tapered", "heart-shaped", "approximately cylindrical".
Returns:
    bool: True if a has the shape s.
Examples:
    the ears are triangular: shape(c4, "triangular")
    the legs are approximately cylindrical: shape(c3, "approximately cylindrical")
    the body is heart-shaped: shape(c1, "heart-shaped")
    the muzzle is tapered and pointed rather than blunt: shape(c11, "tapered") ∧ shape(c11, "pointed") ∧ ¬shape(c11, "blunt")
"""

pose(a, s)
"""
Checks whether a part is in a given pose: a posture it can take and leave, unlike its shape. Open vocabulary: take the pose from the property's own words, without the part names.
Args:
    a (Component or Component set): The part(s) to check. A posture of the whole object goes on its main body part.
    s (str, open vocabulary): The pose, in the property's words. Common values: "standing", "sitting", "lying down", "curled up", "leaping", "mid-stride", "folded", "extended".
Returns:
    bool: True if a is in pose s.
Examples:
    the dog is sitting on its haunches: pose(c1, "sitting on its haunches")
    the dog is curled up asleep: pose(c1, "curled up")
    the body is in a leaping pose: pose(c1, "leaping")
    the front legs are folded under the body: pose(c15, "folded") ∧ arr(c15, c1, "beneath")
"""

dist(c1, c2)
"""
Measures the distance between two components, or between contact points from ctc. Given a set, it holds for every member, as other measurements do: dist(c15, c16) with the front legs and the rear legs compares every front leg with every rear leg. For two members of one set, bind each by its own name.
Args:
    c1 (Component, Component set or Point): The first part, or a contact point.
    c2 (Component, Component set or Point): The second part, or a contact point.
Returns:
    float: The distance between c1 and c2.
Examples:
    the tail is farther from the head than the torso is long: cpr(dist(c5, c2), ">", msr(c1, "length"))
    the two front legs are less than half the body length apart: cpr(dist(c24, c25), "<", 0.5 * msr(c1, "length"))
"""

### Input
Class: {cls}
Properties:
{properties}

Output:
\end{lstlisting}

\suppsubsection{LLM prompt for attribute canonicalization}
\begin{lstlisting}[style=prompt]
You are given the values that one feature of one part of an object takes in several statements about it. Give each value a canonical name: only values that mean exactly the same thing get the same name ("tan" and "tan-colored"), which is the most specific of their own wordings; related but different values, such as pointed, tapered and fox-like, keep their own names. Then group the canonical values into axes: an axis is a set of values of which a part has at most one (for example blunt and pointed). Values that a part can have together, such as the colors of a multi-colored coat, are not on one axis. An axis is exhaustive only when its values cover every possibility, such as present and absent; directions, colors, shapes and poses can always take another value (a muzzle that points forward or backward can also point sideways), so their axes are not exhaustive. A value that excludes no other value is on no axis.

Return JSON only: {"canonical": {"<value>": "<canonical name>", ...}, "axes": [{"values": ["<canonical name>", ...], "exhaustive": true | false}, ...]}

\end{lstlisting}

\suppsubsection{LLM prompt for back-translating simplified predicate to natural language}
\begin{lstlisting}[style=prompt]
Translate each DSL formula back into one plain English sentence about the class, written the way a person would describe it. Say exactly what the formula says: keep every condition, number, "or" and "not", and add nothing. Write it as briefly as that meaning allows:
- Name each part once. Do not repeat the subject in every clause: write "The wings are made of metal, composite, or carbon-fiber composite.", not "The wings are made of metal, or the wings are made of composite, or ...".
- Say once what every alternative shares, then list the alternatives: write "The neck is attached to the shoulder and either curves down and then up to the head or slopes straight down to it.", not "Either the neck curves down and then up to the head and is attached to the shoulder, or the neck slopes down to the head and is attached to the shoulder."
- Merge alternatives about the same attribute into one list ("short, or shaggy and thick"), and use "either" only where the sentence would be unclear without it.
- Use everyday words for the logic: "rests on the ground", not "is at a distance of zero from the ground"; "there are two", not "the count is exactly two".
Use the part names from the bindings, not the variables. Write simple ratios in words ("at most one third as tall as the body is long") and others as decimals ("0.7 to 1.25 times as long"). The original property is given only for its wording; describe the formula, not the property.

Return JSON only: {"<id>": "<sentence>", ...}
\end{lstlisting}


%% file: tables/dsl.tex
\begin{table*}[t]

\centering
\scriptsize
\setlength{\tabcolsep}{3pt}
\renewcommand{\arraystretch}{0.82}
\caption{Domain-specific language (DSL) for representing object properties. $^\dagger$Open vocabulary: values are taken from the property's wording.}
\label{tab:property_dsl}
\vspace{-4pt}
\begin{tabularx}{\textwidth}{@{}l l >{\raggedright\arraybackslash}X@{}}
\toprule
\textbf{Name} & \textbf{Syntax} & \textbf{Description} \\
\midrule
Variables & \texttt{c\_i} & Object component variables. \\
\midrule
\multicolumn{3}{@{}l}{\textit{Quantifiers and Logical Operators}} \\
\midrule
Iota & $\iota$\texttt{c.expr} & Binds the unique matching component; false if absent. \\
All & $A$\texttt{c.expr} & Binds all matching components; predicates hold for each. \\
Exists & $\exists$\texttt{c.expr} & True if a matching component exists; $\neg\exists$ denotes absence. \\
Not, and, or & $\neg$, $\land$, $\lor$ & Logical negation, conjunction, disjunction. \\
\midrule
\multicolumn{3}{@{}l}{\textit{Arithmetic and Comparison Operators}} \\
\midrule
Arithmetic & \texttt{+, -, *, /} & Arithmetic on numerical values. \\
Comparison & \texttt{cpr(v1, op, v2)} & Tests \texttt{v1 op v2}, $op\in\{<,>,=,\leq,\geq\}$. \\
Count & \texttt{count(C)} & Number of components in \texttt{C}. \\
Approximation & \texttt{approx(v1, v2)} & Tests approximate equality. \\
\midrule
\multicolumn{3}{@{}l}{\textit{Object Attributes}} \\
\midrule
Name & \texttt{name(c, name\_val)} & Component name. \\
Shape$^\dagger$ & \texttt{shape(a, s)} & Shape of \texttt{a}. \\
Pose$^\dagger$ & \texttt{pose(a, s)} & Posture of \texttt{a}. \\
Color & \texttt{clr(c, color\_val)} & Color of \texttt{c}. \\
Material & \texttt{mtrl(c, material\_val)} & Material of \texttt{c}. \\
Measurement & \texttt{msr(c, a)} & Extent along axis \texttt{a}. \\
Area & \texttt{area(c)} & Area of \texttt{c}; summed over sets. \\
Contact & \texttt{ctc(a, b, s)} & Contact point between \texttt{a}, \texttt{b} of type \texttt{s}. \\
\midrule
\multicolumn{3}{@{}l}{\textit{Spatial and Geometry Predicates}} \\
\midrule
Arrangement$^\dagger$ & \texttt{arr(a, b, r)} & Relation \texttt{r} between \texttt{a} and \texttt{b}. \\
 & \texttt{arr(a, b, c, r)} & Relation \texttt{r} between \texttt{a} and both \texttt{b}, \texttt{c}. \\
Orientation$^\dagger$ & \texttt{orient(a, d)} & Direction \texttt{d} of \texttt{a}. \\
Layout$^\dagger$ & \texttt{layout(A, p, b)} & Pattern \texttt{p} of parts \texttt{A}, optionally about \texttt{b}. \\
Distance & \texttt{dist(c1, c2)} & Distance between components or contact points. \\
\bottomrule
\end{tabularx}
\vspace{2pt}

\begin{minipage}{\textwidth}
\tiny
\setlength{\parskip}{0pt}
\textbf{Common values.}
\texttt{arr}: side (\textit{above, below, front, behind, left, right, beside, level, near}); region (\textit{top, bottom, front end, rear end, side, center, end, base}); contact (\textit{attached, resting, inside, overlapping, covering, apart}); two-part (\textit{between, in line with}).
\texttt{orient}: \textit{up, down, forward, back, sideways, outward, horizontal, vertical}; relative: \texttt{along(b)}, \texttt{across(b)}, \texttt{toward(b)}, \texttt{away(b)}.
\texttt{pose}: \textit{standing, sitting, lying down, curled up, leaping, mid-stride, folded, extended}.
\texttt{layout}: \textit{row, ring, stacked, pair, mirrored, spaced}.
\texttt{ctc}: \textit{attachment, surface, volume}.
\end{minipage}
\vspace{-6pt}
\label{tab:dsl}
\end{table*}

%% file: supplements/dataset_add.tex
\begin{figure*}[b]
    \centering
    \includegraphics[width=\linewidth]{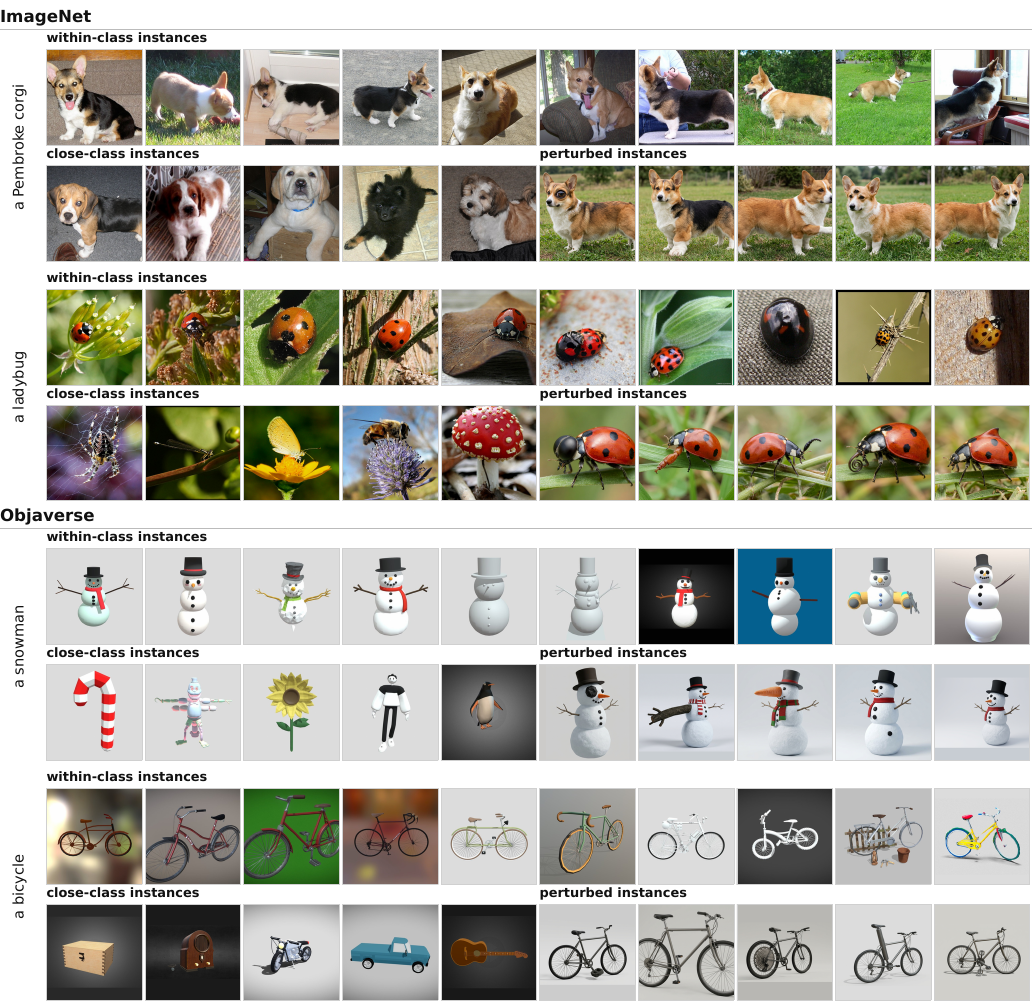}
    \caption{Additional examples of dataset instances from ImageNet and Objaverse.}
    \label{fig:data_examples_img}
\end{figure*}
\suppsection{Additional dataset examples}

\begin{figure*}[t]
    \centering
    \includegraphics[width=\linewidth]{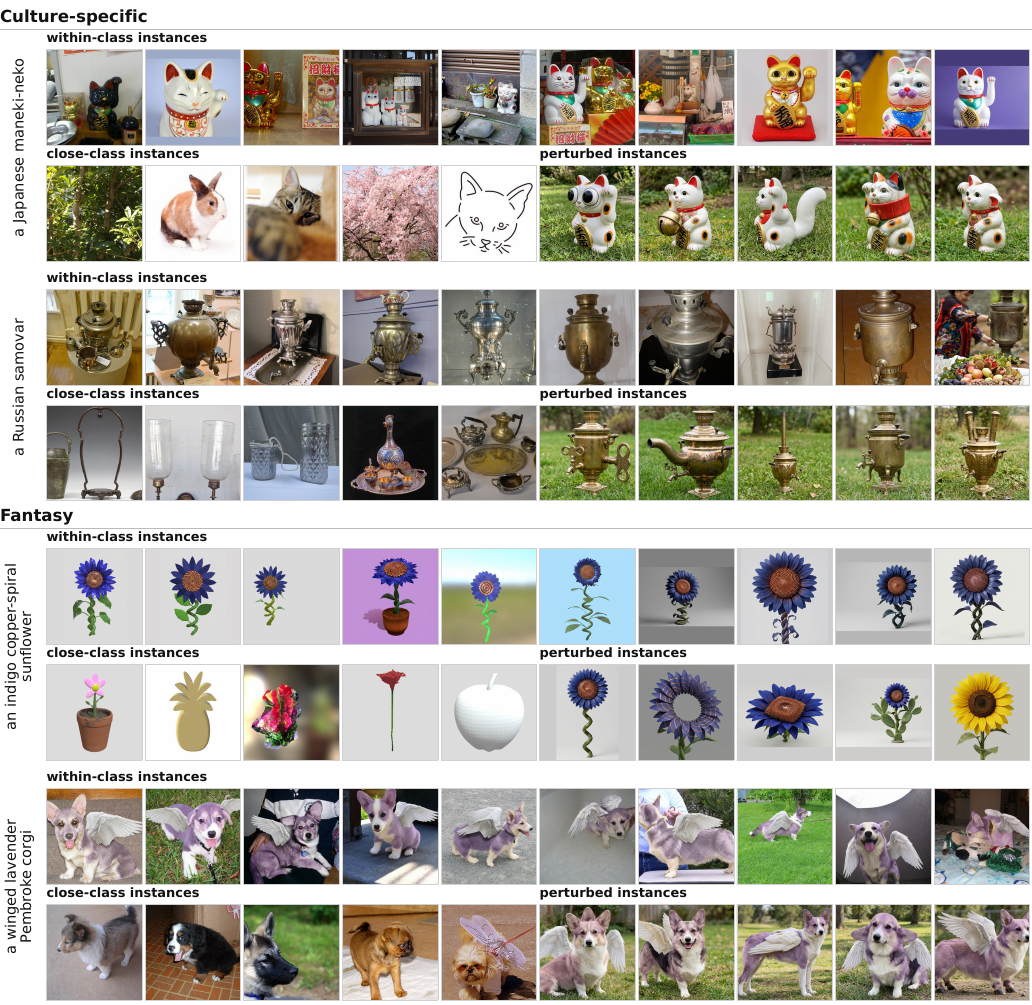}
    \caption{Additional examples of dataset instances from Culture-Specific and Fantasy.}
    \label{fig:data_examples_fant}
\end{figure*}

In Fig.~\ref{fig:data_examples_img} and Fig.~\ref{fig:data_examples_fant} we share additional examples of two classes from each domain in our evaluation dataset. We show randomly sampled 10 images for within-class instances, 5 images each for close-class and perturbed instances. We will share the full dataset upon release.

%% file: main.bib
@String(CVPR= {IEEE Conf. Comput. Vis. Pattern Recog.})

@String(ICCV= {Int. Conf. Comput. Vis.})

@String(ECCV= {Eur. Conf. Comput. Vis.})

@String(AAAI = {AAAI})

@String(CVPR  = {CVPR})

@String(ICCV  = {ICCV})

@String(ECCV  = {ECCV})

@inproceedings{krizhevsky-alexnet-2012,
 author = {Krizhevsky, Alex and Sutskever, Ilya and Hinton, Geoffrey E},
 booktitle = {Advances in Neural Information Processing Systems},
 editor = {F. Pereira and C.J. Burges and L. Bottou and K. Weinberger},
 pages = {},
 publisher = {Curran Associates, Inc.},
 title = {ImageNet Classification with Deep Convolutional Neural Networks},
 url = {https://proceedings.neurips.cc/paper_files/paper/2012/file/c399862d3b9d6b76c8436e924a68c45b-Paper.pdf},
 volume = {25},
 year = {2012}
}

@inproceedings{deng-imagenet-2009,
    author={Deng, Jia and Dong, Wei and Socher, Richard and Li, Li-Jia and Kai Li and Li Fei-Fei},
    booktitle={2009 IEEE Conference on Computer Vision and Pattern Recognition}, 
    title={ImageNet: A large-scale hierarchical image database}, 
    year={2009},
    volume={},
    number={},
    pages={248-255},
    doi={10.1109/CVPR.2009.5206848}
}

@inproceedings{radford-clip-2021,
    title = 	 {Learning Transferable Visual Models From Natural Language Supervision},
    author =       {Radford, Alec and Kim, Jong Wook and Hallacy, Chris and Ramesh, Aditya and Goh, Gabriel and Agarwal, Sandhini and Sastry, Girish and Askell, Amanda and Mishkin, Pamela and Clark, Jack and Krueger, Gretchen and Sutskever, Ilya},
    booktitle = 	 {Proceedings of the 38th International Conference on Machine Learning},
    pages = 	 {8748--8763},
    year = 	 {2021},
    editor = 	 {Meila, Marina and Zhang, Tong},
    volume = 	 {139},
    series = 	 {Proceedings of Machine Learning Research},
    month = 	 {18--24 Jul},
    publisher =    {PMLR},
    url = 	 {https://proceedings.mlr.press/v139/radford21a.html}
}

@inproceedings{farhadi-describing-2009,
    title = "Describing objects by their attributes",
    author = "Ali Farhadi and Ian Endres and Derek Hoiem and David Forsyth",
    year = "2009",
    doi = "10.1109/CVPRW.2009.5206772",
    language = "English (US)",
    isbn = "9781424439935",
    series = "2009 IEEE Conference on Computer Vision and Pattern Recognition, CVPR 2009",
    publisher = "IEEE Computer Society",
    pages = "1778--1785",
    booktitle = "2009 IEEE Computer Society Conference on Computer Vision and Pattern Recognition Workshops, CVPR Workshops 2009",
    note = "2009 IEEE Conference on Computer Vision and Pattern Recognition, CVPR 2009 ; Conference date: 20-06-2009 Through 25-06-2009"
}

@inproceedings{lampert-learning-2009,
    author={Lampert, Christoph H. and Nickisch, Hannes and Harmeling, Stefan},
    booktitle={2009 IEEE Conference on Computer Vision and Pattern Recognition}, 
    title={Learning to detect unseen object classes by between-class attribute transfer}, 
    year={2009},
    volume={},
    number={},
    pages={951-958},
    doi={10.1109/CVPR.2009.5206594}
}

@inproceedings{parikh-attributes-2011,
    author={Parikh, Devi and Grauman, Kristen},
    booktitle={2011 International Conference on Computer Vision}, 
    title={Relative attributes}, 
    year={2011},
    volume={},
    number={},
    pages={503-510},
    doi={10.1109/ICCV.2011.6126281}
}

@article{angluin-sets-1987,
    title = {Learning regular sets from queries and counterexamples},
    journal = {Information and Computation},
    volume = {75},
    number = {2},
    pages = {87-106},
    year = {1987},
    issn = {0890-5401},
    doi = {https://doi.org/10.1016/0890-5401(87)90052-6},
    url = {https://www.sciencedirect.com/science/article/pii/0890540187900526},
    author = {Dana Angluin}
}

@inproceedings{cho-davidsonian-2023,
    author = {Cho, Jaemin and Hu, Yushi and Baldridge, Jason and Garg, Roopal and Anderson, Peter and Krishna, Ranjay and Bansal, Mohit and Pont-Tuset, Jordi and Wang, Su},
    booktitle = {International Conference on Learning Representations},
    editor = {B. Kim and Y. Yue and S. Chaudhuri and K. Fragkiadaki and M. Khan and Y. Sun},
    pages = {15625--15645},
    title = {Davidsonian Scene Graph: Improving Reliability in Fine-grained Evaluation for Text-to-Image Generation},
    url = {https://proceedings.iclr.cc/paper_files/paper/2024/file/446905abfec9db8856f7f7465bbd5552-Paper-Conference.pdf},
    volume = {2024},
    year = {2024}
}

@book{smith-categories-1981,
    url = {https://doi.org/10.4159/harvard.9780674866270},
    title = {Categories and Concepts},
    author = {Edward E. Smith and Douglas L. Medin},
    publisher = {Harvard University Press},
    address = {Cambridge, MA and London, England},
    doi = {doi:10.4159/harvard.9780674866270},
    isbn = {9780674866270},
    year = {1981},
    lastchecked = {2026-11-15}
}

@misc{ding-counterfactual-2025,
      title={Explanation-Driven Counterfactual Testing for Faithfulness in Vision-Language Model Explanations}, 
      author={Sihao Ding and Santosh Vasa and Aditi Ramadwar},
      year={2025},
      eprint={2510.00047},
      archivePrefix={arXiv},
      primaryClass={cs.CV},
      url={https://arxiv.org/abs/2510.00047}
}

@article{doersch-paris-2015,
    author = {Doersch, Carl and Singh, Saurabh and Gupta, Abhinav and Sivic, Josef and Efros, Alexei A.},
    title = {What makes Paris look like Paris?},
    year = {2015},
    issue_date = {December 2015},
    publisher = {Association for Computing Machinery},
    address = {New York, NY, USA},
    volume = {58},
    number = {12},
    issn = {0001-0782},
    url = {https://doi.org/10.1145/2830541},
    doi = {10.1145/2830541},
    journal = {Commun. ACM},
    month = nov,
    pages = {103–110},
    numpages = {8}
}

@misc{drucker-counterexample-2026,
    title={The Counterexample Game: Iterated Conceptual Analysis and Repair in Language Models}, 
    author={Daniel Drucker and Kyle Mahowald},
    year={2026},
    eprint={2605.03936},
    archivePrefix={arXiv},
    primaryClass={cs.CL},
    url={https://arxiv.org/abs/2605.03936}
}

@inproceedings{dunlap-differences-2024,
    author={Dunlap, Lisa and Zhang, Yuhui and Wang, Xiaohan and Zhong, Ruiqi and Darrell, Trevor and Steinhardt, Jacob and Gonzalez, Joseph E. and Yeung-Levy, Serena},
    booktitle={2024 IEEE/CVF Conference on Computer Vision and Pattern Recognition (CVPR)}, 
    title={Describing Differences in Image Sets with Natural Language}, 
    year={2024},
    volume={},
    number={},
    pages={24199-24208},
    doi={10.1109/CVPR52733.2024.02284}
}

@inproceedings{esfandiarpoor-differential-2024,
    author = {Esfandiarpoor, Reza and Bach, Stephen},
    booktitle = {International Conference on Learning Representations},
    editor = {B. Kim and Y. Yue and S. Chaudhuri and K. Fragkiadaki and M. Khan and Y. Sun},
    pages = {5849--5873},
    title = {Follow-Up Differential Descriptions: Language Models Resolve Ambiguities for Image Classification},
    url = {https://proceedings.iclr.cc/paper_files/paper/2024/file/17eca81974d2fd34f458916e0bfd820d-Paper-Conference.pdf},
    volume = {2024},
    year = {2024}
}

@misc{gare-images-2026,
    title={Attributes Should Come from Images, Not Class Names: Distribution-Conditioned Attribute Selection for Vision-Language Models}, 
    author={Gautam Rajendrakumar Gare and Jia Shi and Zhiqiu Lin and Deepak Pathak and John Galeotti and Deva Ramanan},
    year={2026},
    eprint={2607.18695},
    archivePrefix={arXiv},
    primaryClass={cs.CV},
    url={https://arxiv.org/abs/2607.18695}
}

@inproceedings{goyal-counterfactual-2019,
    title={Counterfactual Visual Explanations},
    author={Goyal, Yash and Wu, Ziyan and Ernst, Jan and Batra, Dhruv and Parikh, Devi and Lee, Stefan},
    booktitle={Proceedings of the 36th International Conference on Machine Learning},
    pages={2376--2384},
    year={2019},
    editor={Chaudhuri, Kamalika and Salakhutdinov, Ruslan},
    volume={97},
    series={Proceedings of Machine Learning Research},
    month={09--15 Jun},
    publisher={PMLR},
    url={https://proceedings.mlr.press/v97/goyal19a.html}
}

@inproceedings{he-partimagenet-2022,
    author="He, Ju
    and Yang, Shuo
    and Yang, Shaokang
    and Kortylewski, Adam
    and Yuan, Xiaoding
    and Chen, Jie-Neng
    and Liu, Shuai
    and Yang, Cheng
    and Yu, Qihang
    and Yuille, Alan",
    editor="Avidan, Shai
    and Brostow, Gabriel
    and Ciss{\'e}, Moustapha
    and Farinella, Giovanni Maria
    and Hassner, Tal",
    title="PartImageNet: A Large, High-Quality Dataset of Parts",
    booktitle="Computer Vision -- ECCV 2022",
    year="2022",
    publisher="Springer Nature Switzerland",
    address="Cham",
    pages="128--145",
    isbn="978-3-031-20074-8"
}

@inproceedings{johnson-retrieval-2015,
    author = {Johnson, Justin and Krishna, Ranjay and Stark, Michael and Li, Li-Jia and Shamma, David and Bernstein, Michael and Fei-Fei, Li},
    title = {Image Retrieval Using Scene Graphs},
    booktitle = {Proceedings of the IEEE Conference on Computer Vision and Pattern Recognition (CVPR)},
    month = {June},
    year = {2015}
}

@inproceedings{koh-concept-2020,
  title={Concept Bottleneck Models},
  author={Koh, Pang Wei and Nguyen, Thao and Tang, Yew Siang and Mussmann, Stephen and Pierson, Emma and Kim, Been and Liang, Percy},
  booktitle={Proceedings of the 37th International Conference on Machine Learning},
  pages={5338--5348},
  year={2020},
  editor={III, Hal Daumé and Singh, Aarti},
  volume={119},
  series={Proceedings of Machine Learning Research},
  month={13--18 Jul},
  publisher={PMLR},
  url={https://proceedings.mlr.press/v119/koh20a.html}
}

@article{krishna-genome-2017,
    author={Krishna, Ranjay and Zhu, Yuke and Groth, Oliver and Johnson, Justin and Hata, Kenji and Kravitz, Joshua and Chen, Stephanie and Kalantidis, Yannis and Li, Li-Jia and Shamma, David A. and Bernstein, Michael S. and Fei-Fei, Li},
    title={Visual Genome: Connecting Language and Vision Using Crowdsourced Dense Image Annotations},
    year={2017},
    issue_date={May 2017},
    publisher={Kluwer Academic Publishers},
    address={USA},
    volume={123},
    number={1},
    issn={0920-5691},
    url={https://doi.org/10.1007/s11263-016-0981-7},
    doi={10.1007/s11263-016-0981-7},
    journal={Int. J. Comput. Vision},
    month=may,
    pages={32–73},
    numpages={42}
}

@misc{lim-fager-2026,
    title={FAGER: Factually Grounded Evaluation and Refinement of Text-to-Image Models}, 
    author={Youngsun Lim and Cusuh Ham and Pin-Yu Chen and Deepti Ghadiyaram},
    year={2026},
    eprint={2605.19111},
    archivePrefix={arXiv},
    primaryClass={cs.CV},
    url={https://arxiv.org/abs/2605.19111}
}

@misc{menon-classification-2022,
      title={Visual Classification via Description from Large Language Models}, 
      author={Sachit Menon and Carl Vondrick},
      year={2022},
      eprint={2210.07183},
      archivePrefix={arXiv},
      primaryClass={cs.CV},
      url={https://arxiv.org/abs/2210.07183}, 
}

@misc{oikarinen-label-2023,
    title={Label-Free Concept Bottleneck Models}, 
    author={Tuomas Oikarinen and Subhro Das and Lam M. Nguyen and Tsui-Wei Weng},
    year={2023},
    eprint={2304.06129},
    archivePrefix={arXiv},
    primaryClass={cs.LG},
    url={https://arxiv.org/abs/2304.06129}, 
}

@inproceedings{panagopoulou-viunit-2025,
    author={Panagopoulou, Artemis and Zhou, Honglu and Savarese, Silvio and Xiong, Caiming and Callison-Burch, Chris and Yatskar, Mark and Niebles, Juan Carlos},
    booktitle={2025 IEEE/CVF Conference on Computer Vision and Pattern Recognition (CVPR)}, 
    title={ViUniT: Visual Unit Tests for More Robust Visual Programming}, 
    year={2025},
    volume={},
    number={},
    pages={24646-24656},
    doi={10.1109/CVPR52734.2025.02295}
}

@inproceedings{pratt-platypus-2023,
    author={Pratt, Sarah and Covert, Ian and Liu, Rosanne and Farhadi, Ali},
    booktitle={2023 IEEE/CVF International Conference on Computer Vision (ICCV)}, 
    title={What does a platypus look like? Generating customized prompts for zero-shot image classification}, 
    year={2023},
    volume={},
    number={},
    pages={15645-15655},
    doi={10.1109/ICCV51070.2023.01438}
}

@article{rabold-contrastive-2022,
    author = {Rabold, Johannes and Siebers, Michael and Schmid, Ute},
    title = {Generating contrastive explanations for inductive logic programming based on a near miss approach},
    year = {2022},
    issue_date = {May 2022},
    publisher = {Kluwer Academic Publishers},
    address = {USA},
    volume = {111},
    number = {5},
    issn = {0885-6125},
    url = {https://doi.org/10.1007/s10994-021-06048-w},
    doi = {10.1007/s10994-021-06048-w},
    journal = {Mach. Learn.},
    month = may,
    pages = {1799–1820},
    numpages = {22}
}

@inproceedings{ramanathan-paco-2023,
    author={Ramanathan, Vignesh and Kalia, Anmol and Petrovic, Vladan and Wen, Yi and Zheng, Baixue and Guo, Baishan and Wang, Rui and Marquez, Aaron and Kovvuri, Rama and Kadian, Abhishek and Mousavi, Amir and Song, Yiwen and Dubey, Abhimanyu and Mahajan, Dhruv},
    booktitle={2023 IEEE/CVF Conference on Computer Vision and Pattern Recognition (CVPR)}, 
    title={PACO: Parts and Attributes of Common Objects}, 
    year={2023},
    volume={},
    number={},
    pages={7141-7151},
    doi={10.1109/CVPR52729.2023.00690}
}

@article{ribeiro-anchors-2018,
    title={Anchors: High-Precision Model-Agnostic Explanations},
    volume={32},
    url={https://ojs.aaai.org/index.php/AAAI/article/view/11491},
    DOI={10.1609/aaai.v32i1.11491},
    number={1},
    journal={Proceedings of the AAAI Conference on Artificial Intelligence},
    author={Ribeiro, Marco Tulio and Singh, Sameer and Guestrin, Carlos},
    year={2018},
    month={Apr.}
}

@inproceedings{roth-waffleclip-2023,
  author={Roth, Karsten and Kim, Jae Myung and Sophia Koepke, A. and Vinyals, Oriol and Schmid, Cordelia and Akata, Zeynep},
  booktitle={2023 IEEE/CVF International Conference on Computer Vision (ICCV)}, 
  title={Waffling around for Performance: Visual Classification with Random Words and Broad Concepts}, 
  year={2023},
  volume={},
  number={},
  pages={15700-15711},
  doi={10.1109/ICCV51070.2023.01443}
}

@inproceedings{sehgal-evolving-2025,
    author={Sehgal, Atharva and Yuan, Patrick and Hu, Ziniu and Yue, Yisong and Sun, Jennifer J. and Chaudhuri, Swarat},
    booktitle={2025 IEEE/CVF Conference on Computer Vision and Pattern Recognition (CVPR)}, 
    title={Self-Evolving Visual Concept Library using Vision-Language Critics}, 
    year={2025},
    volume={},
    number={},
    pages={13124-13134},
    doi={10.1109/CVPR52734.2025.01225}
}

@inproceedings{singh-discovery-2012,
    author="Singh, Saurabh
    and Gupta, Abhinav
    and Efros, Alexei A.",
    editor="Fitzgibbon, Andrew
    and Lazebnik, Svetlana
    and Perona, Pietro
    and Sato, Yoichi
    and Schmid, Cordelia",
    title="Unsupervised Discovery of Mid-Level Discriminative Patches",
    booktitle="Computer Vision -- ECCV 2012",
    year="2012",
    publisher="Springer Berlin Heidelberg",
    address="Berlin, Heidelberg",
    pages="73--86",
    isbn="978-3-642-33709-3"
}

@inproceedings{sueyoshi-predicated-2024,
    author={Sueyoshi, Kota and Matsubara, Takashi},
    booktitle={2024 IEEE/CVF Conference on Computer Vision and Pattern Recognition (CVPR)}, 
    title={Predicated Diffusion: Predicate Logic-Based Attention Guidance for Text-to-Image Diffusion Models}, 
    year={2024},
    volume={},
    number={},
    pages={8651-8660},
    doi={10.1109/CVPR52733.2024.00826}
}

@misc{wang-tpips-2026,
    title={The Many Senses of Visual Similarity: A Text-Prompted Image Perceptual Metric}, 
    author={Sheng-Yu Wang and Yotam Nitzan and Aaron Hertzmann and Jun-Yan Zhu and Eli Shechtman and Alexei A. Efros and Richard Zhang},
    year={2026},
    eprint={2607.18237},
    archivePrefix={arXiv},
    primaryClass={cs.CV},
    url={https://arxiv.org/abs/2607.18237}
}

@inproceedings{watson-necessity-2021,
    title={Local explanations via necessity and sufficiency: unifying theory and practice},
    author={Watson, David S. and Gultchin, Limor and Taly, Ankur and Floridi, Luciano},
    booktitle={Proceedings of the Thirty-Seventh Conference on Uncertainty in Artificial Intelligence},
    pages={1382--1392},
    year={2021},
    editor={de Campos, Cassio and Maathuis, Marloes H.},
    volume={161},
    series={Proceedings of Machine Learning Research},
    month={27--30 Jul},
    publisher={PMLR},
    url={https://proceedings.mlr.press/v161/watson21a.html}
}

@misc{winston-structural-1970,
     title={Learning Structural Descriptions from Examples},
     url={http://hdl.handle.net/1721.1/6884},
     author={Winston, Patrick H.},
     year={1970},
     month=Sep
 }

@inproceedings{yan-attributes-2023,
    author={Yan, An and Wang, Yu and Zhong, Yiwu and Dong, Chengyu and He, Zexue and Lu, Yujie and Wang, William Yang and Shang, Jingbo and McAuley, Julian},
    booktitle={2023 IEEE/CVF International Conference on Computer Vision (ICCV)}, 
    title={Learning Concise and Descriptive Attributes for Visual Recognition}, 
    year={2023},
    volume={},
    number={},
    pages={3067-3077},
    doi={10.1109/ICCV51070.2023.00287}
}

@inproceedings{yang-concept-2023,
    author={Yang, Yue and Panagopoulou, Artemis and Zhou, Shenghao and Jin, Daniel and Callison-Burch, Chris and Yatskar, Mark},
    booktitle={2023 IEEE/CVF Conference on Computer Vision and Pattern Recognition (CVPR)}, 
    title={Language in a Bottle: Language Model Guided Concept Bottlenecks for Interpretable Image Classification}, 
    year={2023},
    volume={},
    number={},
    pages={19187-19197},
    doi={10.1109/CVPR52729.2023.01839}
}

@misc{zang-discoverable-2025,
    title={Pre-trained Vision-Language Models Learn Discoverable Visual Concepts}, 
    author={Yuan Zang and Tian Yun and Hao Tan and Trung Bui and Chen Sun},
    year={2025},
    eprint={2404.12652},
    archivePrefix={arXiv},
    primaryClass={cs.CV},
    url={https://arxiv.org/abs/2404.12652}
}

@article{chiquer-llmmutate-2024,
    title={Evolving Interpretable Visual Classifiers with Large Language Models},
    author={Chiquier, Mia and Mall, Utkarsh and Vondrick, Carl},
    booktitle={CoRR},
    year={2024}
}

@article{plato_republic,
    title={Republic},
    author={Plato},
    year={c. 375 BC}
}

@article{gettier,
    author = {Gettier, Edmund L.},
    title = {Is Justified True Belief Knowledge?},
    journal = {Analysis},
    volume = {23},
    number = {6},
    pages = {121-123},
    year = {1963},
    month = {06},
    issn = {0003-2638},
    doi = {10.1093/analys/23.6.121},
    url = {https://doi.org/10.1093/analys/23.6.121},
    eprint = {https://academic.oup.com/analysis/article-pdf/23/6/121/256684/23-6-121.pdf},
}

@inproceedings{chen-interpretable-2025,
    title={Interpretable Zero-Shot Learning with Locally-Aligned Vision-Language Model},
    author={Shiming, Chen and Bowen, Duan and Salman, Khan and Fahad Shahbaz, Khan},
    booktitle={ICCV},
    year={2025}
}

@book{arnheim-perception-1974,
    URL = {http://www.jstor.org/stable/jj.8501070},
    author = {RUDOLF ARNHEIM},
    edition = {2},
    publisher = {University of California Press},
    title = {Art and Visual Perception, Second Edition: A Psychology of the Creative Eye},
    urldate = {2026-11-15},
    year = {1974}
}

@book{wong-principles-1993,
    title={Principles of Form and Design},
    author={Wong, W.},
    isbn={9780471285526},
    lccn={93013883},
    url={https://books.google.co.id/books?id=6x3pEAAAQBAJ},
    year={1993},
    publisher={Wiley}
}

@article{biederman-component-1987,
    author = {Biederman, Irving},
    year = {1987},
    month = {04},
    pages = {115-147},
    title = {Recognition-by-Components: A Theory of Human Image Understanding},
    volume = {94},
    journal = {Psychological Review},
    doi = {10.1037/0033-295X.94.2.115}
}

@article{ma-mover-2025,
    author = {Ma, Jiaju and Agrawala, Maneesh},
    title = {MoVer: Motion Verification for Motion Graphics Animations},
    year = {2025},
    issue_date = {August 2025},
    publisher = {Association for Computing Machinery},
    address = {New York, NY, USA},
    volume = {44},
    number = {4},
    issn = {0730-0301},
    url = {https://doi.org/10.1145/3731209},
    doi = {10.1145/3731209},
    journal = {ACM Trans. Graph.},
    month = jul,
    articleno = {33},
    numpages = {17},
}

@inproceedings{bau-dissection-2017,
    author={Bau, David and Zhou, Bolei and Khosla, Aditya and Oliva, Aude and Torralba, Antonio},
    booktitle={2017 IEEE Conference on Computer Vision and Pattern Recognition (CVPR)}, 
    title={Network Dissection: Quantifying Interpretability of Deep Visual Representations}, 
    year={2017},
    volume={},
    number={},
    pages={3319-3327},
    doi={10.1109/CVPR.2017.354}
}

@inproceedings{lim-sparse-2025,
    author = {Lim, Hyesu and Choi, Jinho and Choo, Jaegul and Schneider, Steffen},
    booktitle = {International Conference on Learning Representations},
    editor = {Y. Yue and A. Garg and N. Peng and F. Sha and R. Yu},
    pages = {24444--24469},
    title = {Sparse autoencoders reveal selective remapping of visual concepts during adaptation},
    url = {https://proceedings.iclr.cc/paper_files/paper/2025/file/3d5b603d631d595f56bc36b373458b27-Paper-Conference.pdf},
    volume = {2025},
    year = {2025}
}

@inproceedings{moura08z3,
    author="de Moura, Leonardo
    and Bj{\o}rner, Nikolaj",
    editor="Ramakrishnan, C. R.
    and Rehof, Jakob",
    title="Z3: An Efficient SMT Solver",
    booktitle="Tools and Algorithms for the Construction and Analysis of Systems",
    year="2008",
    publisher="Springer Berlin Heidelberg",
    address="Berlin, Heidelberg",
    pages="337--340",
    isbn="978-3-540-78800-3"
}

@article{lecun-recognition-1998,
    author={Lecun, Y. and Bottou, L. and Bengio, Y. and Haffner, P.},
    journal={Proceedings of the IEEE}, 
    title={Gradient-based learning applied to document recognition}, 
    year={1998},
    volume={86},
    number={11},
    pages={2278-2324},
    doi={10.1109/5.726791}
}

@incollection{margolis-concepts-2026,
    author={Margolis, Eric and Laurence, Stephen},
    title={{Concepts}},
    booktitle={The {Stanford} Encyclopedia of Philosophy},
    editor={Edward N. Zalta and Uri Nodelman},
    howpublished={\url{https://plato.stanford.edu/archives/win2026/entries/concepts/}},
    year={2026},
    edition={{W}inter 2026},
    publisher={Metaphysics Research Lab, Stanford University}
}

@inproceedings{deitke-objaverse-2023,
 author = {Deitke, Matt and Liu, Ruoshi and Wallingford, Matthew and Ngo, Huong and Michel, Oscar and Kusupati, Aditya and Fan, Alan and Laforte, Christian and Voleti, Vikram and Gadre, Samir Yitzhak and VanderBilt, Eli and Kembhavi, Aniruddha and Vondrick, Carl and Gkioxari, Georgia and Ehsani, Kiana and Schmidt, Ludwig and Farhadi, Ali},
 booktitle = {Advances in Neural Information Processing Systems},
 doi = {10.52202/075280-1554},
 editor = {A. Oh and T. Naumann and A. Globerson and K. Saenko and M. Hardt and S. Levine},
 pages = {35799--35813},
 publisher = {Curran Associates, Inc.},
 title = {Objaverse-XL: A Universe of 10M+ 3D Objects},
 url = {https://proceedings.neurips.cc/paper_files/paper/2023/file/70364304877b5e767de4e9a2a511be0c-Paper-Datasets_and_Benchmarks.pdf},
 volume = {36},
 year = {2023}
}
